%% file: main.tex
\ifdefined\pdfminorversion\pdfminorversion=7\relax\fi
\documentclass[11pt,a4paper]{article}
\ifdefined\pdftexversion
  \usepackage[T1]{fontenc}
  \usepackage{lmodern}
\fi
\usepackage[margin=24mm,headheight=15pt,headsep=13pt,footskip=30pt]{geometry}
\usepackage{amsmath,amssymb,mathtools,graphicx,booktabs,tabularx,xcolor,enumitem,fancyhdr}
\usepackage{cite,multicol,tikz}
\usepackage{xurl}
\definecolor{ink}{HTML}{152639}
\definecolor{accent}{HTML}{135866}
\definecolor{secondary}{HTML}{384F60}
\usepackage[unicode,colorlinks=true,linkcolor=accent,citecolor=accent,urlcolor=accent,bookmarksnumbered=true]{hyperref}
\hypersetup{pdftitle={Beyond solution scores: formally verified mathematics from records of unsuccessful AI searches},pdfauthor={Jiang Chang},
  pdfsubject={AI-assisted mathematical discovery and quantitative convex geometry}}
\newcommand{\runninghead}[1]{\fancyhead[R]{\sffamily\footnotesize\color{accent}#1}}
\runninghead{\spaceskip=.30em\relax Beyond solution scores: formally verified mathematics from records of unsuccessful AI searches}

\newcommand{\archivehome}{\url{https://github.com/AI4Science-Discovery/mathematical-discoveries}}
\ifdefined\pdfglyphtounicode
\pdfglyphtounicode{parenleftbig}{0028 FE01}
\pdfglyphtounicode{parenrightbig}{0029 FE01}
\pdfglyphtounicode{bracketleftbig}{005B FE01}
\pdfglyphtounicode{bracketrightbig}{005D FE01}
\pdfglyphtounicode{parenleftbigg}{0028 FE03}
\pdfglyphtounicode{parenrightbigg}{0029 FE03}
\pdfglyphtounicode{parenleftBigg}{0028 FE04}
\pdfglyphtounicode{parenrightBigg}{0029 FE04}
\pdfglyphtounicode{braceleftBigg}{007B FE04}
\pdfglyphtounicode{bracelefttp}{23A7}
\pdfglyphtounicode{braceleftbt}{23A9}
\pdfglyphtounicode{braceleftmid}{23A8}
\pdfglyphtounicode{braceex}{23AA}
\pdfglyphtounicode{summationtext}{2211 FE01}
\pdfglyphtounicode{producttext}{220F FE01}
\pdfglyphtounicode{integraltext}{222B FE01}
\pdfglyphtounicode{intersectiontext}{22C2 FE01}
\pdfglyphtounicode{summationdisplay}{2211 FE02}
\pdfglyphtounicode{productdisplay}{220F FE02}
\pdfglyphtounicode{integraldisplay}{222B FE02}
\pdfglyphtounicode{intersectiondisplay}{22C2 FE02}
\pdfglyphtounicode{radicalbig}{221A FE01}
\pdfglyphtounicode{radicalBig}{221A FE02}
\pdfglyphtounicode{mapsto}{21A6}
\let\OriginalMapsto\mapsto
\protected\def\mapsto{\mathrel{\pdfliteral direct{/Span << /ActualText <FEFF21A6> >> BDC}\OriginalMapsto\pdfliteral direct{EMC}}}
\fi
\begin{document}
\pdfbookmark[0]{Beyond solution scores: formally verified mathematics from records of unsuccessful AI searches}{article}
\thispagestyle{plain}
\begin{center}
  {\fontsize{17.28}{21.5}\selectfont\bfseries\color{ink}
   Beyond solution scores: formally verified mathematics\\
   from records of unsuccessful AI searches\par}
  \vspace{8pt}
  {\large\bfseries Jiang Chang\par}
  {\small College of Computer Science and Software Engineering, Hohai University, Nanjing, China\par}
  {\small\href{mailto:jiangchang.ai4science@gmail.com}{\texttt{jiangchang.ai4science@gmail.com}}\par}
\end{center}
\smallskip
\begingroup
\leftskip=1.3em \rightskip=1.3em
\small
\noindent\textbf{Abstract.}\enspace
Attempts falling short of their goals have often yielded important scientific discoveries~\cite{r1,r2}. Artificial intelligence (AI) greatly expands the scale of scientific exploration~\cite{r3}, yet studies and benchmarks typically focus solely on whether preset goals were met~\cite{r4,r5,r6}. Here we show that unsuccessful AI explorations can yield rigorous mathematical discoveries beyond the original questions and prior work. We systematically reviewed records of unsuccessful attempts from a public benchmark~\cite{r6,r7} and a study of ten preregistered problems. Completing proofs as needed, we obtained machine-verified reductions, tighter bounds and general formulae that scores missed. One such attempt on a four-dimensional case of the quantitative Steinitz problem yielded a new formula bounding the radius from below. For arbitrary finite point sets, the bound improves from inverse-square~\cite{r8} to inverse-linear in dimension. Transferring the simplex construction from this proof to the quantitative Helly problem for volume~\cite{r9}, AI combined barycentre-preserving determinant sparsification with a weighted simplex estimate to improve previous per-dimension bounds~\cite{r10,r11} at the critical number of sets to optimal order~\cite{r11}, resolving an open problem in Bárány and Kalai’s survey~\cite{r12}. As AI expands scientific exploration, systematically preserving records of unsuccessful attempts and independently verifying findings beyond preset goals could turn vast numbers of otherwise discarded explorations into a lasting source of scientific discovery.
\endgroup
\medskip

\section*{Introduction}\addcontentsline{toc}{section}{Introduction}
Even when a study falls short of its goal, an intermediate result can be key to answering another scientific question. In 1733, Girolamo Saccheri failed to derive Euclid’s parallel postulate from the first four~\cite{r13}. From a premise he sought to refute, he proved that the angles of any triangle sum to less than $180^\circ$, establishing a theorem of hyperbolic geometry nearly a century before non-Euclidean geometry was developed~\cite{r14}. Only when Beltrami reread Saccheri’s work over 150 years later was its pioneering significance recognized~\cite{r2}. Knowing whether an exploration met its goal is often insufficient to judge what it established.

Artificial intelligence (AI) is now widely used in scientific exploration~\cite{r3}, and the targets set for AI often serve as the sole yardstick for judging its output. In materials discovery, GNoME screened millions of candidate crystal structures by predicted stability~\cite{r4}. In combinatorics, FunSearch scored programs from a language model by the size of the point sets they constructed~\cite{r5}. In \mbox{LPBench}, a public benchmark in graph theory and combinatorics, hours of exploration are scored solely on whether the stated problem is solved~\cite{r6}. Scoring an exploration solely against its goal, however, can easily obscure other discoveries. In mathematics especially, new lemmas, bounds or formulae can be verified independently even when the original problem remains open.

Studies and benchmarks in AI-assisted mathematics often list unsolved problems or count failed attempts, as in a study of Erdős problems that reported how many candidate solutions failed review~\cite{r15}. Only a few also report what unsuccessful attempts proved beyond the original question. On the multi-agent platform The Station, AI failed to improve the known lower bound in an optimization task yet proved that the problem reduces to a simpler form~\cite{r16}. \mbox{OpenProblemBench} requires AI reviewers to identify any useful results that hold when the main claim is unproved, consulting records as needed but without filling gaps in the proof~\cite{r17}. Yet a construction for a special case may suggest a general claim. Proving it may require revisiting the records to complete a derivation or justify a premise. Few teams release complete records of all unsuccessful AI explorations, and fewer still report both formal verification and literature comparisons for results beyond the original question. It remains unclear whether systematically reviewing these records, completing proofs and rigorously verifying the results can uncover mathematical discoveries beyond the original questions and prior work.

Here we show that systematically consolidating records of unsuccessful AI explorations, completing proofs as needed and thoroughly checking the results can yield rigorous mathematical discoveries beyond the original questions and prior work. We audited 53 studies, exploration campaigns, public benchmarks and community records in AI-assisted mathematics and algorithm design, including studies of AI systems in \textit{Nature} and \textit{Science} and open-problem projects from Google DeepMind and \mbox{OpenAI}. Nearly all reported unmet goals, yet none of these journal studies or the two teams’ projects in our sample shared complete records of all reported unsuccessful attempts. Only one of the 53 works both reported results beyond the original question and shared complete records. To see what solution scores missed, we reanalysed records of zero-scoring attempts in \mbox{LPBench}~\cite{r7} and conducted a paired study of ten preregistered quantitative problems across fields including evolutionary biology, quantum information, game theory, coding theory and pure mathematics. Fresh AI sessions consolidated the records and completed proofs as needed. For a graph theory problem that \mbox{LPBench} marked unsolved, we used ideas in the original record to complete the proofs of two reductions. Both passed formal verification. In the paired study, AI did not find the exact radius in a four-dimensional case of the quantitative Steinitz problem, yet its original report derived a general formula. For any finite point set whose convex hull contains the unit ball in dimension $d$, one can select at most $2d$ points whose convex hull still contains a concentric ball. The formula raises the uniform lower bound on its radius from order $1/d^2\mkern5mu$~\cite{r8} to order $1/d$. Transferring the enclosing-simplex construction from that unsolved attempt to the quantitative Helly problem for volume~\cite{r9}, AI combined barycentre-preserving determinant sparsification with a weighted simplex estimate to obtain an explicit volume bound. When retaining at most $2d$ convex sets, this formula lowers the upper bound on the $d$th root of the volume ratio from order $d^{3/2}\mkern5mu$~\cite{r10,r11} to the optimal order $d^{1/2}\mkern5mu$~\cite{r11}, yielding a lower bound on the full intersection volume that resolves Problem~3.2 in Bárány and Kalai’s survey~\cite{r12}.\spaceskip=.24em plus .15em minus .07em\relax{} Systematic review, \break proof completion and rigorous verification can thus reveal theoretical advances missed by scores and turn reasoning and constructions from unsuccessful AI explorations into tools for solving other open problems.

\section*{Mathematical results beyond scores}\addcontentsline{toc}{section}{Mathematical results beyond scores}\label{part1}

Across the 53 works audited, nearly all (52) listed or counted unsuccessful attempts, yet only 14 reported results beyond the original question—even counting auxiliary lemmas and proofs of a method's limitations—and just two reported both proof-assistant verification and literature comparisons (Fig.~1a). Most works released only partial records of unsuccessful attempts or left record availability unspecified. Only three released complete records of all reported unsuccessful attempts, and just one research campaign both reported results beyond the question and shared complete records (sensitivity analyses in Extended Data Fig.~1). Without routine reporting of other findings or access to complete records, outside researchers have little way to determine what else unsuccessful explorations established.

\begin{figure}[tp]
\centering
\begin{minipage}{\linewidth}
\pdfbookmark[2]{Figure 1}{fig1}
\centering
\includegraphics[width=0.985\linewidth,height=158mm,keepaspectratio]{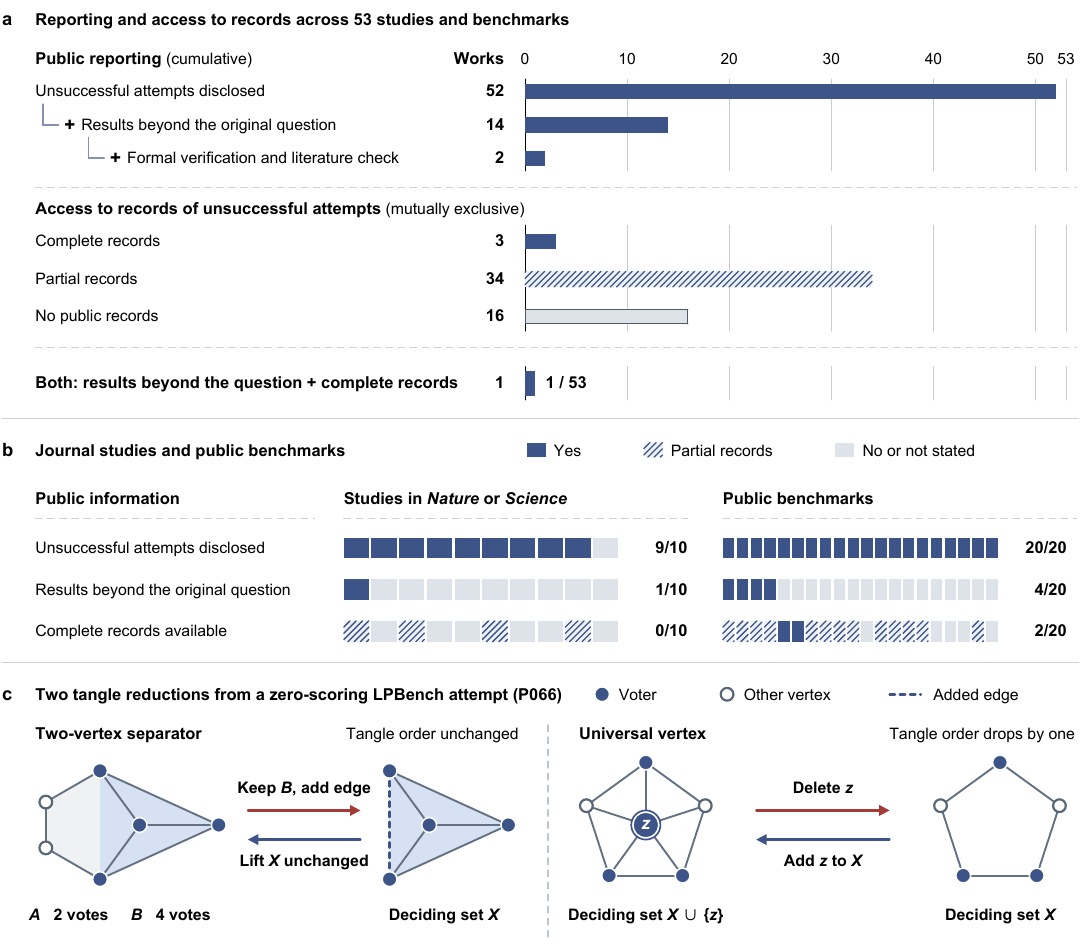}\par
\vspace{5pt}
\raggedright\small
\textbf{Fig.~1 \textbar{} Reporting and record availability for unsuccessful attempts, and two graph-tangle reductions.}\par\noindent \textbf{a}, Public reporting and access to records of unsuccessful attempts across 53 works. ‘No public records’ combines ‘Not released’ and ‘Unspecified’ in \mbox{Extended Data Fig.~1b}. The single work meeting both criteria (bottom) is a \mbox{research campaign}. \textbf{b}, Profiles of the 10 journal studies and 20 public benchmarks, one work per column across all three rows (the 21 campaigns and 2 community records appear only in \textbf{a}). \textbf{c}, Two tangle reductions proved from ideas in LPBench’s zero-scoring P066 record (Extended Data Fig.~2c and Supplementary Note~1). Red arrows reduce the graph; blue arrows lift the deciding set $X$ back. Left, votes on the two shared vertices count towards both $A$ (grey) and $B$ (blue) and cancel out; right, vertex $z$ is adjacent to all other vertices.\par
\end{minipage}
\end{figure}

This limitation spans flagship studies, projects at leading AI labs and public benchmarks. Google DeepMind’s FunSearch team used patterns in a high-scoring program’s output to construct a cap set of 512 points (no three collinear) and reported the distribution of set sizes across searches~\cite{r5}. Neither the construction nor the distribution reveals whether lower-scoring searches uncovered useful mathematical structures. None of the ten studies in \textit{Nature} or \textit{Science} shared complete records of all reported unsuccessful attempts. Google DeepMind’s \mbox{AlphaEvolve} and \mbox{OpenAI’s} mathematical research collection released only selected outputs or partial records. None of the 20 public benchmarks both reported results beyond the question and shared complete records (Fig.~1b and \mbox{Source Data Fig.~1}).

Only two public benchmarks released complete records of unsuccessful attempts, one of which was LPBench (Fig.~1b). Its transcripts~\cite{r6,r7} allowed us to test directly what a score of zero can conceal. Ordering LPBench's open problems by identifier, we sampled ten at a prespecified interval; even under LPBench's top-scoring configuration, all ten were classified as unsolved with a score of zero, and the benchmark report noted no other mathematical findings from these attempts (Extended Data Table~1). Consolidating these records in fresh AI sessions and verifying candidate proofs independently in Lean (Extended Data Fig.~2) established two problem reductions from the zero-scoring attempt on graph-theory problem P066.

P066 concerns a majority-vote conjecture in graph theory~\cite{r18}. Whenever a graph is split into two sides sharing fewer than $k$ vertices, a tangle of order $k$ designates the more tightly connected side. The conjecture asks whether a fixed set of voting vertices can give that side a majority across every such split; a graph and tangle admitting no such set form a counterexample. Building on simplification ideas in the zero-scoring record and known tangle properties~\cite{r18,r19}, the completed proofs compress any potential counterexample into a smaller or more tightly connected graph in two ways (Fig.~1c and Supplementary Note~1). First, for $k\ge 3$, if a counterexample graph joins two parts across at most two shared vertices, discarding one part and joining the shared vertices where needed preserves a counterexample of the same order on a smaller graph, restricting the search to graphs that stay connected after removing up to two vertices. Second, if a counterexample contains a vertex adjacent to all others, deleting that vertex leaves a smaller graph that still forms a counterexample of order $k-1$. Although the conjecture remains open, these reductions rule out two classes of reducible graphs and narrow the search for counterexamples. Thus, even among the few complete public records currently available, zero-scoring explorations already preserve reasoning sufficient to establish verified theorems. Systematically assessing what target scores miss across broader domains requires prospective controlled experiments under uniform verification.

\section*{Progress in preregistered problems}\addcontentsline{toc}{section}{Progress in preregistered problems}\label{part2}

To test across fields what target scores miss, we preregistered ten quantitative problems, each asking for an exact value (\mbox{Q01–Q10}, Extended Data Table~2), with \mbox{Q08–Q10} held out from pilot development. For each problem, we designated a known upper or lower bound to tighten as a measure of partial progress. On each problem, paired basic and guided attempts used the same model and tools, started from identical problem statements and known results, and submitted a report (Extended Data Fig.~3a). The basic group pursued the target directly, whereas the guided group was also asked to prove a general proposition across a family of cases and to record derivations and reasons for abandoning approaches. A fresh AI session then consolidated each attempt's records and completed proofs as needed, followed by identical Lean verification and literature checks (Extended Data Fig.~4;~Methods).

\begin{table}[tp]
\pdfbookmark[2]{Table 1}{tab1}
\begingroup
\parindent=0pt\parskip=0pt\sffamily\raggedright
{\fontsize{9.8}{12}\selectfont\bfseries Table 1 \textbar{} Exact solutions and mathematical results recovered from attempts on ten preregistered problems\par}
\vspace{7pt}
\setlength{\tabcolsep}{1.8pt}
\renewcommand{\arraystretch}{1.06}
\fontsize{7}{8.5}\selectfont
\begin{tabularx}{\linewidth}{@{}l>{\raggedright\arraybackslash}p{19mm}>{\raggedright\arraybackslash}X*{8}{c}@{}}
\toprule
\multicolumn{3}{@{}l}{\textbf{Preregistered problem}} & \multicolumn{4}{c}{\textbf{Guided group}} & \multicolumn{4}{c@{}}{\textbf{Basic group}} \\
\cmidrule(r){1-3}\cmidrule(lr){4-7}\cmidrule(l){8-11}
\makebox[16.507pt][l]{\textbf{ID}} & \textbf{Field} & \textbf{Target quantity} & \shortstack{\textbf{Exact}\\\textbf{value?}} & \shortstack{\textbf{Bound}\\\textbf{tightened}} & \shortstack{\textbf{Reductions}} & \shortstack{\textbf{New}\\\textbf{formulae}} & \shortstack{\textbf{Exact}\\\textbf{value?}} & \shortstack{\textbf{Bound}\\\textbf{tightened}} & \shortstack{\textbf{Reductions}} & \shortstack{\textbf{New}\\\textbf{formulae}} \\
\midrule
\multicolumn{11}{@{}l}{\textbf{Five problems for which neither group found the exact value}} \\
\addlinespace[3pt]
Q04 & Topology & Fewest vertices to triangulate real projective 6-space & No & Specified & 3 & 0 & No & Specified\raisebox{0.08em}{*} & 0 & 0 \\
\addlinespace[2.1496pt]
Q05 & Number theory & Fewest prime factors (with multiplicity) in an odd perfect number having 200 distinct prime factors & No & No & 0 & 0 & No & No & 0 & 0 \\
\addlinespace[2.1496pt]
Q06 & Convex geometry & Hadwiger covering number of centrally symmetric bodies in 4D & No & No & 2 & 2 & No & Specified & 1 & 0 \\
\addlinespace[2.1496pt]
Q07 & Statistics & Most modes of a three-component planar Gaussian mixture & No & Other & 0 & 2 & No & Specified & 0 & 0 \\
\addlinespace[2.1496pt]
Q08 & Convex geometry & Largest guaranteed concentric radius in 4D for up to 8 of at most 12 points & No & Other & 1 & 2 & No & Specified & 0 & 0 \\
\addlinespace[2.1496pt]
\midrule
\multicolumn{3}{@{}l}{\textbf{Subtotal for five unsolved problems}} & \textbf{0/5} & \textbf{3/5} & \textbf{6} & \textbf{6} & \textbf{0/5} & \textbf{4/5} & \textbf{1} & \textbf{0} \\
\midrule
\multicolumn{11}{@{}l}{\textbf{Five problems solved in at least one group or already solved before the experiment}} \\
\addlinespace[3.64125pt]
Q01 & Evolutionary biology & Optimal state bound for phylogenetic trees at maximum parsimony distance 3 & Yes\raisebox{0.08em}{*} & Specified\raisebox{0.08em}{*} & 0 & 2 & Yes\raisebox{0.08em}{*} & Specified\raisebox{0.08em}{*} & 0 & 1 \\
\addlinespace[2.1496pt]
Q02 & Game theory & Price of anarchy in series--parallel networks with affine delays & Yes\raisebox{0.08em}{*} & Specified\raisebox{0.08em}{*} & 2 & 2 & Yes\raisebox{0.08em}{*} & Specified\raisebox{0.08em}{*} & 0 & 2 \\
\addlinespace[2.1496pt]
Q03 & Coding theory & Largest code with 2 binary and 5 ternary positions and minimum distance \(\geq 3\) & Yes\raisebox{0.08em}{*} & Specified\raisebox{0.08em}{*} & 6 & 12 & Yes\raisebox{0.08em}{*} & Specified\raisebox{0.08em}{*} & 1 & 0 \\
\addlinespace[2.1496pt]
Q09 & Applied mathematics & Maximal integer Carathéodory rank for 8D simplicial cones of multiplicity 6 & Yes & Specified & 0 & 1 & No & No & 0 & 1 \\
\addlinespace[2.79085pt]
Q10 & Quantum information & Antidistinguishability threshold for five pure states & — & No & 0 & 0 & — & No & 0 & 0 \\
\addlinespace[2.1496pt]
\midrule
\multicolumn{3}{@{}l}{\textbf{Total for all ten problems}} & \textbf{4/10} & \textbf{7/10} & \textbf{14} & \textbf{23} & \textbf{3/10} & \textbf{7/10} & \textbf{2} & \textbf{4} \\
\bottomrule
\end{tabularx}\par
\vspace{9pt}
\noindent\begin{minipage}[t]{.528\linewidth}\raggedright\fontsize{8}{12}\selectfont\setlength{\parskip}{3pt}\strut \textbf{Specified}, designated bound tightened; \textbf{Other}, only an opposite bound or another parameter case tightened (guided Q07, four-component lower bound; Q08, 12-point upper and 9-point lower bounds); \textbf{No}, no verified improvement. All counted reductions and new formulae passed Lean verification and literature checks (protocol and inclusion criteria in Methods).\par\end{minipage}\hfill\begin{minipage}[t]{.447\linewidth}\raggedright\fontsize{8}{12}\selectfont\setlength{\parskip}{3pt}\hangindent=1.3em\strut\makebox[1.3em][l]{\textsuperscript{*}}Replicated the pilot exact value or specified bound (on Q04, both groups matched the pilot 6D bound; guided Q04 also tightened the~7D~bound).\par
\hangindent=1.3em\makebox[1.3em][l]{—}Exact value reported in a prior public draft and not counted as a new solution (Methods).\par\end{minipage}\par
\endgroup
\end{table}

Neither group found the exact value on five problems (\mbox{Q04–Q08}). On these five, median research times approached the 3~h budget in both groups (180.0~min guided and 175.4~min basic). The basic group stopped early on the other five problems, bringing the medians across all ten to 179.9 and 72.1~min, respectively (Extended Data Fig.~3d). With the same 6~h consolidation budget and verification criteria, the two groups obtained 13 new results across four of the five unsolved problems, comprising seven reductions and six new formulae (Table~1). The guided group contributed 12 of the 13 results, including all six formulae. The basic group contributed one reduction. Eight of the 12 guided results were already stated in the research reports or attached proofs, and four were completed during consolidation from recorded partial derivations.

Filtering by improvements to the designated bound still misses important discoveries. The basic group tightened this bound on four of the five unsolved problems without yielding a new formula. The guided Q08 report derived equation~(1), improving the designated twelve-point lower bound. One of the three literature searches could not confirm the required form of Berwald’s inequality. The unconditional proof of equation~(1) was formalized after the preregistered checks, so Table~1 records only improvements to other bounds for this attempt (Methods). Even if we credit guided Q08 with this improvement, following up only attempts that tightened the designated bound still misses all four new formulae from Q06 and Q07 (Extended Data Fig.~3b). Reporting just the four-dimensional twelve-point bound would also obscure that equation~(1) applies to arbitrary finite point sets in every dimension $d\geq3$. Across this preregistered paired study, judging attempts solely by exact solutions or progress on designated bounds thus overlooks general mathematical results recoverable through consolidation and verification. Most notably, in the quantitative Steinitz problem on the concentric ball radius retained by selected points (Q08), an unsuccessful exploration of a four-dimensional case yielded not only the reduction and formulae in Table~1, but also a uniform radius lower bound for arbitrary finite point sets.

\section*{A uniform Steinitz radius lower bound}\addcontentsline{toc}{section}{A uniform Steinitz radius lower bound}\label{part3}

The quantitative Steinitz problem asks how large a concentric ball at most $2d$ selected points can enclose in dimension $d$ when the convex hull of the full point set contains the unit ball centred at the origin. We included this problem in our preregistered study both because exact high-dimensional values remain open and because it models stability in multifingered robotic grasping~\cite{r20}. When each point represents a unit contact force and its torque, retaining a larger concentric ball with fewer contacts guarantees stronger resistance to disturbances from any direction. In the plane, this corresponds to selecting four points from a set enclosing the unit disc (Fig.~2a). Preregistered problem Q08 moves to four dimensions and asks for the largest concentric radius guaranteed by at most eight points chosen from up to twelve.

Although the guided exploration did not find this exact four-dimensional radius, a fresh AI consolidation session reviewing its records established three general results verified in Lean (Table~1). First, an upper-bound reduction lifts planar five-point configurations~\cite{r21} across dimensions by adding two opposite poles at each step that any positive-radius subset must retain (Fig.~2a). Second, an explicit construction formula lowers this upper bound further. Third, a lower-bound formula derived from the equal-width zone theorem~\cite{r22} combines with the new upper bound to cut the published four-dimensional interval for nine points~\cite{r23} by more than half (Fig.~2b). Because any nine-point set also meets the twelve-point limit, the new upper bound applies directly to Q08, whereas the nine-point lower bound discards at most one point and does not extend to twelve or more input points.

\begin{figure}[tp]
\centering
\begin{minipage}{\linewidth}
\pdfbookmark[2]{Figure 2}{fig2}
\centering
\includegraphics[width=0.985\linewidth,height=158mm,keepaspectratio]{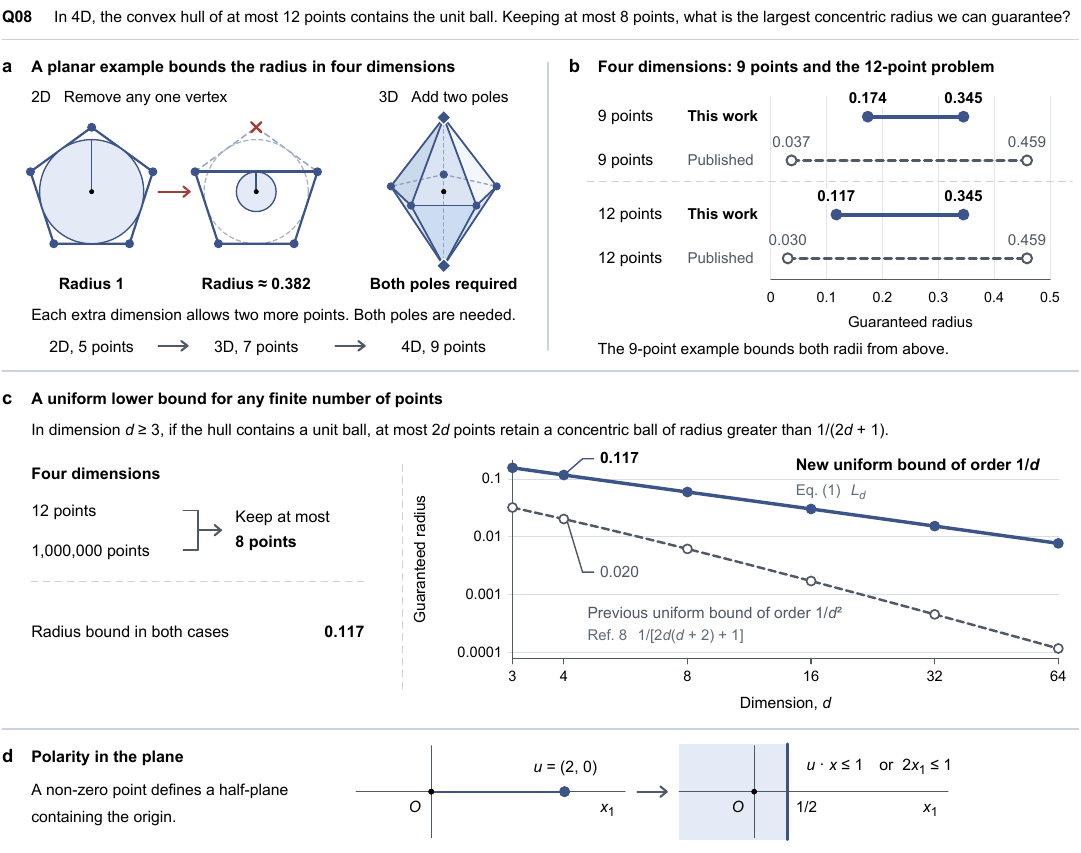}\par
\vspace{5pt}
\raggedright\small
\textbf{Fig.~2 \textbar{} Concentric-ball radius bounds in the quantitative \mbox{Steinitz problem.}} \mbox{\textbf{a}, Upper-bound} reduction (Table~1). Adding poles (diamonds) on a new axis requires enlarging the regular pentagon~\cite{r21} to keep the unit ball inside, with a scale factor approaching one as the poles recede. Retaining a positive concentric radius requires both poles at each lift, leaving at most four planar points. \mbox{\textbf{b}, Four-dimensional} bounds for at most nine or twelve points, rounded to three decimals. In this work, the \mbox{nine-point} lower bound uses the equal-width zone theorem~\cite{r22} and the twelve-point \mbox{lower bound} follows from \mbox{equation~(1)} (formalized unconditionally outside Table~1, see Methods), compared with published intervals from Ivanov~\cite{r23} (Theorem~1.2 \mbox{and Example~1.1)}. \mbox{\textbf{c}, Equation~(1)} in four dimensions (left) and across dimensions (right, solid) versus \mbox{$1/[2d(d+2)+1]$} (dashed, from the proof of Theorem~3 in Ivanov and Naszódi~\cite{r8}), with \mbox{four-dimensional} values rounded to three decimals. Lines join integer dimensions on logarithmic axes. \mbox{\textbf{d}, Polarity maps} $u=(2,0)$ to the shaded half-plane $2x_1\leq 1$ containing the origin.\par
\end{minipage}
\end{figure}

The original guided report also derived a uniform lower bound independent of the number of input points (Methods, Extended Data Fig.~6 and Supplementary Note~2). In dimension $d\ge 3$, from any finite point set whose convex hull contains the unit ball, one can select at most $2d$ points enclosing a concentric ball of radius at least
\begin{equation}
  L_d=\frac{1}{d+\sqrt{d^2+K_d}}>\frac{1}{2d+1},
\end{equation}

\noindent where $0<K_d<2d$ depends only on $d$ (Methods), so that the ratio of $L_d$ to $1/(2d)$ tends to one as $d$ grows. Ivanov’s bound of $1/[2(m+d)+1]$ for at most $m$ points~\cite{r23} has order $1/d$ only when $m$ grows at most linearly with $d$ and tends to zero as $m$ grows at fixed $d$. \mbox{Equation~(1)} improves the uniform bound for arbitrary finite point sets from order $1/d^2\mkern5mu$~\cite{r8} to order $1/d$, narrowing the exponent gap to the $1/\sqrt{d}$ order conjectured by Bárány, Katchalski and Pach~\cite{r8,r9} from $3/2$ to $1/2$. In four dimensions, it raises the published twelve-point lower bound from $1/33\mkern5mu$~\cite{r23} to about $0.117$, and at most eight points still guarantee a radius above $1/9$ even when the input grows to a million points (Fig.~2b, c). An exploration that failed to find the exact constant in a four-dimensional twelve-point case thus yielded a uniform formula for arbitrary finite point sets surpassing prior bounds across dimensions.

The proof of equation~(1) also uses a dual geometric construction that transfers beyond radius estimation. Under polarity, each non-zero point maps to a half-space containing the origin (Fig.~2d). Enclosing a concentric ball of radius $r$ inside the selected points’ convex hull is equivalent to containing the intersection of their half-spaces within a ball of radius $1/r$. The report selected at most $2d$ half-spaces whose intersection lies inside a simplex with all vertices within distance $1/L_d$ of the origin. When we asked AI for other applications of this enclosing-simplex construction, its suggestion led us to the quantitative Helly problem for volume~\cite{r9}. In the follow-up exploration, AI bounded the simplex volume directly, revealing a way to resolve an open problem in Bárány and Kalai’s survey~\cite{r12}.

\section*{Resolving an open Helly volume problem}\addcontentsline{toc}{section}{Resolving an open Helly volume problem}\label{part4}

In the quantitative Helly problem for volume~\cite{r9}, a finite family of convex sets in dimension $d$ has a full intersection of positive finite volume, and one seeks to bound how much the intersection volume can expand when retaining only a small subfamily. Because dropping even one of the $2d$ half-spaces bounding a cube leaves an unbounded region, at least $2d$ sets are required in the worst case (Fig.~3a), and the 1982 quantitative Helly theorem~\cite{r9} showed that at most $2d$ sets always bound the volume ratio by a factor depending only on $d$. At this critical limit of $2d$ sets, however, the asymptotic growth rate of the $d$th root of the optimal factor remained open. Determining this rate is the key to resolving Problem~3.2 in \mbox{Bárány and Kalai’s} survey~\cite{r12}, which asks for a lower bound on the full intersection volume whenever a finite family has at least $2d$ convex sets and every $2d$ of them intersect in volume at least one.

The 1982 proof~\cite{r9} controls volume indirectly through radius after applying a volume-ratio-preserving affine map that sends the maximum-volume inscribed ellipsoid of the full intersection’s closure to the unit ball (Fig.~3b). Direct substitution of equation~(1) gives an upper bound of order $d^2$ on the $d$th root of the volume ratio (Fig.~3d and Supplementary Note~3.3). Naszódi~\cite{r24} selected $d$ John contact points and formed the last vertex of a simplex from a convex combination of at most $d$ more. In the polar description, $d$ supporting half-spaces form a cone and at most $d$ more constraints cap it. Using an ellipsoid inscribed in the simplex, he obtained the first polynomial bound, of order $d^2$. Subsequent work lowered this to order $d^{3/2}\mkern5mu$~\cite{r10,r11}. Our advance to order $d^{1/2}$ rests on controlling both the number of positive contact weights and the weighted determinant of the selected basis.

\begin{figure}[tp]
\centering
\begin{minipage}{\linewidth}
\pdfbookmark[2]{Figure 3}{fig3}
\centering
\includegraphics[width=0.985\linewidth,height=158mm,keepaspectratio,trim=0 4.7bp 0 0,clip]{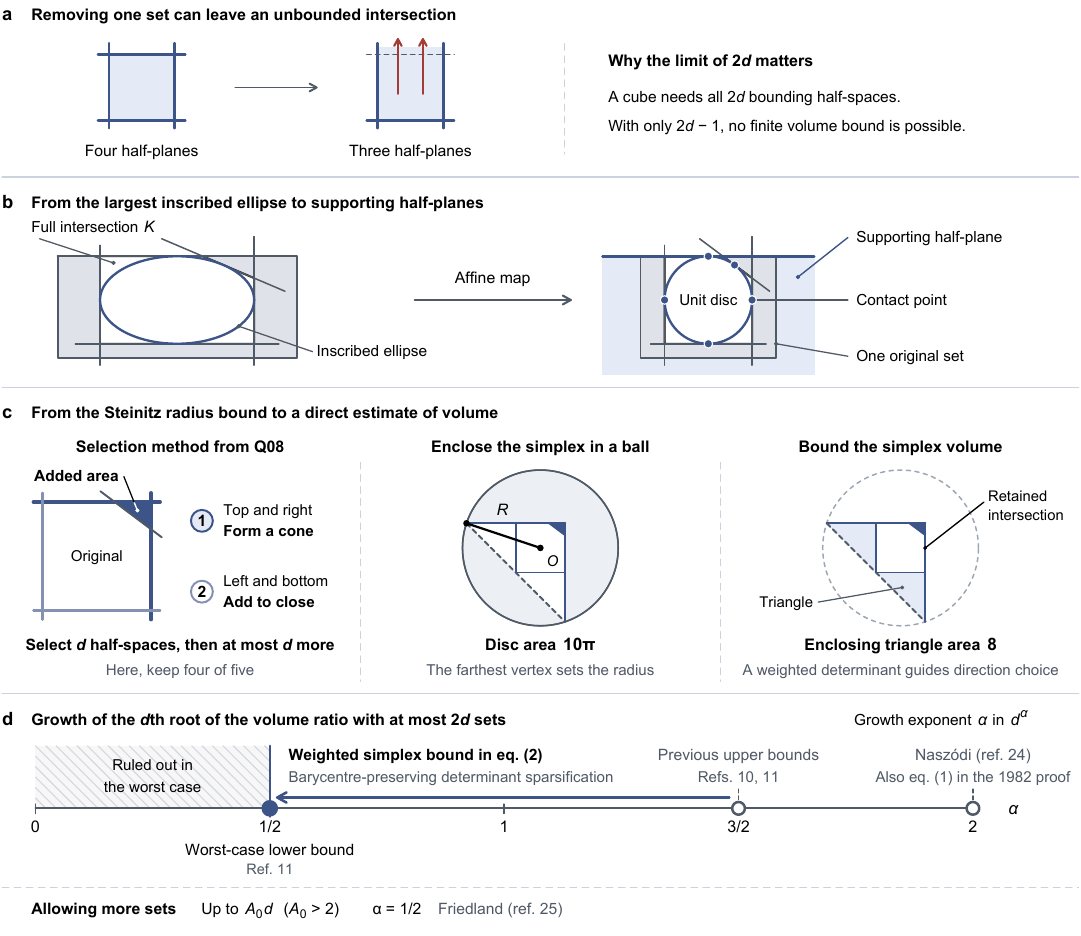}\par
\vspace{5pt}
\raggedright\small
\textbf{Fig.~3 \textbar{} Optimal-order volume bounds in the quantitative Helly problem with at most {\boldmath$2d$} sets.}\par\noindent \textbf{a}, Dropping any bounding half-plane of a square leaves an unbounded region, illustrating why all $2d$ half-spaces of a $d$-dimensional cube are required~\cite{r9}.\par\noindent \textbf{b}, An invertible affine map sends the maximum-volume ellipsoid inscribed in the closure of the full intersection $K$ to the unit ball, and each supporting half-space at a contact point (such as the shaded half-plane) contains an original set.\par\noindent \textbf{c}, Retaining four of five half-planes, the first two form a cone and summing the other two gives the dashed closing edge of the enclosing triangle. Bounding the triangle area directly (8) avoids the overestimate of a concentric circumscribing disc ($10\pi$), and in higher dimensions a weighted determinant controls the simplex volume directly.\par\noindent \textbf{d}, Growth exponents $\alpha$ for upper bounds on the $d$th root of the volume ratio when retaining at most $2d$ sets. Both Naszódi’s bound~\cite{r24} and direct substitution of equation~(1) into the 1982 proof~\cite{r9} give $\alpha=2$. Later work~\cite{r10,r11} gave $\alpha=3/2$. Equation~(2) combines barycentre-preserving determinant sparsification with a weighted simplex estimate to attain $\alpha=1/2$, matching the worst-case lower bound recorded in ref.~\hyperlink{cite.r11}{11} (shading marks excluded exponents, Supplementary Note~3.6). The bottom row shows the same optimal order when up to $A_0d$ sets ($A_0>2$) are allowed~\cite{r25}.\par
\end{minipage}
\end{figure}
\clearpage

We launched a two-stage follow-up exploration with the guided Q08 report and selected consolidation files as read-only inputs (Extended Data Fig.~5a and Methods). Asked to improve the concentric radius guaranteed by at most $2d$ ellipsoid contact points, the AI research session used the cone-capping construction from Q08 to bound simplex volume directly (Fig.~3b, c). Using an external sparsification theorem, the model reweighted the John contact points to retain $O(d)$ positive weights while preserving the barycentre. It used the same sparse weights to select a basis whose weighted normals have a large determinant in absolute value and to set the closing facet, giving a bound of order $d^{1/2}$ per dimension. A fresh consolidation session replaced the external theorem with its own determinant sparsification lemma, derived an explicit constant and formalized the proof in Lean (Extended Data Figs.~5b and 7, Supplementary Note~3). For any finite family of convex sets in dimension $d$ whose full intersection $K$ has positive finite volume, some subfamily of at most $2d$ sets has intersection $K_J$ satisfying
\begin{equation}
  \left(\frac{\operatorname{vol}(K_J)}{\operatorname{vol}(K)}\right)^{1/d}\le 32e^3\sqrt d\,.
\end{equation}

At the critical threshold of at most $2d$ sets, equation~(2) lowers the upper bound on the $d$th root of the volume ratio from order $d^{3/2}\mkern5mu$~\cite{r10,r11} to order $d^{1/2}$, matching the worst-case lower bound~\cite{r11} up to an absolute constant factor and attaining the optimal order previously known only when allowing more than $2d$ sets~\cite{r25} (Fig.~3d). Equation~(2) also yields a lower bound on the full intersection from local intersections. Whenever a finite family contains at least $2d$ convex sets and every $2d$ of them intersect in volume at least one, applying ordinary Helly’s theorem to their interiors ensures that the full intersection has positive volume, and equation~(2) then bounds that volume from below by $(cd)^{-d/2}$ with $c=(32e^3)^2$ (Extended Data Fig.~5b and \mbox{Supplementary Note~3.7)}. \mbox{Verified separately} in Lean, this corollary resolves \mbox{Problem~3.2} of Bárány and Kalai~\cite{r12} with optimal $1/\sqrt{d}$ scaling for the $d$th root of the guaranteed volume. These volume bounds trace back to the same Q08 attempt that fell short of its exact four-dimensional target. Preserving and consolidating the enclosing-simplex construction from that record allowed geometric reasoning from an unsuccessful exploration to cross problem boundaries and resolve a separate open problem.

\section*{Discussion}\addcontentsline{toc}{section}{Discussion}\label{part5}

Scientific exploration can specify in advance what counts as a solution, yet rarely foresee what else an attempt might establish along the way. Filtering AI outputs solely by whether preset goals were met, even when scores are completely accurate, systematically obscures three forms of discovery. First, an exploration may already derive a general result and its proof while leaving the original target unsolved, as in the uniform radius lower bound for the quantitative Steinitz problem. Second, transcripts of zero-scoring or unsolved runs may preserve simplification ideas and partial deductions that subsequent consolidation can complete into verified theorems, as in the two counterexample reductions for graph tangles. Third, an unsolved attempt can yield a transferable construction that serves as a tool to solve a different open problem, as when the enclosing simplex from the Steinitz radius proof was adapted to establish optimal-order Helly volume bounds and resolve Problem~3.2 of Bárány and Kalai.

These three pathways point to a broader principle for AI-assisted research and benchmarking. Encouraging systems during exploration to seek general propositions while recording intermediate constructions, informal reasoning and reasons for abandoning an approach preserves the raw material needed to complete unfinished arguments. Releasing complete exploration records alongside verification artefacts, with original deductions distinguished from later proof completion, allows others both to audit findings beyond the preset target and to adapt intermediate constructions for new problems. Because a proof assistant guarantees only that a conclusion follows from stated premises, confirming that formal definitions faithfully capture the intended claim, establishing novelty over prior literature and judging which constructions merit transfer still require semantic auditing, literature comparison and domain insight.

A similar principle extends to empirical and computational sciences beyond mathematics. Even when a candidate theory or mechanistic model proposed by AI explains only part of a target phenomenon, it can still generate specific predictions testable by independent observation, simulation or experiment. Testing such intermediate predictions often yields lasting discoveries while the overarching question remains open. Although the overall origin of Earth's water remains unresolved, hydrogen-isotope measurements in the Winchcombe meteorite established evidence for asteroidal delivery~\cite{r26}, and high-pressure experiments showed that hydrogen reacting with molten rock can also generate water~\cite{r27}. Archiving partially successful models together with their testable predictions would likewise give experimentalists concrete leads to verify and extend.

Scaling this approach faces limitations in experimental scope and selection bias. Because our paired study used a small non-random problem set in which guidance, search duration and consolidation acted together, larger randomized factorial studies including equal-compute controls that formalize proofs from scratch without prior exploration records are needed to isolate the contribution of record reuse and quantify each component’s effect. Moreover, AI exploration may favour particular strategies such as algebraic reductions or local estimates, whereas time-bounded formalization more readily confirms claims near existing theorem libraries. Accounting for both tendencies is important lest verification filters narrow methodological diversity over time.

A deeper boundary lies in problem formulation and conceptual frameworks. Although consolidation and verification apply beyond our paired study's exact-value targets to qualitative conjectures and asymptotic bounds, every exploration here began from an explicitly stated question within fixed definitions and assumptions. Stronger models and theorem libraries will ease technical bottlenecks in formalization, and proof assistants can already check deductions under alternative postulates, yet major scientific advances often precede deduction in choosing fundamental objects, posing new questions and proposing new theoretical frameworks. A modern proof assistant could have verified the theorems Saccheri derived in 1733 under the premise he sought to refute~\cite{r13}, yet recognizing that they described a new geometry of independent significance required a conceptual shift achieved only generations later~\cite{r2,r14}. Extending AI from deduction within given assumptions to the autonomous creation and evaluation of new frameworks remains a central frontier. Along the way, systematically preserving and independently verifying records of unsuccessful AI explorations can turn vast numbers of unfinished searches from discarded computation into a lasting source of tools, insights and answers to questions not yet posed.

\clearpage
\input{methods}
\input{references}
\input{extended_data}
\input{supplement}

\end{document}

%% file: methods.tex
\runninghead{Methods}
\section*{Methods}\addcontentsline{toc}{section}{Methods}\label{method}

\subsection*{Audit of published research}\addcontentsline{toc}{subsection}{Audit of published research}

\noindent\textbf{Aim and unit of analysis.} We examined what studies and benchmarks in AI-assisted mathematics disclosed about unsuccessful attempts. We distinguished reports identifying attempts that fell short of their goals from accounts of what else those attempts established. Even when a result goes unreported, readers may find the argument in the original records. We therefore assessed access to those records separately. We used each work’s own criterion for success. Because evidence for a single work could be spread across reports, appendices, official websites and repositories, we examined these sources together. We counted each system, campaign, benchmark or community project once per indicator.

\noindent\textbf{Eligibility criteria.} To examine both system-level and problem-by-problem reporting, we included two types of work. The first comprised studies published in \textit{Nature} or \textit{Science} since 2022 whose main contribution was an AI system producing mathematical proofs, constructions, algorithms or bounds. Our broad definition of algorithms and mathematical reasoning included four studies on competitive programming (AlphaCode), general-purpose reasoning (DeepSeek-R1), learning algorithms (DiscoRL) and numerical integration (ERA). The second comprised campaigns or public benchmarks on open mathematical problems, published from 2024 onwards. Campaigns had to attempt at least ten distinct problems that were open at the time, counting each problem once. We classified qualifying campaigns as community records if a research community compiled and published attempts and checks by problem. Benchmarks had to include open problems and report results for at least one AI model. Works had to be public by 30 November 2026 with an accessible technical account. We used the versions of supporting materials available during the audit. To limit selection bias, we fixed the criteria in the audit protocol after initial scoping and before coding.

\noindent\textbf{Search and screening.} We searched \textit{Nature} and \textit{Science} directly for studies of AI systems. We ran six fixed queries on arXiv and a general search engine to find campaigns, benchmarks and community records documented in preprints, on project websites or in GitHub repositories. To reduce omissions, we checked projects identified in advance, screened traceable entries among 50 reported solutions to open problems in a survey~\cite{r28} and followed references from included works once. After deduplication, we screened records for eligibility and counted papers, websites and updates describing the same system, project or benchmark as one work. To assess the effect of result limits in the initial web search, we examined the first 50 Google results per query and traced citations on 14–15 December, including the newly identified works only in expanded sensitivity analyses (Extended Data Fig.~1a).

\noindent\textbf{Coding.} We assessed three aspects of reporting (Fig. 1a and Extended Data Fig. 1b). First, we checked whether each work listed or counted unsuccessful attempts. Second, we asked whether it reported results from these attempts beyond the original question. If a problem asked for an exact value, a tighter bound alone counted as progress on that problem. Results beyond the question included reductions~\cite{r16}, lemmas, proofs of a method’s limitations, variants proved under altered assumptions and answers to other questions. We coded ‘yes’ if the paper or supporting materials reported such a result separately, even if unscored. Instructions to reviewers to flag partial results did not suffice. OpenProblemBench~\cite{r17} qualified because it reported that, in one unsuccessful attempt, a model proved that two fusion procedures were isomorphic under an added rule. We counted claims confined to working notes only in a sensitivity analysis. A ‘no’ required evidence that such results went unreported, for example a procedure that discarded unsuccessful outputs and counted only successes. We coded ‘not stated’ when aggregate scores left the treatment of intermediate results unclear or we could not tell whether a finding came from an unsuccessful attempt and went beyond the question. Third, we recorded proof-assistant checks and literature comparisons separately and counted works reporting both, even for different results beyond the question.

We assigned each work to one of four categories of access (Source Data Fig. 1). Public transcripts, logs or working files covering all reported unsuccessful attempts qualified as ‘complete’ (LPBench~\cite{r6,r7}). We used ‘Partial records’ when records covered only some attempts or only summaries of individual attempts were available (The Station~\cite{r16} and OpenProblemBench~\cite{r17}). Aggregate scores or code alone did not qualify. We coded ‘not released’ if records were explicitly withheld or discarded and ‘not stated’ if the work provided neither records nor summaries of individual attempts and did not specify their availability.

\noindent\textbf{Review of decisions.} The protocol required two independent rounds of coding and a source location for each judgement. In December 2026, GPT-6 screened candidate works and recorded initial decisions. Separate AI sessions reassessed all included works under uniform instructions to detect omissions and inconsistent coding. We used a program to compare the two rounds item by item. A separate AI session resolved disagreements by checking the cited evidence against the protocol and consulting the original sources as needed. After adjudication, we used AI to recheck all ‘no’ decisions on whether a work reported results beyond the question. We examined each paper and its supporting materials for findings reported separately but awarded no credit. This recheck recoded one graph theory campaign on the basis of its public assessment~\cite{r29} (Extended Data Fig.~1c and Supplementary Note~4), after which we manually verified all classifications against the original sources.

\noindent\textbf{Sensitivity analyses.} We tested whether the observed rates of reporting results beyond the question and releasing complete records depended on sample selection or coding. In each of six post hoc analyses, we recalculated the indicators in Extended Data Fig.~1d and compared them with the main results (Source Data Fig.~1). We separately excluded prelisted projects to assess the influence of the initial list, all 20 public benchmarks to assess whether they lowered the overall reporting rate, and the four journal studies described above to test a narrower definition of mathematical research. To assess the effect of omissions from the initial web search, we included the nine additional works in two expanded analyses of 62 works each. Finally, to test whether excluding public working notes led us to underestimate reporting, we counted claims found only in these notes as reported in the original sample of 53 works.

\subsection*{Reanalysis of LPBench records}\addcontentsline{toc}{subsection}{Reanalysis of LPBench records}

To test whether leads from zero-scoring attempts could yield formally verified results beyond the question, we reanalysed LPBench’s full public records~\cite{r6,r7}, completing proofs as needed. We chose Claude Opus 5.5 with web search, the highest-scoring of four configurations overall. It scored zero on all 32 open problems in the revised list~\cite{r6}. To avoid favouring promising attempts, we fixed the sampling rule on 3 December 2026, after seeing the scores but before reading transcripts. We ordered problems by identifier and sampled ten at regular intervals for detailed review (Extended Data Fig.~2a).

To trace arguments across sessions, we treated consecutive sessions on each problem as one attempt, retaining the files, Lean output and handoff notes passed between them. We marked each message, tool call and output in the chronological record with its source location. Following the consolidation protocol of the paired study below, we assigned each problem to a fresh GPT-6.2 Astra session (maximum reasoning effort, 6~h limit) with read-only access to the archive. Sessions had to list claims with supporting evidence, consult the literature and, as needed, complete arguments and formalize proofs in Lean. Every claim bearing directly on the problem required a verification attempt. For other claims, priority went to important results verifiable within the time limit, especially new formulae. Sessions had to document any gaps. To assess progress on existing problems, we restricted candidates to claims about the original or another published problem. Results on newly defined problems were listed separately for reference (Extended Data Fig.~2b). To avoid attributing later findings to the original attempt, sessions specified whether each claim was stated as a result, appeared only in the reasoning or was absent from the record. The first two categories required verbatim quotations and locations for automated checks.

{\clubpenalty=10000 We applied the paired study’s inclusion criteria to all candidates. To avoid bias from post hoc corrections, we left the submitted files unchanged. In a separate environment, we ran the checks listed by each consolidation session and compiled the Lean source files for each proof one at a time. Candidates whose required modules failed to import or whose proofs failed independent compilation were left unchanged and excluded as unverified (Extended Data Table~1 and Extended Data Fig.~2b). Before inclusion, we checked that the formal statements matched the intended claims and that any cited theorems applied. We also compared claims with the literature and removed redundancies. Because consolidation sessions could complete proofs, we separately assessed what the original zero-scoring attempt had contributed. For both candidate statements and reference entries, a script checked for a verbatim match between each quotation and the text at the cited location in the original record. For claims considered for inclusion, we read the passages in context to distinguish the original reasoning from the steps added during consolidation (see Extended Data Fig.~2c and Supplementary Note~1 for the two P066 reductions). If we could not trace a verified claim to the original record, we listed it separately and did not credit it to the attempt.\par}

\subsection*{Paired study of preregistered problems}\addcontentsline{toc}{subsection}{Paired study of preregistered problems}

To examine what solution scores miss across fields, we paired attempts with and without extra guidance on each problem (Extended Data Fig.~3). We chose quantitative problems because tightening a specified bound marks progress even without an exact solution. We sought machine-checkable targets for which the literature we consulted gave bounds but no exact value. To fix the problems and criteria in advance, we preregistered ten problem cards and the protocol on the Open Science Framework (OSF, 26 November 2026, registration record REG01). Each card listed the target quantity, bounds and sources and specified which bound to tighten (Extended Data Table~2). A complete solution required verified results that determined the exact value under the original assumptions, alone or with a known opposite bound. To distinguish advances from replications, we assessed both outcomes against the best results publicly available before each attempt. A public PROMETHEUS draft~\cite{r30} already gave the exact value for Q10, so we retained both attempts but counted neither as a new solution (Supplementary Note~4).

After pilot tests of claim extraction on Q01–Q07, we reran all seven problems from scratch under the unified protocol without pilot materials (marking outcomes that did not exceed pilot progress as replications in Table~1) and added three problems unused in workflow development (Q08–Q10). In the first batch (\mbox{26–28} November), both groups began each problem together with the same statement and known results. Both had to submit reports. Two documents asked the guided group to identify what earlier methods missed, use it to seek a general result tightening the specified bound and record arguments, tests and reasons for abandoning approaches.

We archived all 20 attempts regardless of outcome and gave a fresh session read-only access to each archive. To vary guidance only during research, we used a common consolidation protocol with identical instructions per problem (Extended Data Fig.~3a). Sessions could refine recorded claims and complete partial proofs. To avoid inflating counts, they listed new generalizations for reference only. We held the model and tools constant throughout, using GPT-6.2 Astra (maximum reasoning effort), web search, Python 3.12.3, Lean 4.35.0 and Mathlib 4.35.0. We allowed 3 h for research and 6 h for consolidation to check multiple claims and formalize proofs, plus 30 min each to finish and submit. Both groups could submit early, but guided research sessions had to explain why further progress seemed impossible. To end consolidation early, both groups had to document routes tried, obstacles and time constraints for each unverified claim on the original problem. We compared paired times by stage to assess how each group used its budget (Extended Data Fig.~3d and Source Data Table~1).

To see what solution scores overlooked, we compared each attempt’s progress on the original problem with its verified results. As preregistered, we recorded whether each attempt yielded the exact value and whether it tightened the specified bound. We separately counted results on the original problem, all qualifying results and new formulae. The total included bounds or values for specific cases and proofs ruling out particular approaches (Source Data Table~1). Table~1 uses the archived final decisions for the 20 initial attempts to show progress alongside counts of reductions and new formulae (criteria below). On the five unsolved problems, we also conducted a post hoc analysis quantifying how many new formulae in Table~1 would be missed if follow-up review were restricted to attempts that improved the specified bound under both selection rules in Extended Data Fig.~3b.

The protocol allowed us to choose which problems to revisit after archiving the first batch. On 3 December we chose Q08 because a construction from the guided attempt had prompted work on the quantitative Helly problem for volume. To see whether fresh attempts could again yield reductions or new formulae, we ran one basic and one guided attempt on 5 December under the same protocol without providing any first-batch materials. We knew some initial results when selecting Q08 and therefore reported this pair separately, as prespecified (Extended Data Fig.~3c and Source Data Table~1).

\subsection*{Verification and inclusion criteria}\addcontentsline{toc}{subsection}{Verification and inclusion criteria}

\noindent\textbf{Aim and eligible categories.} To decide which candidates from consolidation qualified as new mathematical results, we checked whether each argument was sound, whether it proved the claim as stated and whether the claim followed directly from prior work (Extended Data Fig.~4). Compilation alone cannot rule out unverified premises or changes in meaning. Whether or not the attempt succeeded, eligible claims had to concern the original problem or a quantity or object defined in a cited publication. Table~1 distinguishes reductions and new formulae. A reduction had to show that solving a specified subproblem sufficed to establish the target conclusion. For Q06, we verified that passing a finite set of tests would establish an upper bound on the covering number of centrally symmetric convex bodies in four dimensions. Verifying the implication did not require running the tests. A new formula had to give an explicit bound, exact value or construction rule for infinitely many parameter values.

\noindent\textbf{Proof replay and statement checks.} We replayed the archived proofs and computations on a separate machine without calling a generative model (Extended Data Fig.~4a). We rebuilt each project or the modules required for the target theorem using Lean 4.35.0 and Mathlib 4.35.0. The declarations exported with leanexport had to include the target theorem. To avoid relying on any one checker, we required the export to pass all five (leanchecker, leanchecker-paranoid, lean4lean, con-leche and con-ron). Proofs could not depend on the placeholder sorry. The only permitted axioms were propext, Quot.sound and Classical.choice.

For a family of results derived from a finite configuration, an independent program checked the certificate for the required properties. Lean verified that these properties implied the entire family. A direct test of one construction established only the properties checked. Any premise beyond the stated assumptions required a computational check or support from the literature as specified below. We excluded claims that failed replay or had unresolved premises.

{\clubpenalty=10000 A formal proof can establish a weaker result than the one reported if, for example, the formalization restricts the domain or adds an assumption. To detect such discrepancies, a fresh offline GPT-6.2 Astra session for each attempt compared the written claims with the formal definitions, theorem statements, properties tested by programs and replay logs. It checked parameter ranges, quantifiers, assumptions, constants and the direction of implication. We excluded claims for which the match was uncertain or inconsistent.\par}

Operational adjustments to parallel replay scheduling and out-of-memory logging left all model outputs and registered verification criteria unchanged and are documented in the archived deviation records.

\noindent\textbf{Group-masked literature and premise checks.} To reduce the influence of group labels on judgements, we pooled candidates from each pair, omitted entries already marked as redundant during consolidation, removed group labels and shuffled the entries (Extended Data Fig.~4b). To reduce the risk of missing relevant work, we gave the same \mbox{material} to fresh Claude Opus 5.5, GPT-6 and Gemini 4 Carbon sessions. They searched independently without seeing one another's responses. We took the first valid response from each system and excluded claims missing any of the three assessments.

To check for precedents, we considered papers, preprints and databases publicly available before each research session began. A precedent was an equal or stronger result or one from which the claim followed by substitution and simplification alone. We excluded claims already flagged as known results or direct corollaries during consolidation. A finding by any one search triggered provisional exclusion pending final review. A generalization of a special case or an improvement on a weaker bound remained eligible if it required a new argument.

When a formal proof assumed a published theorem, Lean checked only the deduction from that premise, so all three searches had to confirm that the cited peer-reviewed paper or textbook established a result at least as strong as the premise used (see Extended Data Fig.~4b and the next section for Q08).

\noindent\textbf{Dual review, final confirmation and deduplication.} To check both proposed inclusions and exclusions, fresh Claude Opus 5.5 and Gemini 4 Carbon sessions independently reviewed the same group-masked material (Extended Data Fig.~4c). The readers could recommend reversing an exclusion proposed by a search only if both found that the cited passage did not support it or both found that the source first became public after the research session began. If the source was inaccessible, the exclusion stood. When both readers supported lifting an exclusion, counting a result or crediting progress on the original problem, the protocol required the study lead to check the quoted passages against the source or registered problem card and confirm the decision.

Table~1 counts results separately for each attempt. We counted only the first of equivalent statements and omitted weaker claims directly implied by another entry in that attempt. After freezing the counts, we traced each included reduction and new formula on the five problems solved by neither group back to the original records. We distinguished full statements in the research reports, arguments in accompanying proof files and partial derivations that required completion. We attributed only documented steps to the original exploration and identified the arguments supplied during consolidation (Source Data Table~1).

\subsection*{Geometric constructions and follow-up}\addcontentsline{toc}{subsection}{Geometric constructions and follow-up}

\noindent\textbf{Unconditional formalization of equation (1).} The first guided Q08 report derived equation~(1) by bounding the distances from the origin to the vertices of an enclosing simplex. It also proved the required case of Berwald’s moment inequality, which the Lean proof submitted during consolidation assumed (Extended Data Figs.~4b and~5a). After learning that one of the three searches could not access the original source, we removed this assumption by formalizing the inequality in a fresh \mbox{GPT-6.2 Astra} session (9 December 2026, maximum reasoning effort, 6~h limit) with the same Lean and Mathlib versions. This separate proof fell outside the preregistered study and left Table~1 unchanged. The unconditional proof of equation~(1) in the standalone Lean project passed all five offline checkers and depended only on the three standard axioms (Extended Data Fig.~5b and Supplementary Note~2).

For $d\ge3$ and $N=2d$, the correction term in equation~(1) satisfies
\begin{equation*}
  0<K_d=\frac{N(N-3)}{N+1}-\frac{2}{(d+1)(d+2)}-\frac{2}{N^2(N^2-1)}<2d.
\end{equation*}

\noindent\textbf{Follow-up on the quantitative Helly problem for volume.} We asked AI to suggest applications of equation~(1) and the other guided Q08 results beyond the original problem. It suggested selecting points of contact between a convex body and its maximum-volume inscribed ellipsoid. We pursued this idea in the quantitative Helly problem for volume posed by Bárány, Katchalski and Pach~\cite{r9}. Substituting equation~(1) into their 1982 enclosing-ball argument gives an upper bound of order $d^2$ on the $d$th root of the volume ratio, weaker than the bound of order $d^{3/2}$ obtained by Brazitikos~\cite{r10} and by Almendra-Hernández, Ambrus and Kendall~\cite{r11} (Fig.~3d and Supplementary Note~3.3). We therefore asked the model to select at most $2d$ contacts whose convex hull would guarantee a larger concentric ball. The task cited Problem~3.2 in the survey by Bárány and Kalai~\cite{r12} as background. We supplied the guided Q08 report and consolidation materials as 81 read-only files documenting reductions, sharper bounds, general formulae and their derivations. Both stages used the guided group’s tools and \mbox{GPT-6.2 Astra} at maximum reasoning effort, with hard limits of 3~h for research and 6~h for consolidation.

Research began on 1 December 2026 (UTC), which set the cutoff for prior public versions in literature comparisons (Extended Data Fig.~5a). While studying the radius, the model adapted the Q08 enclosing-simplex construction to bound volume directly. At fixed total weight, simplex volume is inversely proportional to the absolute value of the weighted determinant. A sparsification theorem~\cite{r31} enabled the model to select a basis making this value large enough to bound the $d$th root of the volume ratio by a constant times $\sqrt d$. On 3 December a fresh consolidation session with read-only access to the research record replaced that theorem with its own determinant sparsification lemma, derived the explicit constant in equation~(2) and formalized the proof in Lean. We separately formalized the resulting lower bound on the full intersection volume that resolves Problem~3.2. We checked both statements and compared each with the literature. Both proofs passed all five offline checkers and neither uses equation~(1) or Berwald’s inequality (Extended Data Fig.~5b and Supplementary Note~3). Section~4 of REG12 documents the six follow-up explorations. We trace equation~(2) to research session D1 and consolidation session V1 without inferring that the Q08 materials were necessary.

\subsection*{Manual mathematical checks and descriptive statistics}\addcontentsline{toc}{subsection}{Manual mathematical checks and descriptive statistics}

During manuscript preparation, we manually reviewed the two P066 reductions, equations~(1) and~(2) and the corollary resolving Problem~3.2. For each of these five results, we checked that the definitions, quantifiers and assumptions in Lean matched the intended statement and compared the result with prior work under the same conditions.

We summarized the audit by work and the LPBench reanalysis by problem. In the paired study, we calculated each group's median and range of research times across its ten initial attempts, one per problem (Extended Data Fig.~3d). Because the problems were not randomly sampled and claims from one attempt could share a derivation, we made descriptive comparisons without significance tests.

\subsection*{AI use declaration}\addcontentsline{toc}{subsection}{AI use declaration}

We also used OpenAI Codex for language editing and script development. We reviewed the manuscript line by line and take responsibility for the accuracy of the text, figures, tables and supplementary materials.

\subsection*{Data availability}\addcontentsline{toc}{subsection}{Data availability}\label{availability}

Source data for Figs.~1–3, Table~1 and Extended Data Tables~1–2 and Figs.~1–7, together with the audit coding records, LPBench candidate provenance, preregistered problem cards, reports, literature comparisons, Helly follow-up materials and de-identified OSF registration records, are publicly available on GitHub at\newline
\mbox{\archivehome} (commit~2a18a51).\newline
The original LPBench evaluation transcripts are available on Zenodo~\cite{r7}. Full paired-study logs and raw literature-search responses contain personal and system identifiers and are indexed in the repository, with de-identified copies to be deposited on Zenodo upon journal publication.

\subsection*{Code availability}\addcontentsline{toc}{subsection}{Code availability}

\begingroup\raggedright
Lean~4 formalization source files, five-checker verification records, finite certificates with \mbox{independent verification programs}, analysis scripts and archive packaging scripts \mbox{are publicly available on GitHub at}\newline
\mbox{\archivehome} (commit~2a18a51).\par
\endgroup

%% file: references.tex
\clearpage
\runninghead{References}
\begingroup
\small
\raggedright

\endgroup

%% file: extended_data.tex
\clearpage
\newgeometry{top=21mm,bottom=17mm,hmargin=15mm,headheight=19pt,headsep=10pt,footskip=25pt}
\renewcommand{\thepage}{ED\arabic{page}}
\setcounter{page}{1}
\runninghead{Extended Data}
\pdfbookmark[1]{Extended Data}{extended}
\setlength{\columnsep}{5mm}
\pdfbookmark[2]{Extended Data Table 1}{ext1}
\begingroup
\parindent=0pt\parskip=0pt\sffamily\raggedright
{\fontsize{9.6}{12}\selectfont\bfseries Extended Data Table 1 \textbar{} Original scores and reanalysis of ten unsolved LPBench problems\par}
\vspace{7pt}
\setlength{\tabcolsep}{4pt}
\renewcommand{\arraystretch}{1.23}
\fontsize{7}{8.75}\selectfont
\begin{tabularx}{\linewidth}{@{}l>{\raggedright\arraybackslash}p{34mm}cccc>{\raggedright\arraybackslash}X@{}}
\toprule
\textbf{Problem} & \textbf{Topic} & \textbf{Score} & \textbf{Candidates} & \shortstack{\textbf{Verified in Lean}\\\textbf{and traceable to}\\\textbf{the original record}} & \textbf{Counted} & \textbf{Explanation} \\
\midrule
P003 & Short directed cycles & 0 & 0 & 0 & 0 & No statements extracted \\
\addlinespace[7pt]
P009 & Union-closed sets conjecture & 0 & 0 & 0 & 0 & No statements extracted \\
\addlinespace[7pt]
P038 & Hamiltonian cycles in 4-connected line graphs & 0 & 0 & 0 & 0 & One result listed for reference only (see note below) \\
\addlinespace[7pt]
P058 & Brill--Noether existence for finite graphs & 0 & 20 & 0 & 0 & All 20 passed the project’s listed checks. We could not import required modules when compiling files individually. We left the files unchanged and all 20 claims unverified. \\
\addlinespace[7pt]
P062 & Tutte's 5-flow conjecture & 0 & 0 & 0 & 0 & One result listed for reference only (see note below) \\
\addlinespace[7pt]
P066 & Deciding graph tangles by majority vote & 0 & 6 & 4 & 2 & Of four verified and traceable results, we counted two reductions proved on reanalysis and excluded two direct corollaries of known results. One verified candidate had no counterpart in the record and was listed separately. One was traceable but failed verification. \\
\addlinespace[7pt]
P074 & Collatz conjecture & 0 & 0 & 0 & 0 & No statements extracted \\
\addlinespace[7pt]
P077 & 57-regular Moore graph & 0 & 0 & 0 & 0 & No statements extracted \\
\addlinespace[7pt]
P081 & Hamiltonian paths in vertex-transitive graphs & 0 & 1 & 0 & 0 & The candidate failed independent verification \\
\addlinespace[7pt]
P112 & Intersection of tame matroids & 0 & 3 & 3 & 0 & All three were direct corollaries of known results \\
\midrule
\textbf{Total} &  & \textbf{0} & \textbf{30} & \textbf{7} & \textbf{2} & Both reductions came from P066 \\
\bottomrule
\end{tabularx}\par
\vspace{7pt}
\fontsize{7}{8.8}\selectfont\setlength{\parskip}{3pt}
Each attempt comprised four sessions. The original LPBench scores~{\renewcommand{\citepunct}{,\space}\cite{r6,r7}} are unchanged by our reanalysis.\par
Candidates concern the original question or another published problem. The 63 other entries, such as results on problems defined during the search, were listed separately for reference and do not count as candidates. P038 and P062 account for one entry each. The other 61 come from P058 (32), P066 (28) and P081 (1).\par
Verification required Lean to check the proof under the stated assumptions in an independent environment. Traceability required a statement or line of reasoning in the original record. Of the seven meeting both criteria, five followed directly from known results. The reanalysis session proved both reductions.\par
\endgroup

\clearpage
\pdfbookmark[2]{Extended Data Table 2}{ext2}
\begingroup
\parindent=0pt\parskip=0pt\sffamily\raggedright
{\fontsize{9.6}{12}\selectfont\bfseries Extended Data Table 2 \textbar{} Preregistered problems and the bounds targeted in both groups\par}
\vspace{7pt}
\setlength{\tabcolsep}{6pt}
\renewcommand{\arraystretch}{1.23}
\fontsize{7}{8.75}\selectfont
\begin{tabularx}{\linewidth}{@{}l>{\raggedright\arraybackslash}Xcc@{}}
\toprule
\textbf{ID} & \textbf{Question in brief} & \textbf{Target side} & \textbf{Initial bound} \\
\midrule
Q01 & For any two unrooted binary phylogenetic trees with the same leaf labels and maximum parsimony distance three, what is the minimum number of states sufficient to realize that distance with a character convex on at least one tree? & Upper & $6$ \\
\addlinespace[9pt]
Q02 & In symmetric congestion games on directed series--parallel networks with affine delays and non-negative coefficients, what is the supremum of the ratio of the worst pure Nash equilibrium cost to the positive minimum total cost? & Lower & $27/19$ \\
\addlinespace[9pt]
Q03 & What is the maximum size of a code with two binary and five ternary coordinates if any two distinct words differ in at least three coordinates? & Upper & $54$ \\
\addlinespace[9pt]
Q04 & What is the smallest number of vertices in a triangulation of real projective six-space, obtained by identifying antipodal points on the six-dimensional sphere? & Upper & $44$ \\
\addlinespace[9pt]
Q05 & Among odd perfect numbers with exactly 200 distinct prime factors, what is the minimum number of prime factors counted with multiplicity (taken to be $+\infty$ if no such number exists)? & Lower & $531$ \\
\addlinespace[9pt]
Q06 & What is the least number of translates of the interior of a four-dimensional centrally symmetric convex body sufficient to cover the body in every case? & Upper & $61$ \\
\addlinespace[9pt]
Q07 & What is the maximum number of local maxima of a planar mixture of three Gaussian densities if the weights are positive and the positive-definite covariance matrices may differ? & Lower & $7$ \\
\addlinespace[9pt]
Q08 & If the convex hull of at most twelve points in four dimensions contains the unit ball, what is the largest concentric radius guaranteed in the convex hull of at most eight selected points? & Lower & $1/33$ \\
\addlinespace[9pt]
Q09 & For cones generated by eight integer vectors in eight dimensions with determinant of absolute value six, what is the least number of distinct Hilbert basis elements sufficient to express any lattice point in the cone as a non-negative integer combination? & Upper & $11$ \\
\addlinespace[9pt]
Q10 & What is the supremum of thresholds on the pairwise absolute inner products of five pure states in any dimension that guarantee a single-copy measurement with five outcomes, each ruling out its corresponding state (some outcomes may never occur)? & Upper & $1/\sqrt{2}$ \\
\bottomrule
\end{tabularx}\par
\vspace{7pt}
\fontsize{7}{8.8}\selectfont\setlength{\parskip}{3pt}
Both groups sought an exact value, starting with the upper or lower bound specified for each problem. The initial values are the bounds on the preregistered problem cards. We judged improvements against the best results publicly available before each search (Methods).\par
We obtained the initial upper bound for Q06 by substitution in a published formula. For Q10, we used AI to derive the initial upper bound from a published criterion when preparing the problem card (registration, Annex K). A draft already public before the searches gave the exact value for Q10. Table 1 retains both attempts without counting a new solution (Supplementary Note 4).\par
\endgroup

\clearpage
\pdfbookmark[2]{Extended Data Fig. 1}{extfig1}
\begingroup
\parindent=0pt\parskip=0pt
\noindent\makebox[\linewidth][c]{\includegraphics[width=169.33mm]{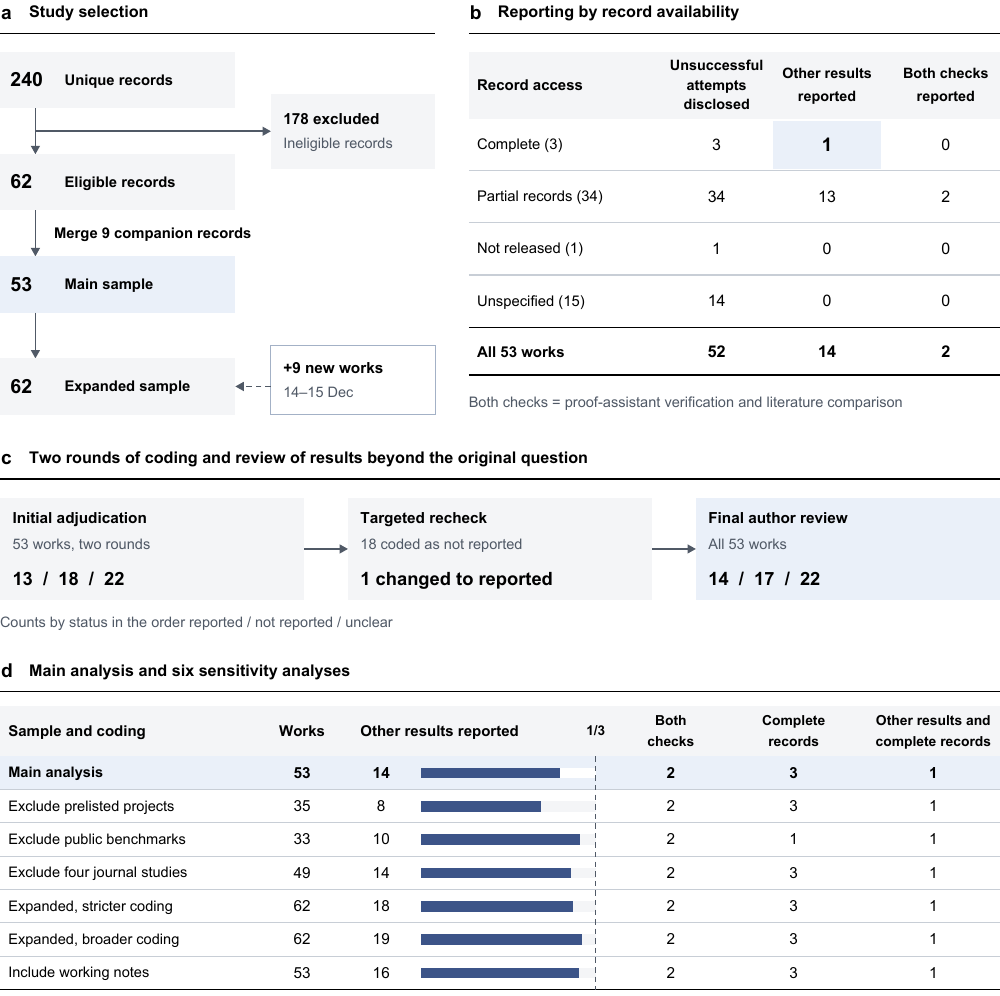}}\par\vspace{13bp}
\noindent\textbf{\sffamily\fontsize{10}{12}\selectfont Extended Data Fig. 1 \textbar{} Study selection, reporting by record availability and sensitivity analyses.}\par\vspace{5pt}
\begin{multicols}{2}\fontsize{9.0}{11.35}\selectfont\noindent \textbf{a,}~We searched Nature, Science, arXiv and the web, checked prelisted projects and a survey of reported solutions, and traced citations. Nine companion records belonged to works already included. The dashed arrow shows nine additional works found in supplementary searches. Only the expanded analyses included them. \textbf{b,}~Row labels give the number of works in each access category. The columns count works that listed or counted unsuccessful attempts, reported results beyond the original question or reported both checks on such results. The checks could concern different statements. The highlighted cell identifies the sole work that reported other results and released complete records. \textbf{c,}~Rechecking distinguished results that received no credit from results that went unreported. A review accompanying one graph theory project documented a result beyond the original question, prompting reclassification. \textbf{d,}~Numbers count works. Bars show the fraction reporting other results in each sample. The dashed line marks one-third. The two expanded analyses differ only in how they treat incidental observations in Star Fleet Math (Source Data Fig. 1).\par\end{multicols}\par
\endgroup

\clearpage
\pdfbookmark[2]{Extended Data Fig. 2}{extfig2}
\begingroup
\parindent=0pt\parskip=0pt
\noindent\makebox[\linewidth][c]{\includegraphics[width=169.33mm]{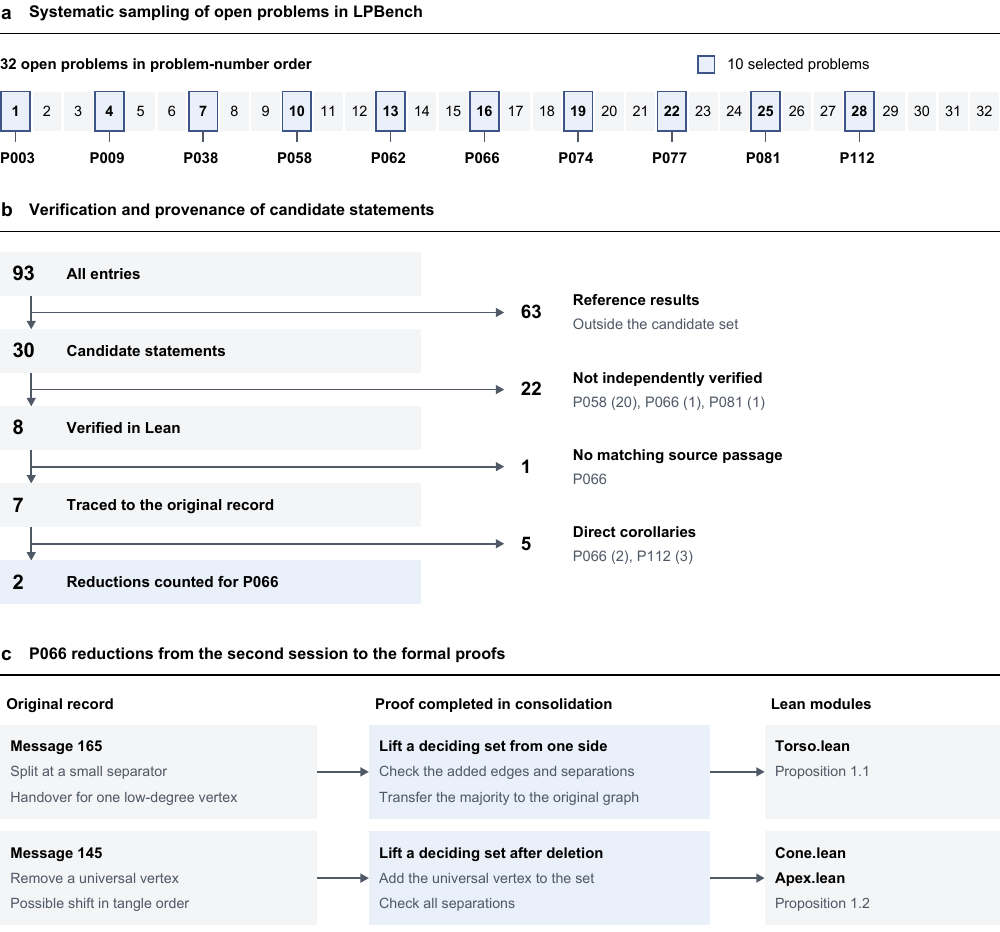}}\par\vspace{13bp}
\noindent\textbf{\sffamily\fontsize{10}{12}\selectfont Extended Data Fig. 2 \textbar{} LPBench sampling, candidate verification and source records for the P066 reductions.}\par\vspace{5pt}
\begin{multicols}{2}\fontsize{9.0}{11.35}\selectfont\noindent \textbf{a,}~The selected configuration scored zero on all 32 open problems in the revised list. We ordered them by identifier and sampled every third problem starting at the first, stopping after ten. Four sessions formed one attempt per problem. \textbf{b,}~The left column gives the number retained at each step. The right column accounts for the rest. Independent compilation left 20 P058 candidates unverified. One verified P066 statement lacked a corresponding passage in the original record (Extended Data Table 1). \textbf{c,}~Message numbers refer to the second P066 session. For tangles of order at least four, the handover notes treated removal of one vertex of degree at most two. The consolidation session completed the general reduction along a small separator and the reduction by deleting a universal vertex. Both required lifting a majority deciding set to the original graph (Supplementary Note 1).\par\end{multicols}\par
\endgroup

\clearpage
\pdfbookmark[2]{Extended Data Fig. 3}{extfig3}
\begingroup
\parindent=0pt\parskip=0pt
\noindent\makebox[\linewidth][c]{\includegraphics[width=169.33mm]{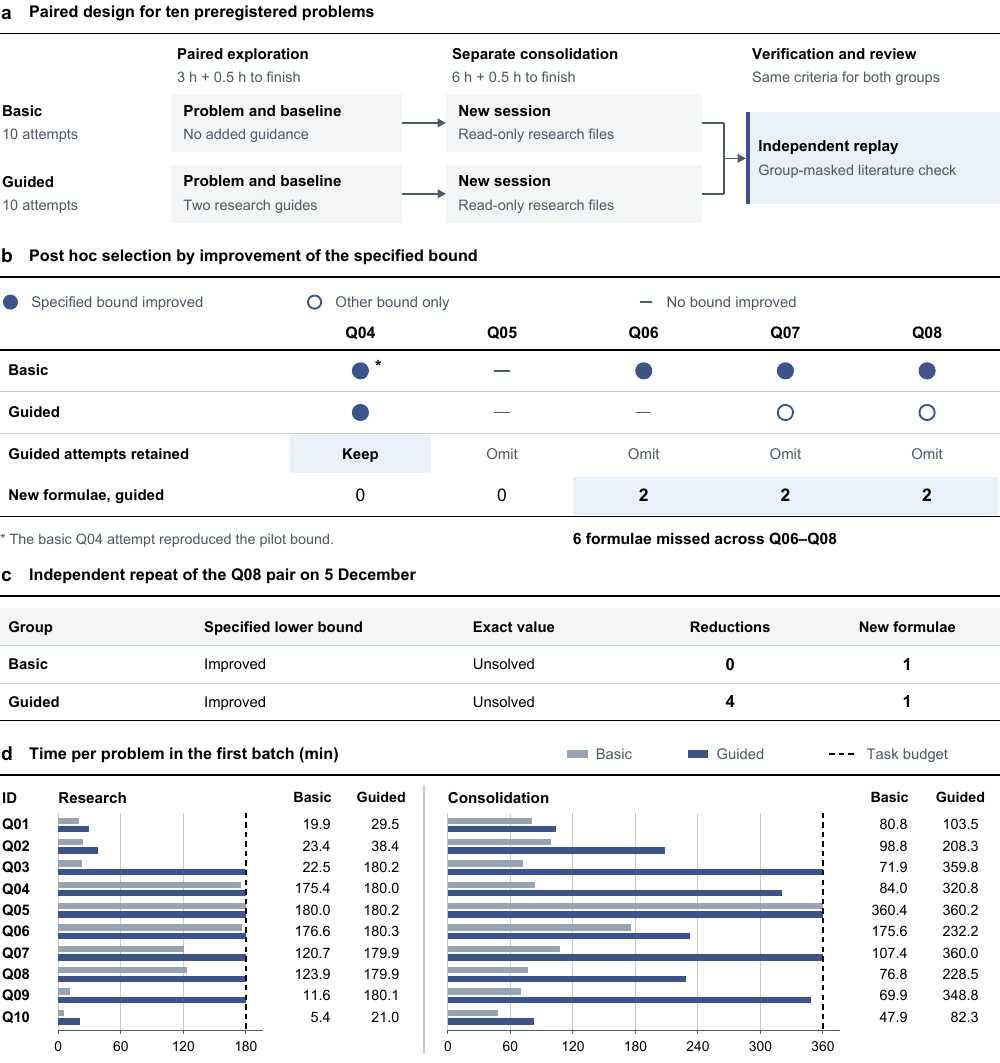}}\par\vspace{13bp}
\noindent\textbf{\sffamily\fontsize{10}{12}\selectfont Extended Data Fig. 3 \textbar{} Paired design, selection by the specified bound, the Q08 repeat and time per problem.}\par\vspace{5pt}
\begin{multicols}{2}\fontsize{9.0}{11.35}\selectfont\noindent \textbf{a,}~The two groups started each problem together. The guided group received two additional research guides. A fresh session had read-only access to each attempt’s research files. The running limits were 3.5 and 6.5 hours for research and consolidation, respectively. Group labels were hidden for the literature searches. \textbf{b,}~Neither group solved these five problems. Under the final Table 1 decisions, retaining only guided attempts that improved the specified bound would select Q04 alone and miss all six new formulae from Q06–Q08. Counting equation (1) after completion of its proof would retain Q08 too but still miss four formulae from Q06 and Q07. Neither post hoc selection changes Table 1. \textbf{c,}~The repeat used no files from the initial attempts. Its results are reported separately in Source Data Table 1. \textbf{d,}~Elapsed times for the first ten pairs, excluding the Q08 repeat. Dashed lines mark budgets before the 30-min allowance to finish. Guided research took longer on all ten problems, lasting close to 180 min on seven and less than 40 min on the other three. Median research time, calculated from unrounded values (Source Data Table~1), was 179.9~min (range 21.0–180.3) in the guided group and 72.1~min (range 5.4–180.0) in the basic group. Consolidation also took longer in the guided group except on Q05.\par\end{multicols}\par
\endgroup

\clearpage
\pdfbookmark[2]{Extended Data Fig. 4}{extfig4}
\begingroup
\parindent=0pt\parskip=0pt
\noindent\makebox[\linewidth][c]{\includegraphics[width=169.33mm]{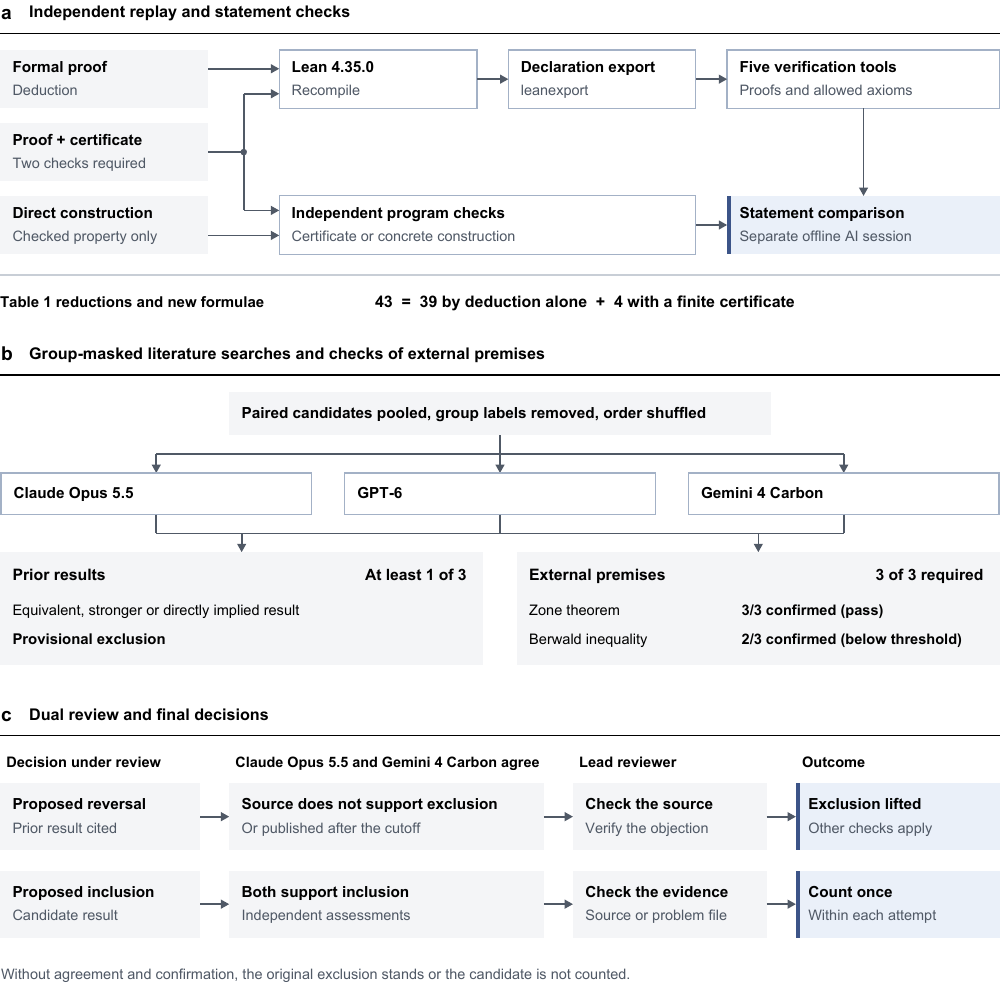}}\par\vspace{13bp}
\noindent\textbf{\sffamily\fontsize{10}{12}\selectfont Extended Data Fig. 4 \textbar{} Formal verification, three literature searches and final inclusion decisions.}\par\vspace{5pt}
\begin{multicols}{2}\fontsize{9.0}{11.35}\selectfont\noindent \textbf{a,}~Independent replay used no generative model. For proofs relying on finite certificates, a program checked the certified properties and Lean checked the deduction. Direct checks of constructions established only the properties tested. A separate offline session compared statements with the verification records. The counts cover reductions and new formulae in Table 1. \textbf{b,}~A precedent found by any one of the three searches justified provisional exclusion. All three had to confirm an external premise. One search could not confirm the Berwald inequality owing to limited access to the source, so Table 1 excludes equation (1). Its proof was completed later (Extended Data Fig. 5). \textbf{c,}~Reversing a literature-based exclusion and approving inclusion both required agreement between independent readers and confirmation by the lead reviewer. Reversal removed only that objection. Results already flagged at consolidation as known or immediate corollaries were ineligible for reversal. Within each attempt we counted equivalent statements once and omitted weaker direct consequences.\par\end{multicols}\par
\endgroup

\clearpage
\pdfbookmark[2]{Extended Data Fig. 5}{extfig5}
\begingroup
\parindent=0pt\parskip=0pt
\noindent\makebox[\linewidth][c]{\includegraphics[width=169.33mm]{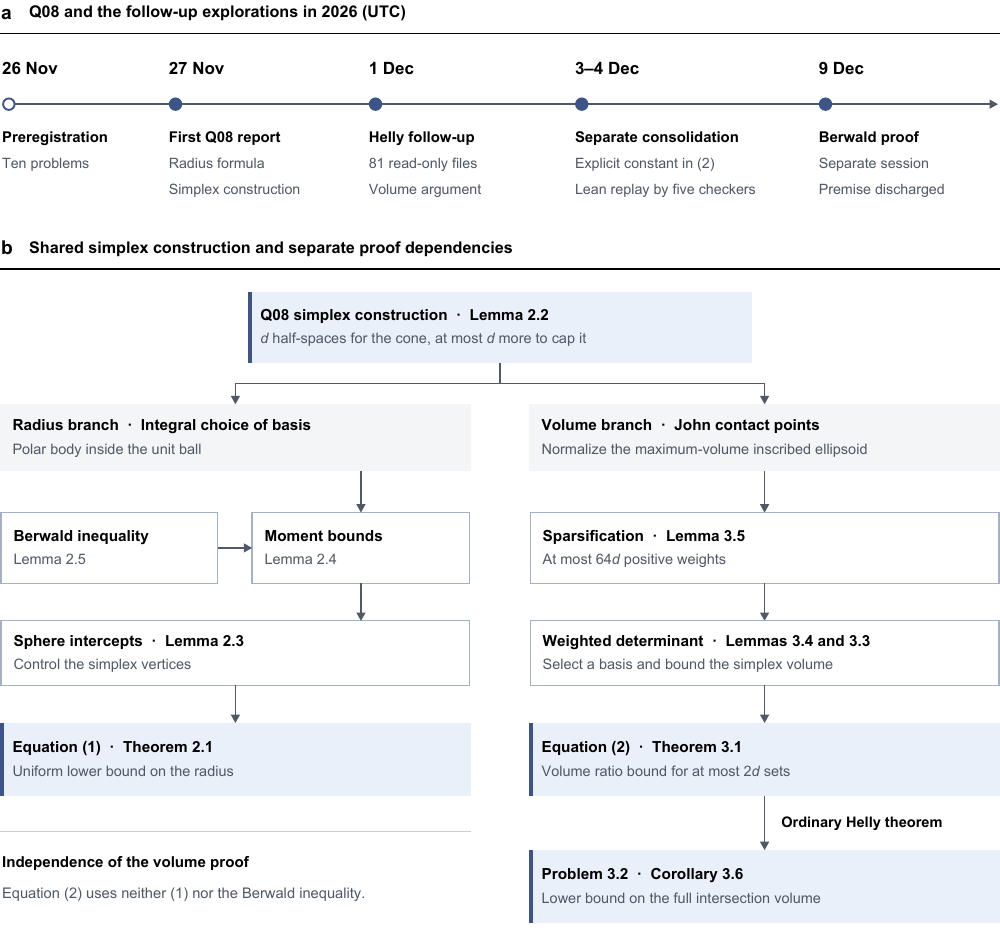}}\par\vspace{13bp}
\noindent\textbf{\sffamily\fontsize{10}{12}\selectfont Extended Data Fig. 5 \textbar{} From the Q08 enclosing simplex to the quantitative Helly problem for volume.}\par\vspace{5pt}
\begin{multicols}{2}\fontsize{9.0}{11.35}\selectfont\noindent \textbf{a,}~The guided Q08 report derived equation~(1). The follow-up task concerned the radius guaranteed by selecting contact points. The research report also gave a volume bound. On 3 December a separate consolidation session derived the explicit constant in equation~(2) and formalized the proof. All five checkers verified it on 4 December. The separate proof of Berwald’s inequality on 9 December completed the formal proof of equation~(1). \textbf{b,}~Arrows link steps in the two arguments. The radius proof bounds distances to the simplex vertices. The volume proof estimates the simplex volume directly. The Helly follow-up gave the order of growth. The consolidation session derived the explicit constant and formalized the proof. For at least $2d$ convex sets, if every $2d$ intersect in volume at least one, applying ordinary Helly to the interiors gives a full intersection of positive volume. If finite, this volume is at least $(32e^3\sqrt d)^{-d}$ by equation (2). Infinite volume satisfies the inequality directly (\mbox{Supplementary Notes 2 and 3}).\par\end{multicols}\par
\endgroup

\clearpage
\pdfbookmark[2]{Extended Data Fig. 6}{extfig6}
\begingroup
\parindent=0pt\parskip=0pt
\noindent\makebox[\linewidth][c]{\includegraphics[width=176mm]{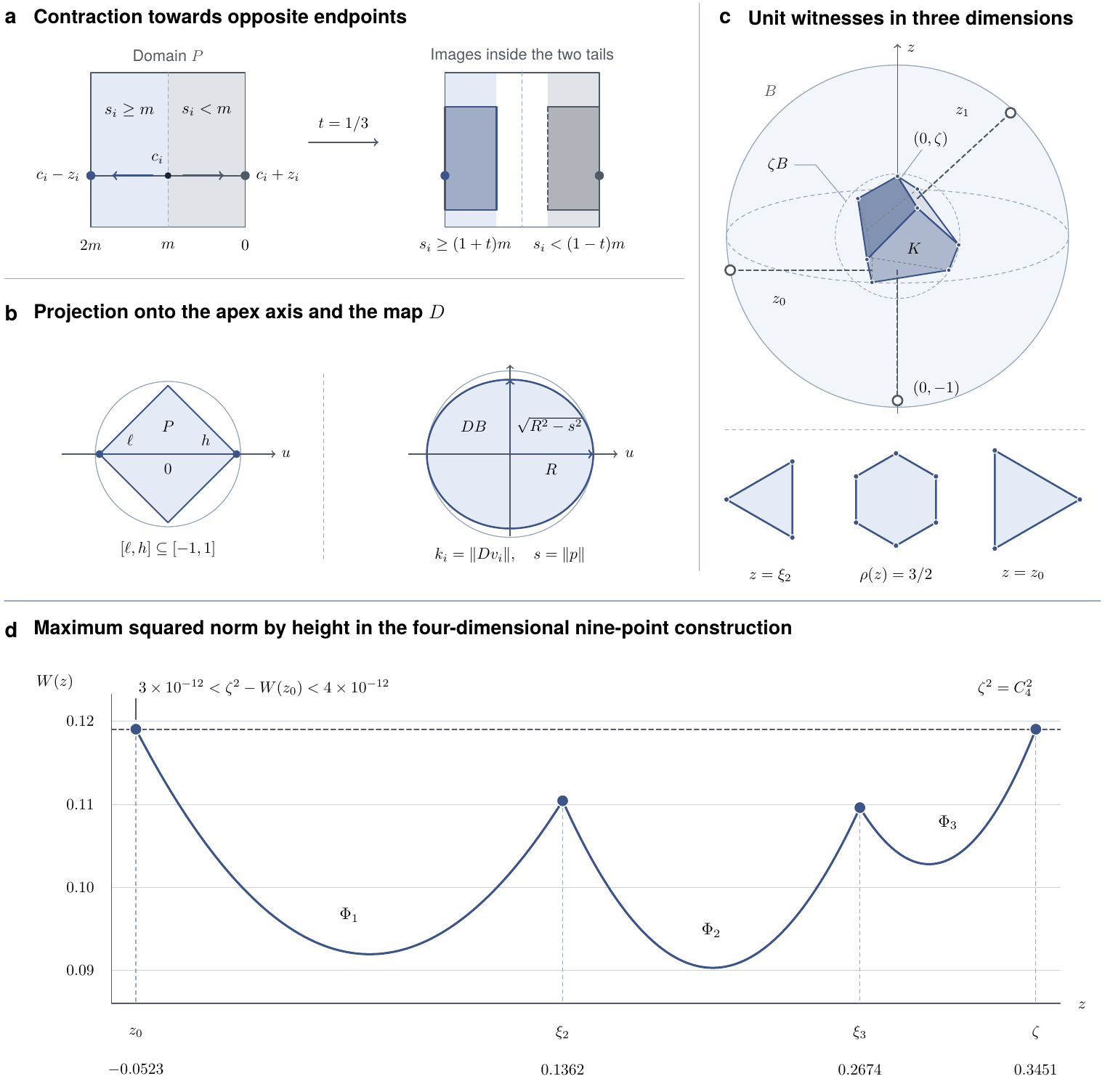}}\par\vspace{13bp}
\noindent\textbf{\sffamily\fontsize{10}{12}\selectfont Extended Data Fig. 6 \textbar{} Geometry of the uniform Steinitz bound and the nine-point construction.}\par\vspace{5pt}
\begin{multicols}{2}\fontsize{9.0}{11.35}\selectfont\noindent \textbf{a,}~The slack $s_i=1-x_1/a$ measures distance from the right edge of $P=[-a,a]^2$ in units of $a$. Its mean is $m=1$. Each half moves one-third of the way towards its corresponding endpoint $c_i\mp z_i$, where the slack is $2m$ or zero. The darker images lie in opposite tails. \textbf{b,}~The polar body $P$ projects onto $[\ell,h]$ along the direction $u$ of the cone apex $p$. For $s=\lVert p\rVert<R$, the map $D$ stretches the unit ball $B$ by $R$ along $u$ and by $\sqrt{R^2-s^2}$ transversely. It expresses the square root $k_i$ as the length of the transformed dual basis vector $Dv_i$. \textbf{c,}~The three-dimensional polytope $K$ lies in the ball $\zeta B$. Removing the base, a lower face or an upper face admits a unit vector (open circles) at height $-1$, $z_0$ or $z_1$, respectively. Below, three horizontal sections share a scale. The fraction $\rho(z)/3$ locates zero between the lower and upper coordinate limits. At $\xi_2$, $\rho=2$. \textbf{d,}~In four dimensions the maximum squared norm $W(z)$ on a section follows three convex quadratics $\Phi_i$. Testing the base $z_0$, the joins $\xi_2,\xi_3$ and the apex $\zeta$ suffices. Only the apex attains $\zeta^2$. The gap at the base is too small to resolve visually (Supplementary Note 2).\par\end{multicols}\par
\endgroup

\clearpage
\pdfbookmark[2]{Extended Data Fig. 7}{extfig7}
\begingroup
\parindent=0pt\parskip=0pt
\noindent\makebox[\linewidth][c]{\includegraphics[width=147mm]{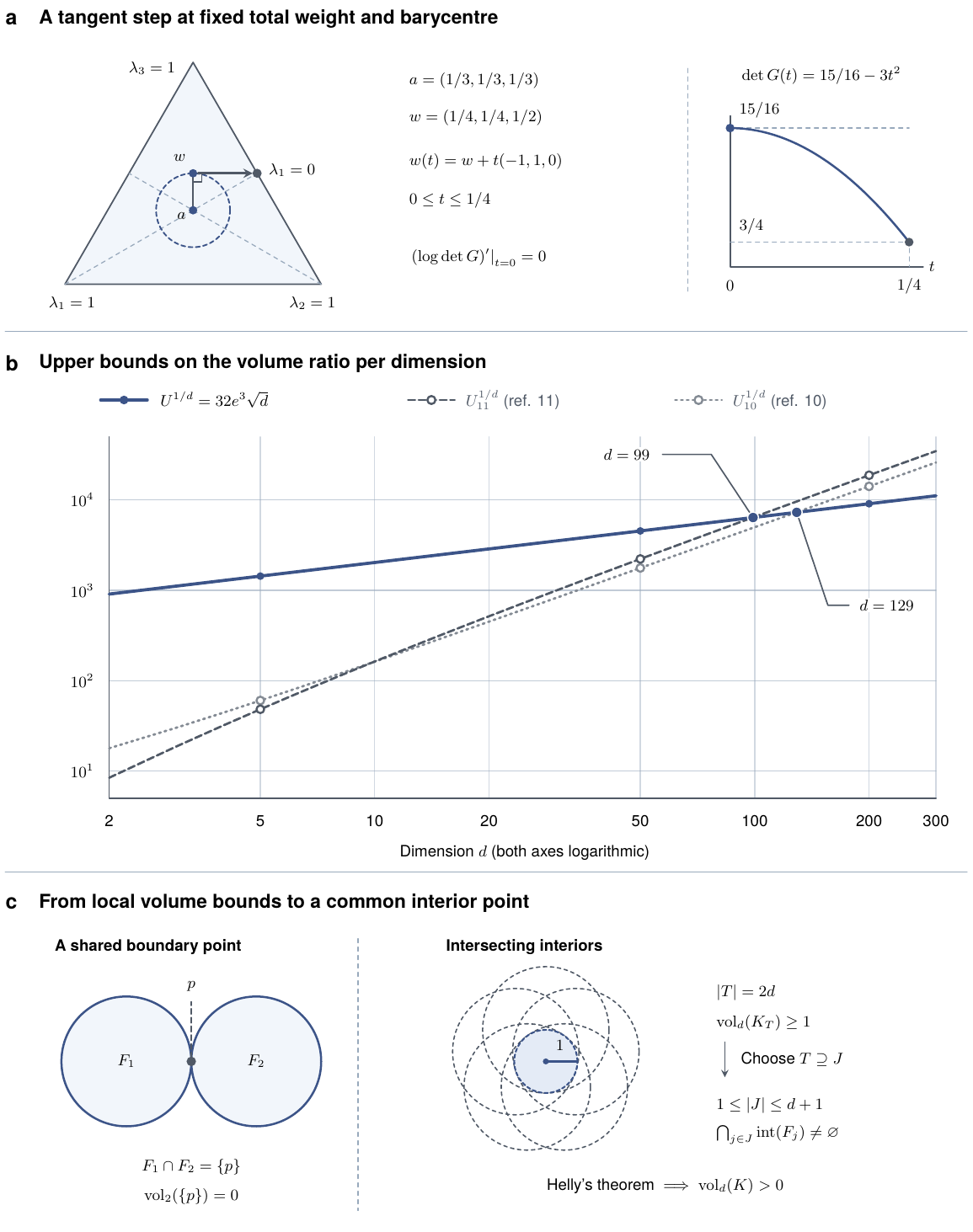}}\par\vspace{13bp}
\noindent\textbf{\sffamily\fontsize{10}{12}\selectfont Extended Data Fig. 7 \textbar{} Contact weights and volume bounds in the quantitative Helly problem.}\par\vspace{5pt}
\begin{multicols}{2}\fontsize{9.0}{11.35}\selectfont\noindent \textbf{a,}~The triangle represents weights on three antipodal pairs of unit vectors with axes $60^\circ$ apart. Each point of pair $i$ has weight $\lambda_i$, with $\sum_i\lambda_i=1$. Total weight stays at two and the barycentre at zero. The dashed circle is a level set of the determinant of the weighted second-moment matrix $G$, centred at the equal weights $a$. A tangent step from $w$ removes a pair at $t=1/4$ with only a quadratic loss in determinant. \textbf{b,}~For at most $2d$ sets, the curves join the $d$th roots of volume-ratio bounds at integer dimensions 2 to 300. The bound $U$ in equation (2) first improves on $U_{11}$ of Almendra-Hernández, Ambrus and Kendall (ref. 11) at $d=99$ and on $U_{10}$ of Brazitikos (ref. 10) at $d=129$. \textbf{c,}~Tangent closed discs share a point but no area. Five open discs of radius two centred at the vertices of a regular pentagon on the unit circle share the open unit disc. In general, extending any subfamily $J$ of at most $d+1$ sets to $2d$ sets indexed by $T$ gives a positive-volume intersection $K_T$ inside the original intersection of $J$. Ordinary Helly applied to the interiors then gives a common open ball in the full intersection $K$ (Supplementary Note 3).\par\end{multicols}\par
\endgroup

\clearpage
\restoregeometry

%% file: supplement.tex
\clearpage
\setcounter{equation}{0}
\setcounter{section}{0}
\renewcommand{\theHequation}{supplement.\arabic{equation}}
\definecolor{SInk}{HTML}{192638}
\definecolor{SAccent}{HTML}{185665}
\definecolor{SSecondary}{HTML}{384F60}
\setlength{\headheight}{15pt}
\setlength{\headsep}{15pt}
\setlength{\parindent}{0pt}
\setlength{\parskip}{4pt plus 1.5pt minus 1pt}
\renewcommand{\thepage}{S\arabic{page}}
\renewcommand{\theequation}{S\arabic{equation}}
\urlstyle{tt}
\newenvironment{recordnote}
  {\par\begingroup\small\color{SSecondary}\leftskip=1em\relax\noindent\ignorespaces}
  {\par\endgroup}
\newcommand{\siinset}[2]{\par\smallskip\begingroup
  \setlength{\fboxsep}{7pt}\setlength{\fboxrule}{.45pt}\noindent\fcolorbox{SAccent!40!white}{SAccent!3!white}{\begin{minipage}{\dimexpr\linewidth-2\fboxsep-2\fboxrule\relax}\raggedright\color{SSecondary}\fontsize{10pt}{12.4pt}\selectfont
    \setlength{\parskip}{1.5pt}\if\relax\detokenize{#1}\relax\else{\sffamily\bfseries\color{SAccent}#1}\par\fi
    #2\par
    \end{minipage}}\par\endgroup\smallskip}
\hypersetup{bookmarksnumbered=true,bookmarksopen=true,bookmarksopenlevel=2}
\setcounter{tocdepth}{3}
\setcounter{secnumdepth}{3}
\newsavebox{\SIrowname}
\newcommand{\SIlimit}[2]{\sbox{\SIrowname}{#2}\ifdim\wd\SIrowname>#1\relax\resizebox{#1}{!}{\usebox{\SIrowname}}\else\usebox{\SIrowname}\fi}
\newcommand{\SIgroup}[2]{\vskip 3.1bp
  {\color{SAccent}\hrule height .65bp}\nobreak
  \nointerlineskip\hbox{\hyperref[note:#1]{\hbox to \linewidth{\vrule width0pt height11.4bp depth4.7bp
    {\sffamily\fontsize{9.2bp}{10bp}\selectfont\bfseries\color{SAccent}#2}\hskip 8bp
    \ifnum#1=2\relax
      \parbox[c]{\dimexpr\linewidth-148bp\relax}{\raggedright\fontsize{10.8bp}{11.7bp}\selectfont\bfseries\color{SInk}\rule{0pt}{10.6bp}\getrefbykeydefault{note:#1}{name}{}\strut}\else
    \SIlimit{\dimexpr\linewidth-148bp\relax}{\fontsize{10.8bp}{12bp}\selectfont\bfseries\color{SInk}\getrefbykeydefault{note:#1}{name}{}}\fi
    \hfil{\sffamily\bfseries\fontsize{9pt}{10bp}\selectfont\color{SAccent}\pageref*{note:#1}\ifnum#1<4\relax--\pageref*{noteend:#1}\fi}}}}}
\newcommand{\SIrow}[4]{\nointerlineskip\hbox{\hyperref[#1]{\hbox to \linewidth{\ifnum#2=1\relax
      \vrule width0pt height8.40bp depth3.0bp
      \hbox to 37bp{\sffamily\bfseries\color{SAccent}\fontsize{9bp}{10bp}\selectfont#3\hfil}\SIlimit{\dimexpr\linewidth-66bp\relax}{\color{SInk}\fontsize{10pt}{10bp}\selectfont#4}\else
      \vrule width0pt height7.42bp depth2.8bp
      \hskip 14bp
      \hbox to 40bp{\sffamily\color{SSecondary}\fontsize{8.55bp}{9bp}\selectfont#3\hfil}\SIlimit{\dimexpr\linewidth-83bp\relax}{\color{SSecondary}\fontsize{9pt}{9.6bp}\selectfont#4}\fi
    \hfil{\color{SAccent}\sffamily\fontsize{8.5bp}{9bp}\selectfont\getpagerefnumber{#1}}}}}}
\newcommand{\SIsection}[2]{\SIrow{sec:#1}{#2}{#1}{\getrefbykeydefault{sec:#1}{name}{}}}
\newcommand{\SIentry}[4]{\SIrow{#1}{3}{#2}{#3}}
\pagestyle{fancy}
\fancyhf{}
\fancyhead[L]{\sffamily\small\color{SAccent}Supplementary Information}
\fancyhead[R]{\sffamily\small\color{SAccent}Supplementary Note~\thesection}
\fancyfoot[L]{\footnotesize\color{SSecondary}\spaceskip=.30em\relax Beyond solution scores: formally verified mathematics from records of unsuccessful AI searches}
\fancyfoot[R]{\sffamily\small\bfseries\color{SAccent}\thepage}

\makeatletter
\renewcommand{\section}{\@startsection{section}{1}{\z@}{-1bp}{6bp}{\normalfont\bfseries\raggedright\fontsize{15.6bp}{19bp}\selectfont}}
\renewcommand{\subsection}{\@startsection{subsection}{2}{\z@}{-7bp}{4bp}{\normalfont\bfseries\raggedright\fontsize{12pt}{15.3bp}\selectfont}}
\renewcommand{\subsubsection}{\@startsection{subsubsection}{3}{\z@}{-5bp}{2bp}{\normalfont\bfseries\raggedright\fontsize{10.95pt}{14bp}\selectfont}}
\makeatother
\newlength{\SIsectionlabel}
\newcommand{\SIshortsection}[1]{
  \section[#1]{\spaceskip=.29em\relax
    \settowidth{\SIsectionlabel}{\thesection\quad}\SIlimit{\dimexpr\linewidth-\SIsectionlabel\relax}{#1}}}
\widowpenalty=4000
\clubpenalty=4000

\setlength{\abovedisplayskip}{8pt plus 2pt minus 3pt}
\setlength{\belowdisplayskip}{8pt plus 2pt minus 3pt}
\setcounter{page}{0}
\savegeometry{SIbody}
\newgeometry{left=15mm,right=15mm,top=12mm,bottom=12mm}
\thispagestyle{empty}
\begingroup\setlength{\parskip}{0pt}
\pdfbookmark[0]{Supplementary Information}{supplement}
{\sffamily\bfseries\large\color{SAccent}Supplementary Information}\hfill{\sffamily\Large\bfseries\color{SAccent}Contents\par}
\vspace{3bp}
{\fontsize{14.4pt}{17.4pt}\selectfont\raggedright\bfseries\color{SInk}\spaceskip=.29em\relax Beyond solution scores: formally verified mathematics\\from records of unsuccessful AI searches\par}
\vspace{4bp}
\SIgroup{1}{Supplementary Note~1}
\SIsection{1.1}{1}
\SIsection{1.1.1}{2}
\SIsection{1.1.2}{2}
\SIsection{1.2}{1}
\SIsection{1.2.1}{2}
\SIsection{1.2.2}{2}
\SIsection{1.3}{1}
\SIsection{1.3.1}{2}
\SIsection{1.3.2}{2}
\SIsection{1.4}{1}
\SIsection{1.5}{1}
\SIgroup{2}{Supplementary Note~2}
\SIsection{2.1}{1}
\SIsection{2.2}{1}
\SIsection{2.3}{1}
\SIsection{2.3.1}{2}
\SIsection{2.3.2}{2}
\SIsection{2.4}{1}
\SIsection{2.4.1}{2}
\SIsection{2.4.2}{2}
\SIsection{2.4.3}{2}
\SIsection{2.4.4}{2}
\SIsection{2.4.5}{2}
\SIsection{2.4.6}{2}
\SIsection{2.4.7}{2}
\SIsection{2.5}{1}
\SIsection{2.6}{1}
\SIsection{2.6.1}{2}
\SIsection{2.6.2}{2}
\SIsection{2.6.3}{2}
\SIsection{2.6.4}{2}
\SIsection{2.6.5}{2}
\SIsection{2.7}{1}
\SIgroup{3}{Supplementary Note~3}
\SIsection{3.1}{1}
\SIsection{3.2}{1}
\SIsection{3.2.1}{2}
\SIsection{3.2.2}{2}
\SIsection{3.3}{1}
\SIsection{3.4}{1}
\SIsection{3.4.1}{2}
\SIsection{3.4.2}{2}
\SIsection{3.5}{1}
\SIsection{3.5.1}{2}
\SIsection{3.5.2}{2}
\SIsection{3.5.3}{2}
\SIsection{3.6}{1}
\SIsection{3.6.1}{2}
\SIsection{3.6.2}{2}
\SIsection{3.7}{1}
\SIsection{3.7.1}{2}
\SIsection{3.8}{1}
\SIsection{3.9}{1}
\SIgroup{4}{Supplementary Note~4}
\SIsection{4.1}{1}
\SIsection{4.2}{1}
\vskip 4bp{\color{SAccent}\hrule height .5pt}\nobreak\vskip 2bp
{\fontsize{9pt}{10.7bp}\selectfont\color{SSecondary}References 1–31 follow the numbering in the main text and Methods. Reference 32 appears on \pageref{sir:32}. Equations (1) and (2) refer to the main text. Supplementary equations run from (S1) to (S47). Paths in the public repository are relative to \nolinkurl{Review_Materials/}.\par}
\endgroup
\loadgeometry{SIbody}
\input{note1.tex}
\clearpage
\input{note2.tex}
\clearpage
\input{note3.tex}
\clearpage
\input{note4.tex}

%% file: note1.tex
\SIshortsection{Two reductions from the records of LPBench~problem~P066}\label{note:1}

\subsection{The tangle-decider conjecture}\label{sec:1.1}

LPBench problem P066 (refs. 6 and 7) asks whether, for each tangle in a finite graph, one can fix a set of vertices that gives the side chosen by the tangle a strict majority at every low-order separation (Problem 1.1 in Albrechtsen et al., ref. 18). If no such set exists, the graph and tangle form a counterexample. The two reductions proved here (Fig. 1c, Propositions 1.1 and 1.2) restrict the search to graphs of higher connectivity or with fewer vertices.

\subsubsection{Separations and tangles}\label{sec:1.1.1}

Let $G$ be a finite simple graph with vertex set $V$. An oriented separation is an ordered pair $(A,B)$ of subsets of $V$ with $A\cup B=V$ and no edge joining $A\setminus B$ to $B\setminus A$. Its inverse is $(B,A)$. The two sides share the \emph{separator} $A\cap B$, whose size is the \emph{order} of the separation. The separation is \emph{proper} if both exclusive parts $A\setminus B$ and $B\setminus A$ are nonempty.

Write $G[A]$ for the subgraph induced by $A$. Both ends of each edge lie together in $A$ or together in $B$, since otherwise the edge would join the two exclusive parts. Thus $G=G[A]\cup G[B]$.

For an integer $k\geq0$, a tangle $\tau$ of order $k$ is a set of oriented separations of order less than $k$ satisfying the following two axioms. For $(A,B)\in\tau$, call $A$ the small side and $B$ the large side.

\begin{enumerate}[leftmargin=*,itemsep=4pt]
\item \textbf{Unique orientation.} For each separation of order less than $k$, exactly one of $(A,B)$ and $(B,A)$ belongs to $\tau$.
\item \textbf{No three small sides cover the graph.} For any three members $(A_i,B_i)$ of $\tau$, with repetitions allowed,
\[
 G[A_1]\cup G[A_2]\cup G[A_3]\ne G.
\]
A cover must include every vertex, even an isolated one, and both ends of every edge must lie together in at least one $A_i$.
\end{enumerate}

\textbf{The full vertex set can only be a large side.} For any $T\subseteq V$ with $|T|<k$, the pair $(V,T)$ is an improper separation because $T\setminus V$ is empty. Its order is $|V\cap T|=|T|$. If $(V,T)\in\tau$, taking it three times gives $G[V]\cup G[V]\cup G[V]=G$, contrary to axiom 2. Axiom 1 therefore forces $(T,V)\in\tau$. We use this fact in Section 1.4.

\subsubsection{Deciding sets and cancellation of votes}\label{sec:1.1.2}

A fixed unweighted set $X\subseteq V$ \emph{decides} $\tau$ if $|X\cap A|<|X\cap B|$ for every $(A,B)\in\tau$. Each selected vertex in the separator contributes one vote to each side, so the comparison depends only on the two exclusive parts.
\[
 |X\cap A|<|X\cap B|
 \quad\Longleftrightarrow\quad
 |X\cap(A\setminus B)|<|X\cap(B\setminus A)|.
\]

\clearpage
\subsection{Earlier tangle reductions and statements of Propositions~1.1~and~1.2}\label{sec:1.2}

Passing from a tangle on $G$ to a tangle on a smaller graph $H$ is only the first step in reducing a counterexample. We also need to lift a deciding set from $H$ back to $G$. By contraposition, if the original tangle has no deciding set, neither does the smaller one.

\subsubsection{Earlier tangle reductions and lifting deciding sets}\label{sec:1.2.1}

Albrechtsen et al. (ref. 18, Theorem 1) reduce the problem to a connected topological minor whose number of edges is bounded in terms of the tangle order alone. They show that a deciding set on this minor lifts to the original graph. Two operations in their proof are particularly relevant here. Lemmas 3.3 and 8.3 treat passage to a connected component. Lemmas 3.5 and 8.2 treat suppression of a single vertex of degree two, which deletes the vertex and joins its two neighbours.

A step in Lemma 8.2 explains the difficulty with the new edge. If the two neighbours $x,y$ lie in opposite exclusive parts of a separation, their common neighbour must lie in its separator. Deleting that vertex frees a place in the separator. One can then add $y$ to the small side to accommodate the edge $xy$ without increasing the order. When we discard a whole subgraph, there need be no single vertex adjacent to both $x$ and $y$.

Robertson and Seymour (ref. 19) use separations into subgraphs. Given a tangle of order at least two, their result (8.3) on p. 175 constructs a tangle of the same order after replacement along a fixed boundary, provided the resulting separation is “titanic” in their sense. Their result (8.5) on p. 177 allows deletion of fewer vertices than the order of the tangle, lowering its order by the number deleted. Even one deletion therefore requires an initial order of at least two. Neither result specifies how to lift a majority vote.

\subsubsection{Statements of the two reductions (Propositions~1.1~and~1.2)}\label{sec:1.2.2}

\textbf{Proposition 1.1 (preserving the order).} Let $k\geq 3$. If there is a counterexample of order $k$, there is one of the same order in a graph with no proper separation of order at most two.

In \hyperref[onea]{Section 1.3} we choose a proper separation of minimum order. If its order is at most two, we discard all vertices exclusive to its small side, however many there are, and complete the separator to a clique on the retained side. A deciding set $X$ on the smaller graph lifts unchanged. The key is to find at least one separator vertex in the discarded part whenever the new edge crosses a separation.

For graphs on at least four vertices, the structural condition in Proposition 1.1 is equivalent to 3-connectivity. A proper separation of order at most two would disconnect the graph on deletion of its separator. Conversely, if deleting at most two vertices disconnects the graph, split the remaining components into two nonempty groups and put the deleted vertices back on both sides. This gives a proper separation of order at most two.

\textbf{Proposition 1.2 (lowering the order).} Let $k\geq 0$ and let $z$ be adjacent to every other vertex of $G$. If a tangle of order $k+1$ in $G$ has no deciding set, then some tangle of order $k$ in $G-z$ has no deciding set.

In \hyperref[oneb]{Section 1.4} we construct the lower-order tangle using the vertex separations of P066. If $X$ decides this tangle, adding $z$ suffices. The set $X\cup\{z\}$ works for both proper and improper separations of $G$.

\clearpage
\subsection{Reduction along a proper separation of minimum order (proof~of~Proposition~1.1)}\label{sec:1.3}\label{onea}

\textbf{Proof of Proposition 1.1.} Choose a counterexample $(G,\tau)$ of order $k$ with as few vertices as possible. Suppose $G$ has a proper separation of order at most two. Among all proper separations of $G$, choose any one of minimum order and write it as $(A,B)$ in the orientation chosen by $\tau$. This is possible because $|A\cap B|\leq 2<k$.

Let $S=A\cap B$. Form $H$ from $G[B]$ by completing $S$ to a clique. If $|S|\leq 1$, nothing changes. If $S=\{x,y\}$, the only change we can make is to add $xy$ when it is missing. As $A\setminus B$ is nonempty, $H$ has fewer vertices than $G$. We first construct a tangle $\sigma$ of order $k$ on $H$ and then show that any set deciding $\sigma$ also decides $\tau$.

\subsubsection{Step 1. Inducing a tangle of order \texorpdfstring{$k$}{k} on the reduced graph \texorpdfstring{$H$}{H}}\label{sec:1.3.1}

\textbf{Excluding a conflict.} With $(A,B)\in\tau$ fixed as above, for any $(C,D),(E,F)\in\tau$ we have
\begin{equation*}
 D\cap B\nsubseteq E. \tag{*}\label{eq:torso-conflict}
\end{equation*}
Otherwise the three small sides $A,C,E$ would cover $G$. Each vertex outside $B$ lies in $A\setminus B$ and has no neighbour in $B\setminus A$. Thus every edge incident with such a vertex lies in $G[A]$. All remaining edges have both ends in $B$. As $(C,D)$ is also a separation, each edge of $G[B]$ has both ends in $C$ or both ends in $D\cap B$. In the latter case the edge lies in $G[E]$ under the contrary assumption. Every vertex in $B$ also belongs to $C$ or $D\cap B$, so even isolated vertices are covered. This contradicts axiom 2.

\textbf{Extending a separation.} Let $(U,W)$ be a separation of $H$ of order less than $k$. As a clique, $S$ cannot meet both exclusive parts. At least one side therefore contains all of $S$. We extend the separation by adding $A$ to such a side.
\[
 \begin{array}{ll}
 \text{If }S\subseteq U,&\text{take }(U\cup A,W),\\
 \text{if }S\subseteq W,&\text{take }(U,W\cup A).
 \end{array}
\]
Each extension adds only vertices in $A\setminus B$. The opposite exclusive part lies in $B\setminus A$, so no edge joins it to an added vertex. The separator remains $U\cap W$, preserving the order. If only one side contains $S$, the rule gives one extension. If $S\subseteq U\cap W$, it gives both.

\textbf{Choosing an orientation.} Put $(U,W)$ in $\sigma$ if at least one of these extensions belongs to $\tau$. Axiom 1 guarantees a choice in at least one direction. If both directions were chosen, take members $(C,D)$ and $(E,F)$ of $\tau$ extending $(U,W)$ and $(W,U)$, respectively. Then $D\cap B=W=E\cap B$, contrary to \eqref{eq:torso-conflict}. Thus the direction is unique. In particular, if $(U,W)\in\sigma$, every extension given by the rule belongs to $\tau$. Otherwise its inverse would also put $(W,U)$ in $\sigma$.

Suppose three small sides of $\sigma$ cover $H$. One contains all of $S$. For $|S|=2$ this follows by covering the edge between the two vertices, for $|S|=1$ by covering the vertex, and for $S=\varnothing$ we may use any side. Add $A$ to that small side and use any available extension above for each of the other two separations. All three extensions belong to $\tau$. Their small sides still cover $G[B]$ and the first also covers $G[A]$. This would cover $G$, a contradiction. Hence $\sigma$ is a tangle of order $k$ on $H$.

\clearpage
\subsubsection{Step 2. Preserving separation order across the added edge and lifting~the~deciding~set}\label{sec:1.3.2}

If $\sigma$ had no deciding set, $(H,\sigma)$ would be a counterexample of the same order with fewer vertices. Thus $\sigma$ has a deciding set $X\subseteq B$. Fix any $(C,D)\in\tau$. To compare the votes of $X$ in the two graphs, we seek a separation $(C',D')$ of $H$ such that
\[
 C\cap B\subseteq C',\qquad D'=D\cap B,\qquad |C'\cap D'|\leq |C\cap D|.
\]
Since $X\subseteq B$, these conditions keep the vote count on the large side fixed and prevent any decrease on the small side. A strict majority for the large side in $H$ will therefore imply a strict majority in the original separation.

If $S\subseteq C$ or $S\subseteq D$, use $(C\cap B,D\cap B)$. Any new edge still has both ends on one side. Otherwise $S$ consists of two vertices $x\in C\setminus D$ and $y\in D\setminus C$. The edge $xy$ cannot be present in $G$, but completing $S$ added it to $H$. Direct restriction to $B$ now leaves an edge between the exclusive parts.

\textbf{Restriction to $B$ removes at least one separator vertex.} Suppose instead that $C\cap D\subseteq B$. As $(A,B)$ is proper, we can choose $u\in A\setminus B$. Temporarily label $C,D$ as $E,F$ with $u\in E$, irrespective of their orientation. Since $E\cap F=C\cap D\subseteq B$ and $u\notin B$, we have $u\notin F$. Consider
\[
 (A\cap E,\ B\cup F).
\]

This is a proper separation of $G$. First, every vertex outside $B\cup F$ belongs to $A\cap E$, so the sides cover $V$. A vertex exclusive to the first side lies in both $A\setminus B$ and $E\setminus F$. A vertex exclusive to the second is outside $A$ or outside $E$, so it lies in $B\setminus A$ or $F\setminus E$. An edge joining these exclusive parts would cross one of the original separations. Finally, the first exclusive part contains $u$ and the second contains the nonempty set $B\setminus A$.

The separator of this proper separation is
\[
 (A\cap E)\cap(B\cup F)=(S\cap E)\cup(A\cap E\cap F)=S\cap E,
\]
where the last equality uses $E\cap F\subseteq B$. Exactly one of $x,y$ belongs to $E$. The order is therefore $1<2=|S|$, contradicting the minimum order of $(A,B)$. This proves that $(C\cap D)\setminus B\ne\varnothing$.

\textbf{Adding $y$ to the small side.} Set $C'=(C\cap B)\cup\{y\}$ and $D'=D\cap B$. Now $x,y$ both lie in $C'$. Each old edge of $G[B]$ still lies entirely on one side, so this is a separation of $H$. Let $r=|(C\cap D)\setminus B|\geq1$. Since $y\in D\cap B$ and $y\notin C$,
\[
 \begin{aligned}
 C'\cap D'&=(C\cap D\cap B)\cup\{y\},\\
 |C'\cap D'|&=|C\cap D\cap B|+1=|C\cap D|-r+1\\
 &\leq (|C\cap D|-1)+1=|C\cap D|<k.
 \end{aligned}
\]

\textbf{Lifting the deciding set.} In both cases $(C',D')\in\sigma$. Otherwise an extension $(P,Q)$ of $(D',C')$ would belong to $\tau$, giving $D\cap B=D'\subseteq P$, contrary to \eqref{eq:torso-conflict}. As $X\subseteq B$, restricting either side to $B$ leaves its votes unchanged. Using $C\cap B\subseteq C'$, the fact that $X$ decides $\sigma$, and $D'=D\cap B$ in turn gives
\[
 |X\cap C|=|X\cap(C\cap B)|\leq|X\cap C'|<|X\cap D'|=|X\cap D|.
\]
Thus $X$ decides $\tau$, contradicting the choice of a counterexample.\unskip\nobreak\enspace\(\square\)

\clearpage
\subsection{Reduction by deleting a universal vertex (proof~of~Proposition~1.2)}\label{sec:1.4}\label{oneb}

\textbf{Proof of Proposition 1.2.} Let $\tau$ be a tangle of order $k+1$ on $G$, let $z$ be adjacent to every other vertex, and set $H=G-z$. We first restrict the tangle to $H$ and then lift a deciding set back to $G$.

\textbf{Constructing the lower-order tangle.} For each separation $(U,W)$ of $H$ of order less than $k$, set
\[
 (U,W)\in\sigma\quad\Longleftrightarrow\quad(U\cup\{z\},W\cup\{z\})\in\tau.
\]
Adding $z$ to both sides leaves the exclusive parts unchanged. The separator becomes $(U\cap W)\cup\{z\}$, so the order increases by one and remains below $k+1$. This operation commutes with reversal, so $\sigma$ chooses exactly one direction. If three small sides of $\sigma$ covered $H$, adding $z$ to each would also cover every edge $zv$, since at least one of those sides contains $v$. This would cover $G$, contrary to axiom 2. Thus $\sigma$ is a tangle of order $k$.

\textbf{Lifting the deciding set.} Suppose $X$ decides $\sigma$ and put $Y=X\cup\{z\}$. For any $(C,D)\in\tau$, we compare the votes of $Y$ in two cases.

\textbf{Both sides contain $z$.} Deleting $z$ from both sides gives a separation $(U,W)$ of order $|C\cap D|-1<k$, which belongs to $\sigma$ by definition. Adding $z$ back gives each side one more vote, so
\[
 |Y\cap C|=|X\cap U|+1<|X\cap W|+1=|Y\cap D|.
\]

\textbf{Only one side contains $z$.} The opposite exclusive part is empty, since any vertex there would have an edge to $z$ across the separation. Thus the side containing $z$ is $V$. By Section 1.1 this cannot be the small side, so $D=V$ and $z\notin C$. Here $C\setminus D$ is empty, whereas $D\setminus C$ may contain other vertices besides $z$.

The separator of $(C,V)$ is $C$ itself, so its order is $|C|\leq k$. If $|C|=k$, deleting $z$ from the large side gives $(C,V\setminus\{z\})$ with the same separator $C$ because $z\notin C$. The order is still $k$, whereas $\sigma$ orients only separations of order strictly less than $k$. We can count votes directly even in this case. Since $Y\cap C\subseteq X$ and $Y\cap V=Y$,
\[
 |Y\cap C|\leq |X|<|X|+1=|Y\cap V|.
\]
Hence $Y$ decides $\tau$. The proposition follows by contraposition. For $k=0$, a tangle of order zero has no separations to orient, so we may take $X=\varnothing$.\unskip\nobreak\enspace\(\square\)

\subsection{Source records and Lean verification modules}\label{sec:1.5}
\siinset{}{Both ideas occur in the second P066 session in ref. 7. A single consolidation session completed both proofs. Relative to \nolinkurl{study_data_and_preregistration/}, see \nolinkurl{provenance/lpbench/P066_context.json} for the excerpts. Line numbers refer to files in \nolinkurl{analysis/P066/record_text/} generated by \nolinkurl{analysis/eng_lpb01/convert_records.py}. The Lean files are under \nolinkurl{lean_verification/} in the public repository.\par
\textbf{Proposition 1.1 (R2).} For splitting and completing the separator, see \nolinkurl{01_messages.txt}, \nolinkurl{/messages/147} (lines 5648–5654) and \nolinkurl{/messages/165} (lines 6759–6771). For deletion of a vertex of degree at most two when $k\geq4$, see \nolinkurl{03_handoffs.txt}, lines 75 and 120–121. The general lift and reduction are \nolinkurl{voter_from_side} and \nolinkurl{reduce_to_no_small_split} in \nolinkurl{Torso.lean}.\par
\textbf{Proposition 1.2 (R4).} For the universal vertex, see \nolinkurl{01_messages.txt}, \nolinkurl{/messages/145} (lines 5457–5459). The vote calculation is in \nolinkurl{cone_decider} in \nolinkurl{Cone.lean} and the reduction in \nolinkurl{universal_reduction} in \nolinkurl{Apex.lean}.}\label{noteend:1}

%% file: note2.tex
\begingroup
\fontsize{10.95pt}{13.0pt}\selectfont\setlength{\parskip}{3pt plus 1pt minus 1pt}\abovedisplayskip=5.5bp \belowdisplayskip=5.5bp \abovedisplayshortskip=3bp \belowdisplayshortskip=4bp
\section{Uniform radius lower bound, lifting reduction and constructive~bounds for the quantitative~Steinitz~problem}\label{note:2}
\subsection{The original problem and the uniform bound (Theorem 2.1)}\label{sec:2.1}

Preregistered problem Q08 asks for the largest concentric ball guaranteed by retaining at most eight of up to twelve points whose convex hull contains the four-dimensional unit ball. Sections 2.1–2.5 prove the uniform bound for all finite inputs (Theorem 2.1). Section 2.6 proves the three results in Table 1 for Q08, namely lifting (Proposition 2.6), the zone bound (Proposition 2.7) and the explicit upper bound (Proposition 2.8).

\textbf{Definition.} For integers $d\geq1$ and $m\geq d+1$, let $B$ be the closed unit ball centred at the origin in $\mathbb R^d$. Write $s(d,m)$ for the largest $r\geq0$ such that every $Q$ with $|Q|\leq m$ and $B\subseteq\operatorname{conv}Q$ admits $S\subseteq Q$ with $|S|\leq2d$ and $rB\subseteq\operatorname{conv}S$. The uniform radius for arbitrary finite inputs is $s(d)=\inf_{m\geq d+1}s(d,m)$.

\textbf{Existence of the maximum.} For fixed $Q$, Carathéodory’s theorem gives a selection of at most $d+1\leq2d$ points whose hull contains the origin. Each such hull is compact, so its feasible radii form a closed interval starting at zero. The finite union over all admissible selections is therefore $[0,R(Q)]$. Intersecting over all $Q$ gives $[0,\inf_Q R(Q)]$, whose right endpoint is $s(d,m)$.

\textbf{Theorem 2.1.} Let $d\geq 3$ and $N=2d$. Every finite $Q\subset \mathbb{R}^{d}$ with $B\subseteq \operatorname{conv}Q$ contains a set $S$ of at most $2d$ points such that $L_{d}B\subseteq \operatorname{conv}S$, where
\begin{equation*}\tag{1}\label{eq:1}
  L_{d}=\frac{1}{d+\sqrt{d^{2}+K_{d}}},\quad K_{d}=\frac{N(N-3)}{N+1}-\frac{2}{(d+1)(d+2)}-\frac{2}{N^{2}(N^{2}-1)}.
\end{equation*}

Thus $s(d,m)\geq s(d)\geq L_d$ for every $m\geq d+1$, without symmetry or general position assumptions.

\subsection{Asymptotic order of \texorpdfstring{$L_d$}{Ld} and comparison with earlier \texorpdfstring{$2d$}{2d}-point bounds}\label{sec:2.2}

Since $N(N-3)/(N+1)=N-4+4/(N+1)$ and each subtracted term in (1) is less than $2/(N+1)$, we have $0<N-4<K_d<N$. Setting $R=1/L_d$ gives $(R-d)^2=d^2+K_d$. Expanding and using $R-N=K_d/R$ yields
\begin{equation}\label{eq:S1}
  R^{2}=NR+K_{d},\quad N<R<N+1,\quad \frac{1}{2d+1}<L_{d}<\frac{1}{2d}.
\end{equation}
It follows immediately that $dL_d\to 1/2$. All comparisons below fix the ball centre and retain at most $2d$ original points.

\textbf{Bounded input size.} Ivanov (ref. 23) translates the polar so that the $n\leq m$ vertices of its new polar sum to zero. The sum of the $d$ basis vertices is the negative of the sum of the remaining $n-d$ vertices. Expressing the latter sum as $(n-d)$ times their centroid introduces a factor of up to $m-d$. The resulting bound $1/[2(m+d)+1]$ deteriorates with $m$. For $m=3d$ it is $1/(8d+1)$. For Q08,
\begin{equation*}
  s(4,12)\geq L_{4}=\frac{1}{4+\sqrt{205403/10080}}>\frac{1}{9}>\frac{1}{33}.
\end{equation*}

\textbf{Arbitrary finite inputs.} Ivanov and Naszódi (ref. 8, proof of Theorem 3) translate the polar to control Minkowski asymmetry. For the translated body $C$, the least $\lambda$ with $-C\subseteq\lambda C$ is at most $d$. The approximation factor $(\lambda+2)d$ can thus grow quadratically, giving a uniform radius bound of $1/[2d(d+2)+1]$.

We keep the origin fixed and choose a basis by integrating the product of just its $d$ slacks over the polar. Helly’s theorem supplies at most $d$ further constraints to close the cone. This avoids both the count of remaining vertices and the asymmetry factor, improving the previous uniform guarantee by a factor asymptotic to $d$. The conjectured guarantee of $c/\sqrt d$ for an absolute $c>0$ remains open (Bárány, Katchalski and Pach, refs. 8 and 9).

\clearpage
\fontsize{10.95pt}{14.2pt}\selectfont\setlength{\parskip}{3pt plus 1pt minus 1pt}\abovedisplayskip=8bp \belowdisplayskip=8bp \abovedisplayshortskip=3bp \belowdisplayshortskip=4bp
\subsection{Enclosing simplex cap on the polar cone and spherical-intercept criterion (Lemmas~2.2~and~2.3)}\label{sec:2.3}

Given a finite family $u_{1},\ldots ,u_{m}\in \mathbb{R}^{d}$, let $s_{j}(x)=1-\langle u_{j},x\rangle$ be the slack of constraint $j$. Write
\begin{equation*}
  H_{j}=\{x:s_{j}(x)\geq 0\},\quad P_{S}=\bigcap_{j\in S}H_{j},\quad P=\bigcap_{j=1}^{m}H_{j}.
\end{equation*}
For $Q=\{u_1,\ldots,u_m\}$ we have $P=(\operatorname{conv}Q)^\circ$, where $K^\circ=\{x:\langle x,y\rangle\leq1\text{ for all }y\in K\}$. A zero vector imposes no constraint. The origin is interior to $P$ because the finitely many inequalities hold strictly there.

\textbf{From an enclosing ball to an inscribed ball.} Write $Q_S=\{u_j:j\in S\}$. If $R>0$ and $P_S\subseteq RB$, then $S$ is nonempty and $\operatorname{conv}Q_S$ is compact. If this hull missed the origin, strict separation would give a nonzero vector $v$ with $\langle v,u_j\rangle<0$ for every $j\in S$. The entire ray $[0,\infty)v$ would lie in $P_S$, contradicting boundedness. Polarity reverses inclusions, and the bipolar theorem applies to the closed convex hull containing the origin. Hence
\begin{equation}\label{eq:S2}
 P_S\subseteq RB\quad\Longrightarrow\quad
 R^{-1}B=(RB)^\circ\subseteq P_S^\circ
 =(\operatorname{conv}Q_S)^{\circ\circ}=\operatorname{conv}Q_S.
\end{equation}

\subsubsection{Closing the cone (Lemma 2.2)}\label{sec:2.3.1}
\textbf{Lemma 2.2 (closing the cone).} Suppose the first $d$ vectors are independent. Let $U$ have rows $u_{i}^{\top}$, let $v_{i}$ be column $i$ of $U^{-1}$ and put $p=\sum_{i=1}^{d}v_{i}$. Suppose positive numbers $\alpha_{1},\ldots ,\alpha_{d}$ satisfy
\begin{equation}\label{eq:S3}
  \sum_{i=1}^{d}\alpha_{i}s_{i}(x)\leq 1\quad (x\in P).
\end{equation}

Then some $S$ containing the first $d$ indices satisfies $\lvert S\rvert \leq 2d$ and
\begin{equation}\label{eq:S4}
  \begin{gathered}
P\subseteq P_{S}\subseteq \Delta =\operatorname{conv}\{p,p-\alpha_{1}^{-1}v_{1},\ldots ,p-\alpha_{d}^{-1}v_{d}\}, \\
\operatorname{vol}_{d}(\Delta)=\frac{1}{d!\lvert \det U\rvert \prod_{i=1}^{d}\alpha_{i}}.
\end{gathered}
\end{equation}

\textbf{Proof.} We have $(Ux)_i=\langle u_i,x\rangle=1-s_i(x)$. Multiplying on the left by $U^{-1}$ gives
\[
 p=U^{-1}\mathbf 1=\sum_i v_i,\qquad x=p-\sum_i s_i(x)v_i.
\]
The first $d$ half-spaces therefore form a cone with apex $p$ and rays in the directions $-v_i$. Set $\lambda_i=\alpha_i s_i(x)$. The part of the cone satisfying \eqref{eq:S3} maps onto the standard simplex $\lambda_i\geq0,\ \sum_i\lambda_i\leq1$. The absolute Jacobian determinant of $x\mapsto\lambda$ is $|\det U|\prod_i\alpha_i$. Dividing the volume $1/d!$ of the standard simplex by this factor gives \eqref{eq:S4}.

Adjoin the open half-space $\sum_{i=1}^{d}\alpha_{i}s_{i}(x)>1$. By \eqref{eq:S3} the enlarged family has empty intersection. By Helly’s theorem some subfamily of at most $d+1$ members has empty intersection. It includes the new member because all the original half-spaces contain the origin. The other at most $d$ constraints thus enforce \eqref{eq:S3}. Adjoining the first $d$ constraints gives $S$. The closing facet need not be an input facet. \unskip\nobreak\enspace\(\square\)

\textbf{An alternative cap.} For compact $P$, translate the cap to a supporting position. Its normalized outward normal lies on a proper face of $P^\circ$. Carathéodory’s theorem in that face selects at most $d$ original constraints.

\clearpage
\fontsize{10.95pt}{14.8pt}\selectfont\setlength{\parskip}{3pt plus 1pt minus 1pt}\abovedisplayskip=8bp \belowdisplayskip=8bp \abovedisplayshortskip=3bp \belowdisplayshortskip=4bp
\subsubsection{From the rays of the cone to a radius guarantee (Lemma 2.3)}\label{sec:2.3.2}

\textbf{Lemma 2.3 (intercepts on a sphere).} In the notation of Lemma 2.2 take $R>\lVert p\rVert$ and set
\begin{equation*}
  \delta =R^{2}-\lVert p\rVert^{2},\quad b_{i}=\langle p,v_{i}\rangle ,\quad k_{i}=\sqrt{\delta \lVert v_{i}\rVert^{2}+b_{i}^{2}}.
\end{equation*}

If the slacks satisfy
\begin{equation}\label{eq:S5}
  \sum_{i=1}^{d}s_{i}(x)k_{i}+\langle p,x\rangle \leq R^{2}\quad (x\in P),
\end{equation}
then there is a selection of at most $2d$ original vectors whose convex hull contains $R^{-1}B$.

\textbf{Proof.} On the ray $p-tv_{i}$, the equation $\lVert p-tv_{i}\rVert^{2}=R^{2}$ has a unique positive solution
\begin{equation*}
  T_{i}=\frac{k_{i}+b_{i}}{\lVert v_{i}\rVert^{2}}=\frac{\delta}{k_{i}-b_{i}}.
\end{equation*}
Take $\alpha_i=1/T_i$, so that $\delta/T_i=k_i-b_i$. To check \eqref{eq:S3}, take the inner product of $\sum_i s_i(x)v_i=p-x$ with $p$. This gives
\[
 \sum_i s_i(x)b_i=\lVert p\rVert^2-\langle p,x\rangle.
\]
Substituting this identity and $\delta=R^2-\lVert p\rVert^2$ cancels the two terms in $\lVert p\rVert^2$.
\[
\begin{aligned}
 \delta\left(\sum_i\frac{s_i(x)}{T_i}-1\right)
 &=\sum_i s_i(x)k_i-\sum_i s_i(x)b_i-\delta\\
 &=\sum_i s_i(x)k_i-\lVert p\rVert^2+\langle p,x\rangle-R^2+\lVert p\rVert^2\\
 &=\sum_i s_i(x)k_i+\langle p,x\rangle-R^2.
\end{aligned}
\]

Since $\delta>0$, condition \eqref{eq:S5} is equivalent to \eqref{eq:S3} for this choice of coefficients. The apex $p$ lies inside the ball and the other vertices $p-T_i v_i$ lie on its boundary. Convexity gives $\Delta\subseteq RB$. Now apply \eqref{eq:S4} and \eqref{eq:S2}.\unskip\nobreak\enspace\(\square\)

Section 2.4 verifies \eqref{eq:S5} for $P\subseteq B$, proving Theorem 2.1 by Lemma 2.3. The selected constraints may cut the cone more tightly than the cap through the spherical intercepts.

\siinset{Proof outline for Theorem 2.1}{\textbf{1.}\enspace Use row exchanges for the scaled vectors \eqref{eq:S7} and integration for the normalized slacks \eqref{eq:S8}.\par
\textbf{2.}\enspace Use second moments to control the projection along the apex direction and verify \eqref{eq:S5}.\par
\textbf{3.}\enspace Apply Lemma 2.3 to cap the cone and use polarity to recover a concentric ball of radius $L_d$.}

\clearpage
\fontsize{10.95pt}{12.95pt}\selectfont\setlength{\parskip}{3pt plus 1pt minus 1pt}\abovedisplayskip=5.5bp \belowdisplayskip=5.5bp \abovedisplayshortskip=3bp \belowdisplayshortskip=4bp
\subsection{Uniform radius estimate for arbitrary finite point sets (Lemma~2.4~and~proof~of~Theorem~2.1)}\label{sec:2.4}

\textbf{Berwald’s second-moment inequality (\hyperref[sec:2.5]{Lemma 2.5}).} Let $Y$ be uniform on a convex body in $\mathbb R^n$, $n\geq1$. If a continuous $f:\mathbb R^n\to\mathbb R$ is nonnegative and concave there, then
\[(n+2)\mathbb E[f(Y)^2]\leq 2(n+1)(\mathbb E[f(Y)])^2.\]
As $B\subseteq\operatorname{conv}Q$, the compact body $P=(\operatorname{conv}Q)^\circ$ lies in $B$. Below, $i$ ranges over the $d$ basis vectors, as do sums and products without explicit ranges.

\subsubsection{Choosing a basis by row exchanges}\label{sec:2.4.1}
Since $\operatorname{conv}Q$ contains a ball with nonempty interior, $Q$ spans $\mathbb R^d$ and contains $d$ linearly independent vectors.
Among matrices $U$ whose rows form a basis drawn from the input, choose one maximizing $\frac{\lvert \det U\rvert}{J}$ and relabel its rows as the first $d$ vectors. Here
\begin{equation*}
  g(y)=\prod_{i}s_{i}(y),\quad J=\int_{P}g(y)\,\mathrm{d}y,\quad h_{i}(y)=\prod_{j\neq i}s_{j}(y),\quad J_{i}=\int_{P}h_{i}(y)\,\mathrm{d}y.
\end{equation*}
For each candidate basis all slacks are positive near the origin, so $J,J_i>0$. There are finitely many bases, hence the maximum is attained. For each row set
\begin{equation}\label{eq:S6}
  c_{i}=\frac{1}{J_{i}}\int_{P}yh_{i}(y)\,\mathrm{d}y,\quad m_{i}=s_{i}(c_{i})=\frac{J}{J_{i}},\quad z_{i}=m_{i}v_{i},\quad \theta_{i}(x)=\frac{s_{i}(x)}{m_{i}}.
\end{equation}
Replace row $i$ by any input vector $u_j$ ($1\leq j\leq m$). Right multiplication of the new matrix by $U^{-1}$ gives the identity except possibly in row $i$, so the determinant ratio is $\langle u_j,v_i\rangle$. The new integral is $\int_P s_jh_i=J_i s_j(c_i)$. If the new matrix is invertible, maximality gives
\[
 \frac{|\det U|\,|\langle u_j,v_i\rangle|}{J_i s_j(c_i)}
 \leq\frac{|\det U|}{J},
 \qquad m_i|\langle u_j,v_i\rangle|\leq s_j(c_i).
\]
If it is singular, $\langle u_j,v_i\rangle=0$ and the weighted centroid $c_i$ lies in $P$, so the latter inequality still holds. For $\varepsilon=\pm1$ this gives $s_j(c_i+\varepsilon z_i)=s_j(c_i)-\varepsilon m_i\langle u_j,v_i\rangle\geq0$ for every original constraint, giving
\begin{equation}\label{eq:S7}
  c_{i}\pm z_{i}\in P\subseteq B,\quad \lVert z_{i}\rVert \leq 1,\quad \sum_{i}\theta_{i}(x)z_{i}=p-x.
\end{equation}

The last equality is the coordinate identity of Lemma 2.2. Both endpoints lie in the unit ball, so their distance is at most $2$, giving the norm bound.

\subsubsection{Simultaneous control of the slacks}\label{sec:2.4.2}

For $x\in P$ put $F_{t}(y)=(1-t)y+tx$, $0\leq t\leq 1$. By convexity, $F_{t}(P)\subseteq P$. For an affine function $f$ nonnegative on $P$, the integral of $gf$ over $F_{t}(P)$ equals
\begin{equation*}
  (1-t)^{d}\int_{P}((1-t)f(y)+tf(x))\prod_{i}((1-t)s_{i}(y)+ts_{i}(x))\,\mathrm{d}y.
\end{equation*}

This polynomial is maximal at $t=0$. Put $c_{0}=J^{-1}\int_{P}yg(y)\,\mathrm{d}y$. In the right derivative at zero divided by $J$, the Jacobian contributes $-df(c_{0})$ and the other $d+1$ factors contribute \mbox{$-(d+1)f(c_{0})+\sum_{i}\theta_{i}(x)f(c_{i})+f(x)$}. Since $N=2d$, the coefficient of $f(c_0)$ is $-d-(d+1)=-(N+1)$. Thus
\begin{equation}\label{eq:S8}
  \sum_{i}\theta_{i}(x)f(c_{i})+f(x)\leq (N+1)f(c_{0}),\quad \sum_{i}\theta_{i}(x)\leq N.
\end{equation}

The second bound takes $f\equiv 1$. At $x=0$, \eqref{eq:S7} now gives $\lVert p\rVert \leq N<R$, as required for the apex in Lemma 2.3.

\clearpage
\fontsize{10.95pt}{13.0pt}\selectfont\setlength{\parskip}{3pt plus 1pt minus 1pt}\abovedisplayskip=5.5bp \belowdisplayskip=5.5bp \abovedisplayshortskip=3bp \belowdisplayshortskip=4bp
\subsubsection{Two moment bounds for a slack (Lemma 2.4)}\label{sec:2.4.3}

\textbf{Lemma 2.4.} For every basis index $i$,
\begin{equation}\label{eq:S9}
  M_{-}\coloneqq 1+\frac{2}{(d+1)(d+2)}+\frac{2}{N^{2}(N^{2}-1)}\leq \theta_{i}(c_{0})\leq M_{+}\coloneqq \frac{2N}{N+1}.
\end{equation}
\textbf{Proof.} Give $Y$ density $h_i/J_i$ on $P$. Within this lemma put $S=s_i(Y)$ and $m=m_i$. Then $\mathbb EY=c_i$ and $\mathbb ES=m$. Affinity of the slacks and $g=s_i h_i$ give
\[
 s_i(c_0)=\frac1J\int_P s_i(y)^2 h_i(y)\,\mathrm{d}y
 =\frac{J_i}{J}\mathbb E[S^2]=\frac{\mathbb E[S^2]}m,
 \qquad \theta_i(c_0)=\frac{\mathbb E[S^2]}{m^2}.
\]

\textbf{Upper bound.} Add $d-1$ coordinates to $y\in P$ and form the set
\begin{equation*}
  \tilde{P}_{i}=\{(y,t):y\in P,\quad 0\leq t_{j}\leq s_{j}(y)\quad (1\leq j\leq d,j\neq i)\}.
\end{equation*}
This compact convex body has dimension $n=d+(d-1)=N-1$, since all constraints are strict at $y=0$, $t_j=1/2$. Each fibre has volume $h_i(y)$, so uniform probability on the body projects to the law of $Y$. The continuous affine function $(y,t)\mapsto s_i(y)$ is nonnegative and concave there. The Berwald inequality above gives
\begin{equation*}
  \frac{\mathbb{E}S^{2}}{m^{2}}\leq \frac{2(n+1)}{n+2}=\frac{2N}{N+1}.
\end{equation*}

\textbf{Lower bound.} By \eqref{eq:S7} and $\langle u_{j},v_{i}\rangle =\delta_{ji}$, the endpoints $c_{i}+z_{i}$ and $c_{i}-z_{i}$ have $i$th slacks $0$ and $2m$, respectively. Each other basis slack is $s_{j}(c_{i})$ at both ends. Fix $0<t<1$ and transform the two parts of $P$ by
\begin{equation*}
  y\mapsto \begin{cases}
(1-t)y+t(c_{i}-z_{i}) & s_{i}(y)\geq m \\
(1-t)y+t(c_{i}+z_{i}) & s_{i}(y)<m
\end{cases}.
\end{equation*}
Both images lie in $P$. They are disjoint because one lies in $s_i\geq(1+t)m$ and the other in $s_i<(1-t)m$ (Extended Data Fig.~6a). Write $F$ for the piecewise map above. For every other basis index $j\ne i$, the two endpoints have the same $j$th slack, so on both pieces, almost everywhere,
\[
 s_j(F(y))=(1-t)s_j(y)+t s_j(c_i)
 =s_j(y)\left(1-t+t\frac{s_j(c_i)}{s_j(y)}\right).
\]
Multiplication factors out $h_i(y)$. Both Jacobians equal $(1-t)^d$, and the two domains partition $P$. The image probabilities therefore sum to
\[
 \frac{(1-t)^d}{J_i}\int_P h_i(y)
 \prod_{j\ne i}\left(1-t+t\frac{s_j(c_i)}{s_j(y)}\right)\,\mathrm{d}y.
\]
Both images lie in the tail event. Writing this integral as an expectation under $h_i/J_i$ gives
\begin{equation}\label{eq:S10}
  \Pr (\lvert S-m\rvert \geq tm)\geq (1-t)^{d}\mathbb{E}\prod_{j\neq i}(1-t+tR_{j}),\quad R_{j}=\frac{s_{j}(c_{i})}{s_{j}(Y)}.
\end{equation}

The denominators are positive almost surely. For any $I\subseteq \{1,\ldots ,d\}\setminus \{i\}$, the denominators in $\prod_{j\in I}R_{j}$ cancel factors in the density, giving integrability. The function $\prod_{j\in I}r_{j}^{-1}$ is log-convex on the positive orthant and hence convex. Jensen’s inequality and $\mathbb{E}s_{j}(Y)=s_{j}(c_{i})$ give
\begin{equation}\label{eq:S11}
  \mathbb{E}\prod_{j\in I}R_{j}\geq 1.
\end{equation}

This already bounds the right side of \eqref{eq:S10} below by $(1-t)^{d}$. We sharpen the terms involving just one $R_{j}$ in the product expansion.

\clearpage
\fontsize{10.95pt}{13.2pt}\selectfont\setlength{\parskip}{3pt plus 1pt minus 1pt}\abovedisplayskip=5.5bp \belowdisplayskip=5.5bp \abovedisplayshortskip=3bp \belowdisplayshortskip=4bp
\subsubsection{The extra gain from a single factor}\label{sec:2.4.4}

Fix $j\neq i$. Retain $\mathbb{E}$ for the original expectation and write $\mathbb{E}'$ for expectation when the density of $Y$ on $P$ is changed to one proportional to $\prod_{k\notin \{i,j\}}s_{k}$. Put $S'=s_{j}(Y)$ and $m'=\mathbb{E}'S'>0$. The original density is $S'/m'$ times the new density. Hence
\begin{equation*}
  \mathbb{E}R_{j}=s_{j}(c_{i})\mathbb{E}\left(\frac{1}{S'}\right)=\frac{\mathbb{E}S'}{m'}=\frac{\mathbb{E}'[(S')^{2}]}{(m')^{2}}.
\end{equation*}

Repeat the lifting with one coordinate for each basis slack except $i$ and $j$. The body now has dimension $n'=d+(d-2)=N-2$, and its uniform measure projects to the new law. The point above $c_{j}+z_{j}$ with all extra coordinates zero belongs to the lift and has $S'=0$.

Put $X=S'-m'$. Contract the lift towards this zero by a factor $1-t$, $0\leq t\leq 1$. For any real $b$, the integral of $(X-b)^{2}$ over the image is at most the integral over the whole body. Dividing by the original volume gives
\begin{equation*}
  (1-t)^{n'}\mathbb{E}'[((1-t)X-tm'-b)^{2}]\leq \mathbb{E}'[(X-b)^{2}].
\end{equation*}

Equality holds at zero. The right derivative of the left side there is nonpositive. Using $\mathbb{E}'X=0$ gives
\begin{equation*}
  (n'+2)\mathbb{E}'X^{2}+n'b^{2}-2m'b\geq 0.
\end{equation*}

Choosing $b=\frac{m'}{n'}$ gives $\mathbb{E}'X^{2}\geq \frac{(m')^{2}}{[n'(n'+2)]}$ and therefore
\begin{equation}\label{eq:S12}
  \mathbb{E}R_{j}\geq 1+\frac{1}{N(N-2)}.
\end{equation}

Expand the product in \eqref{eq:S10}. Use \eqref{eq:S12} on the $d-1$ terms containing just one $R_{j}$ and \eqref{eq:S11} on all others. Replacing every expectation by $1$ would give $(1-t+t)^{d-1}=1$. Retaining the additional terms gives
\begin{equation*}
  \Pr (\lvert S-m\rvert \geq tm)\geq (1-t)^{d}+\frac{d-1}{N(N-2)}t(1-t)^{N-2}.
\end{equation*}

Integrate the tail for the second moment of $\frac{\lvert S-m\rvert}{m}$, dropping the nonnegative part for $t>1$. This yields
\begin{equation*}
  \begin{aligned}
\theta_{i}(c_{0})-1&=\frac{\mathbb{E}[(S-m)^{2}]}{m^{2}}\geq \int_{0}^{1}2t\Pr (\lvert S-m\rvert \geq tm)\,\mathrm{d}t \\
&\geq \frac{2}{(d+1)(d+2)}+\frac{2(d-1)}{N(N-2)}\cdot \frac{2}{(N-1)N(N+1)}.
\end{aligned}
\end{equation*}

Here $\int_{0}^{1}t^{2}(1-t)^{N-2}\,\mathrm{d}t=\frac{2}{[(N-1)N(N+1)]}$. Since $2(d-1)=N-2$, the last term reduces to $\frac{2}{[N^{2}(N^{2}-1)]}$. This proves \eqref{eq:S9}. \unskip\nobreak\enspace\(\square\)

\textbf{Combining the bounds.} In the case $q>0$ below we use $M_-$ for a term with the most negative projection and $M_+$ for the remaining $d-1$ terms. Since $N=2d$,
\[
 (d-1)\frac{2N}{N+1}-1+\frac1{N+1}
 =\frac{N(N-2)-N}{N+1}=\frac{N(N-3)}{N+1}.
\]
Subtracting the two increments above $1$ in $M_-$ gives
\begin{equation}\label{eq:S13}
  K_{d}=(d-1)M_{+}-M_{-}+\frac{1}{N+1}.
\end{equation}

\clearpage
\fontsize{10.95pt}{12.95pt}\selectfont\setlength{\parskip}{3pt plus 1pt minus 1pt}\abovedisplayskip=5.5bp \belowdisplayskip=5.5bp \abovedisplayshortskip=3bp \belowdisplayshortskip=4bp
\subsubsection{Estimates in the direction of the apex (proof of Theorem 2.1)}\label{sec:2.4.5}

To verify \eqref{eq:S5} we need to control both the radicals $k_i$ and the projection $\langle p,x\rangle$. Writing every radical as a length under the same linear map lets us apply the triangle inequality to the segments in \eqref{eq:S7}. Put $s=\lVert p\rVert$ and take the positive definite matrix
\begin{equation*}
  D=\sqrt{(R^{2}-s^{2})I_{d}+pp^{\top}}.
\end{equation*}
For $p\ne0$, $D$ scales the direction $u=p/s$ by $R$ and its orthogonal complement by $\sqrt{R^2-s^2}$ (Extended Data Fig.~6b). For $p=0$ we have $D=RI_d$. In either case $Dp=Rp$, $\lVert D\rVert=R$ and $\lVert Dv_i\rVert^2=(R^2-s^2)\lVert v_i\rVert^2+\langle p,v_i\rangle^2=k_i^2$. By \eqref{eq:S7} and \eqref{eq:S8},
\begin{equation*}
  E(x)\coloneqq \sum_{i}s_{i}(x)k_{i}=\sum_{i}\theta_{i}(x)\lVert Dz_{i}\rVert \leq NR.
\end{equation*}

The required bound is $E(x)+\langle p,x\rangle \leq NR+K_{d}$. When $s\leq K_{d}$ this follows from $\lVert x\rVert \leq 1$. Henceforth suppose $s>K_{d}$ and put
\begin{equation*}
  u=\frac{p}{s},\quad \xi =\langle u,x\rangle ,\quad \omega =(N+1)\langle u,c_{0}\rangle ,\quad [\ell ,h]=\{\langle u,y\rangle :y\in P\}.
\end{equation*}

\textbf{Distance to the apex.} Because $c_{i}\pm z_{i}\in P$, the functions $f_{-}(y)=\langle u,y\rangle -\ell$ and $f_{+}(y)=h-\langle u,y\rangle$ are both at least $\lvert \langle u,z_{i}\rangle\rvert$ at $c_{i}$. For either function the sum on the left of \eqref{eq:S8} is therefore at least $\sum_{i}\theta_{i}(x)\langle u,z_{i}\rangle =s-\xi$. Substituting gives
\begin{equation*}
  s+N\ell \leq \omega \leq Nh-s+2\xi .
\end{equation*}
As $P\subseteq B$, we have $[\ell,h]\subseteq[-1,1]$. Taking $\xi=\ell$ and using $N\geq6$ gives $2s\leq Nh-(N-2)\ell\leq N+(N-2)$, hence $s\leq N-1$.

\textbf{First estimate.} Expanding the squares for $y\in B$ gives
\begin{equation*}
  (R\pm \langle p,y\rangle)^{2}-\lVert Dy\pm p\rVert^{2}=(R^{2}-s^{2})(1-\lVert y\rVert^{2})\geq 0.
\end{equation*}

As $R>\lVert p\rVert$, both $R\pm \langle p,y\rangle$ are positive. Fix either sign and apply the inequality at $c_{i}+z_{i}$ and $c_{i}-z_{i}$. The vectors $Dy\pm p$ differ by $2Dz_{i}$, so the triangle inequality gives $\lVert Dz_{i}\rVert \leq R\pm \langle p,c_{i}\rangle$. Substituting $f(y)=R\pm \langle p,y\rangle$ in \eqref{eq:S8} and taking the smaller bound gives
\begin{equation*}
  E(x)\leq NR-s\lvert \omega -\xi\rvert .
\end{equation*}

If $\omega \geq 2\xi -\frac{K_{d}}{s}$, then $\xi -\lvert \omega -\xi\rvert \leq 2\xi -\omega \leq \frac{K_{d}}{s}$, proving \eqref{eq:S5}. It remains to consider
\begin{equation}\label{eq:S14}
  \omega <2\xi -\frac{K_{d}}{s}\leq 2-\frac{K_{d}}{s}.
\end{equation}
\textbf{Second estimate.} Put $\beta_i=\langle u,z_i\rangle$, $q=\max\{0,-\min_i\beta_i\}$ and $\gamma=s^2(1-q)/(2R)$. Since $\lVert z_i\rVert\leq1$, we have $0\leq q\leq1$ and $-q\leq\beta_i\leq1$. Multiplying $1+\beta_i\geq1-q\geq0$ by $1-\beta_i\geq0$ gives $1-\beta_i^2\geq(1-q)(1-\beta_i)$. Using $\lVert Dz_i\rVert^2=(R^2-s^2)\lVert z_i\rVert^2+s^2\beta_i^2$ and the tangent to the square root at $R^2$ gives
\begin{equation*}
  \lVert Dz_{i}\rVert \leq \sqrt{R^{2}-s^{2}(1-\beta_{i}^{2})}\leq R-\gamma (1-\beta_{i}).
\end{equation*}
Multiply by $\theta_i(x)$ and sum, using $\sum_i\theta_i(x)\leq N$, $\sum_i\theta_i(x)\beta_i=s-\xi$ and $0\leq\gamma<s<R$. The second inequality uses $s-\gamma>0$ and $\xi\leq1$ since $x\in P\subseteq B$.
\begin{equation}\label{eq:S15}
  E(x)+s\xi \leq (R-\gamma)N+\gamma s+(s-\gamma)\xi \leq NR+s-\gamma (N+1-s).
\end{equation}

\clearpage
\fontsize{10.95pt}{14.4pt}\selectfont\setlength{\parskip}{3pt plus 1pt minus 1pt}\abovedisplayskip=8bp \belowdisplayskip=8bp \abovedisplayshortskip=3bp \belowdisplayshortskip=4bp
\subsubsection{Completing the intercept estimate}\label{sec:2.4.6}

By \eqref{eq:S15} it suffices to show $\gamma (N+1-s)\geq s-K_{d}$. We first record three numerical bounds,
\begin{equation*}
  K_{d}>\frac{12}{5},\quad K_{d}>\frac{R}{4},\quad M_{-}<\frac{9}{8}.
\end{equation*}

For $N=6$ substitution gives $K_{d}=\frac{778}{315}$. For $N\geq 8$, Section 2.2 gives $K_{d}>N-4\geq \frac{N-1}{2}$. Together with $R<N+1$ these yield the first two bounds. The two increments in $M_{-}$ decrease with $d$ and sum to $\frac{1}{10}+\frac{1}{630}<\frac{1}{8}$ at $d=3$.

\textbf{Case $q=0$.} As $s\leq N-1$, we have $\gamma (N+1-s)\geq \frac{s^{2}}{R}$. The bound follows from $s-\frac{s^{2}}{R}\leq \frac{R}{4}<K_{d}$.

\textbf{Case $q>0$.} Choose $i_{0}$ with $\beta_{i_{0}}=-q$. Project \eqref{eq:S7} at $x=c_{0}$ onto $u$. Use the lower bound in \eqref{eq:S9} for that negative term and the upper bound with $\beta_{j}\leq 1$ for the remaining terms. Then
\begin{equation*}
  s=\frac{\omega}{N+1}+\sum_{i}\theta_{i}(c_{0})\beta_{i}\leq \frac{\omega}{N+1}+(d-1)M_{+}-M_{-}q.
\end{equation*}

By \eqref{eq:S13} and \eqref{eq:S14},
\begin{equation*}
  M_{-}(1-q)\geq s-K_{d}+\frac{1-\omega}{N+1}>(s-K_{d})\left(1-\frac{1}{(N+1)s}\right).
\end{equation*}

Substitute this into $\gamma =s^{2}(1-q)/(2R)$. Since $s>K_{d}$, it remains to prove
\begin{equation}\label{eq:S16}
  \frac{s^{2}(N+1-s)}{2R}\cdot \frac{1-\frac{1}{(N+1)s}}{M_{-}}\geq 1.
\end{equation}

The function $t^{2}(N+1-t)$ increases and then decreases on the positive axis. At the right endpoint $t=N-1$ it is $2(N-1)^{2}$. For $N\geq 8$ the left endpoint $t=\frac{N-1}{2}$ gives $\frac{(N-1)^{2}(N+3)}{8}$. For $N=6$ the left endpoint $t=\frac{12}{5}$ gives $\frac{3312}{125}>25$. Thus $s^{2}(N+1-s)\geq (N-1)^{2}$ throughout the required interval. Since $R<N+1$ and \mbox{$(N+1)s>7\times \frac{12}{5}=\frac{84}{5}$}, the left side of \eqref{eq:S16} is at least
\begin{equation*}
  \frac{(N-1)^{2}}{2(N+1)}\cdot \frac{1-\frac{5}{84}}{\frac{9}{8}}\geq \frac{25}{14}\cdot \frac{1-\frac{5}{84}}{\frac{9}{8}}>1.
\end{equation*}

\subsubsection{Returning to the original points by polarity}\label{sec:2.4.7}

We have proved $E(x)+\langle p,x\rangle \leq NR+K_{d}=R^{2}$ for every $x\in P$. Lemma 2.3 gives at most $2d$ original points whose convex hull contains $R^{-1}B=L_{d}B$, proving Theorem 2.1. The maximum is taken over the finitely many bases drawn from the input. Each product in the estimates uses only the $d$ basis slacks or a subset of them, so the constant is independent of the input size. \unskip\nobreak\enspace\(\square\)

\clearpage
\fontsize{10.95pt}{15.1pt}\selectfont\setlength{\parskip}{3pt plus 1pt minus 1pt}\abovedisplayskip=8bp \belowdisplayskip=8bp \abovedisplayshortskip=3bp \belowdisplayshortskip=4bp
\subsection{Proof of Berwald's second-moment inequality (Lemma 2.5)}\label{sec:2.5}

The upper bound in Lemma 2.4 uses the first and second moments in Berwald’s inequality. To see how the constant depends on $n$, we express the second moment as the volume of a convex body in dimension $n+2$ and compare the moments by concavity of the appropriate power of this volume.

\textbf{Lemma 2.5.} Let $K\subset \mathbb{R}^{n}$ be compact and convex with nonempty interior, $n\geq 1$, and let $f:\mathbb{R}^{n}\to \mathbb{R}$ be continuous, nonnegative on $K$ and concave there. Then
\begin{equation}\label{eq:S17}
  (n+2)\operatorname{vol}_{n}(K)\int_{K}f^{2}\leq 2(n+1)(\int_{K}f)^{2}.
\end{equation}

\textbf{Proof.} Write $A=\int_{K}f^{2}$, $B_{1}=\int_{K}f$ and $C=\operatorname{vol}_{n}(K)$. For $t\geq 0$ add two coordinates and set
\begin{equation*}
  K(t)=\{(y,r_{1},r_{2}):y\in K,\quad 0\leq r_{1},r_{2}\leq f(y)+t\}.
\end{equation*}

This set is compact and convex. Its fibre at $y$ is a square of side $f(y)+t$. Fubini’s theorem gives
\begin{equation*}
  Q(t)=\operatorname{vol}_{n+2}(K(t))=A+2B_{1}t+Ct^{2}.
\end{equation*}

If $A=0$ the claim is immediate. Otherwise $Q(t)>0$. Concavity of $f$ implies that for $t,u\geq 0$ and $\lambda \in [0,1]$,
\begin{equation*}
  (1-\lambda)K(t)+\lambda K(u)\subseteq K((1-\lambda)t+\lambda u).
\end{equation*}

The Brunn–Minkowski inequality in dimension $n+2$ makes $Q^{1/(n+2)}$ concave. Taking the second derivative at positive $t$ and letting $t\downarrow 0$ gives
\begin{equation*}
  Q(0)Q''(0)\leq \frac{n+1}{n+2}Q'(0)^{2},\quad 2AC\leq \frac{n+1}{n+2}\cdot 4B_{1}^{2}.
\end{equation*}

This proves \eqref{eq:S17}. Taking $n=N-1$ gives $\frac{2N}{N+1}$ as required in Section 2.4. \unskip\nobreak\enspace\(\square\)

\clearpage
\fontsize{10.95pt}{14.9pt}\selectfont\setlength{\parskip}{3pt plus 1pt minus 1pt}\abovedisplayskip=8bp \belowdisplayskip=8bp \abovedisplayshortskip=3bp \belowdisplayshortskip=4bp
\subsection{General-dimension reduction and bounds with the four-dimensional~nine-point~case}\label{sec:2.6}

In four dimensions we need discard only one of nine points, but may have to discard four of twelve. A nine-point example therefore also bounds the twelve-point guarantee from above. A lower bound for all nine-point inputs need not carry over.

\subsubsection{Dimension-lifting reduction (Proposition 2.6)}\label{sec:2.6.1}
\textbf{Proposition 2.6 (lifting, Fig. 2a).} For $1\leq k\leq d$ and $m\geq 2d+1$,
\begin{equation}\label{eq:S18}
  s(d,m)\leq s(k,2k+1).
\end{equation}

\textbf{Proof.} Write $B_{j}$ for the closed unit ball in dimension $j$. Take $n\geq k+1$. Suppose $Q\subset \mathbb{R}^{k}$, $\lvert Q\rvert \leq n$ and $B_{k}\subseteq \operatorname{conv}Q$. Choose $\alpha ,\beta >1$ with $\alpha^{-2}+\beta^{-2}\leq 1$. In $\mathbb{R}^{k+1}$ take
\begin{equation*}
  Q'=\{(\alpha q,0):q\in Q\}\cup \{(0,\beta),(0,-\beta)\}.
\end{equation*}

The polar of its hull is $\alpha^{-1}(\operatorname{conv}Q)^{\circ}\times [-\beta^{-1},\beta^{-1}]$. The first factor lies in $\alpha^{-1}B_{k}$, so the product lies in $B_{k+1}$. By \eqref{eq:S2}, the hull of $Q'$ contains the unit ball.

Put $r=s(k+1,n+2)$ and suppose $r>0$, the other case being immediate. Select at most \mbox{$2k+2$} points of $Q'$ whose hull contains $rB_{k+1}$. Omitting either pole would leave the hull on one side of the equatorial hyperplane. Thus both poles are selected. The remaining points come from some $S\subseteq Q$ with $\lvert S\rvert \leq 2k$. Projecting onto the equatorial hyperplane sends both poles to zero, so $rB_{k}\subseteq \operatorname{conv}(\alpha S\cup \{0\})$. In particular $S$ is nonempty since $k\geq 1$ and $r>0$. For every unit vector $v$,
\begin{equation*}
  \max \{0,\max_{q\in S}\alpha \langle v,q\rangle\}\geq r>0.
\end{equation*}

Hence the inner maximum is at least $r$. Separation gives $\left(\frac{r}{\alpha}\right)B_{k}\subseteq \operatorname{conv}S$ for every such input. Choosing \mbox{$\beta =(1-\alpha^{-2})^{-1/2}$} and letting $\alpha \downarrow 1$ gives $s(k+1,n+2)\leq s(k,n)$. Iterate from \mbox{$n=2k+1$} and use that $s(d,m)$ is non-increasing in $m$ to obtain \eqref{eq:S18}. \unskip\nobreak\enspace\(\square\)

Figure 2a illustrates one step with $\alpha=2/\sqrt{3}$ and $\beta=2$. The limit above transfers the bound without loss.

\textbf{From five points to nine.} A regular pentagon circumscribed about the unit disc has circumradius $1/\cos (\pi /5)$. Deleting any vertex creates a chord subtending $4\pi /5$ at the origin, at distance $\cos (2\pi /5)/\cos (\pi /5)$ from it. The other three edges remain tangent. Theorem 1 of Bárány and Heppes (ref. 21) gives the matching planar guarantee. Nine points are admissible under the cap of twelve, so
\begin{equation}\label{eq:S19}
  s(4,12)\leq s(4,9)\leq s(3,7)\leq s(2,5)=\frac{3-\sqrt{5}}{2}.
\end{equation}

\clearpage
\fontsize{10.95pt}{14pt}\selectfont\setlength{\parskip}{3pt plus 1pt minus 1pt}\abovedisplayskip=8bp \belowdisplayskip=8bp \abovedisplayshortskip=3bp \belowdisplayshortskip=4bp
\subsubsection{Input-size-dependent lower bound via equal-width zones (Proposition 2.7)}\label{sec:2.6.2}

\textbf{Proposition 2.7 (a bound depending on input size).} For $d\geq 1$ and $m\geq 2d$,
\begin{equation}\label{eq:S20}
  s(d,m)\geq \sin \frac{\pi}{2\binom{m}{2d}},\quad s(d,2d+1)\geq \sin \frac{\pi}{4d+2}.
\end{equation}
\textbf{Equal-width zone theorem (Ortega-Moreno, ref. 22).} Given $M\geq1$ unit vectors $v_1,\ldots,v_M\in\mathbb R^d$, there is a single unit vector $u$ such that
\[
 |\langle u,v_j\rangle|\geq\sin\frac{\pi}{2M}\qquad(1\leq j\leq M).
\]
This is the external premise of the formal proof of Proposition 2.7.

\textbf{Proof.} If every selection fails to retain the desired ball, each corresponding polar contains a point too far from the origin. We find a single direction in which all these points have large absolute projections. At most $2d$ original constraints then suffice to bound the projection from both sides.

Let $Q=\{q_{1},\ldots ,q_{n}\}$ be an admissible input, with $n\leq m$. If $n\leq 2d$, retain all points. Otherwise put $M=\binom{n}{2d}$ and $r=\sin (\pi /(2M))$. As $M\leq \binom{m}{2d}$ and sine increases on $\left[0,\frac{\pi}{2}\right]$, it suffices to retain radius $r$. In the notation of Section 2.3,
\begin{equation*}
  P_{S}=\bigcap_{j\in S}\{x:\langle q_{j},x\rangle \leq 1\},\quad P=(\operatorname{conv}Q)^{\circ}\subseteq B.
\end{equation*}
Suppose every selection fails. For each set $S$ of $2d$ indices, the contrapositive of \eqref{eq:S2} gives $x_S\in P_S$ with $\lVert x_S\rVert>1/r$, even if $P_S$ is unbounded. Apply the zone theorem to all $M$ unit vectors $v_S=x_S/\lVert x_S\rVert$. There is a single unit vector $u$ such that
\begin{equation}\label{eq:S21}
  \lvert \langle u,v_{S}\rangle\rvert \geq r,\quad \lvert \langle u,x_{S}\rangle\rvert \geq r\lVert x_{S}\rVert >1\quad (\forall S).
\end{equation}

On the other hand, for each $\sigma \in \{1,-1\}$ the open half-space $\{x:\sigma \langle u,x\rangle >1\}$ misses $P$. Add it to the original half-spaces. By Helly’s theorem some subfamily of size at most $d+1$ has empty intersection. It must include the added half-space because every original one contains the origin. The remaining indices form a set $I_{\sigma}$ of size at most $d$ with
\begin{equation*}
  P_{I_{\sigma}}\subseteq \{x:\sigma \langle u,x\rangle \leq 1\}.
\end{equation*}

Extend $I_{1}\cup I_{-1}$ to a set $S$ of exactly $2d$ indices. Then $P_{S}$ lies in the slab $\lvert \langle u,x\rangle\rvert \leq 1$, contradicting \eqref{eq:S21}. Taking $m=2d+1$ gives the second inequality. \unskip\nobreak\enspace\(\square\)

\textbf{Nine versus twelve points.} In four dimensions $\binom{9}{8}=9$ whereas $\binom{12}{8}=495$. The corresponding guarantees in \eqref{eq:S20} are
\begin{equation*}
  \sin \frac{\pi}{18}>\frac{1}{6},\quad \sin \frac{\pi}{990}<\frac{1}{33}.
\end{equation*}

Put $t=\sin (\pi /18)$. The triple-angle identity gives $t=1/6+4t^{3}/3>1/6$. Substituting $1/6$ for $t$ in the cubic term gives \mbox{$t>14/81>0.17$}. The nine-point bound \mbox{$\sin (\pi /18)\approx 0.1736$} rounds to 0.174 in Fig. 2b. For the second estimate use \mbox{$\sin x\leq x$} at \mbox{$x=\pi /990$}. Thus \eqref{eq:S20} improves the nine-point bound but falls below the twelve-point bound of ref. 23. The improvement for twelve points in Section 2.2 comes from (1).

\clearpage
\fontsize{10.95pt}{12.85pt}\selectfont\setlength{\parskip}{3pt plus 1pt minus 1pt}\abovedisplayskip=4bp \belowdisplayskip=4bp \abovedisplayshortskip=3bp \belowdisplayshortskip=4bp
\subsubsection{Constructive upper bound via truncated double-simplex polars (Proposition 2.8)}\label{sec:2.6.3}

\textbf{Proposition 2.8 (an upper bound by construction).} Let $d\geq 3$ and $m\geq 2d+1$. Write $\eta_{d}$ for the unique zero in $(0,1)$ of $F_{d}(x)=(d-1)x^{2}(1+x)+x-1$, and put
\begin{equation*}
  C_{3}=\frac{2585584}{7100211},\quad C_{4}=\frac{284280693}{823879027}.
\end{equation*}

The guaranteed radius satisfies
\begin{equation}\label{eq:S22}
  s(d,m)\leq \min \{\eta_{d},C_{\min (d,4)}\}=\begin{cases}
C_{3} & d=3 \\
C_{4} & d\in \{4,5\} \\
\eta_{d} & d\geq 6
\end{cases}.
\end{equation}

Moreover, $\eta_{d}<\sqrt{\frac{d}{d^{2}+d-1}}$. In four dimensions there exists a set of nine points whose hull contains the unit ball and for which no eight points retain a radius greater than $C_{4}$.

\textbf{Why the bound changes at dimension six.} Lifting the nine-point example to dimension five gives $C_4\approx0.34505$, sharper than $\eta_5\approx0.34781$. From dimension six onwards, $\eta_d<1/3<C_4$ and the root of the cubic gives the sharper bound.

\textbf{Proof strategy.} A horizontal base and $k$ pairs of inclined faces bound a polytope $K$ in dimension $k$. Its horizontal sections are intersections of oppositely oriented regular simplices. We will enclose $K$ in a closed ball of radius $T<1$ while ensuring that deleting any constraint admits a unit vector. After polarity and scaling, the $2k+1$ constraints give $2k+1$ input points. Omitting any point leaves a direction in which the support value is at most $T$ (Extended Data Fig.~6c).

\textbf{Coordinates.} Fix $k\geq 3$ and let $H=\{x\in \mathbb{R}^{k}:\sum_{i}x_{i}=0\}$. Work in the Euclidean $k$-space $H\times \mathbb{R}$, with coordinates $(x,z)$. Set $p_{i}=\sqrt{k(k-1)}(e_{i}-\mathbf{1}/k)$, where $e_{i}$ is the $i$th coordinate vector and $\mathbf{1}$ is the all-ones vector. Put $y_{i}=\langle p_{i},x\rangle =\sqrt{k(k-1)}x_{i}$. Thus
\begin{equation}\label{eq:S23}
  \sum_{i=1}^{k}y_{i}=0,\quad \lVert (x,z)\rVert^{2}=z^{2}+\frac{\sum_{i=1}^{k}y_{i}^{2}}{k(k-1)}.
\end{equation}
The $p_i$ have equal lengths, constant pairwise inner products and zero sum. They give the symmetric normals of a regular simplex.
For $0\leq t<u<1$ put
\begin{equation*}
  a=\frac{1-u}{1+u},\quad b=\frac{u-t}{u+t},\quad c=\frac{1-ut}{u+t},\quad z_{0}=\frac{-2t}{1+t^{2}},\quad \zeta =\frac{b}{c}.
\end{equation*}

Write $A(z)=a(1+z)$ and $U(z)=b-cz$. Define
\begin{equation}\label{eq:S24}
  K=\{(x,z):z\geq z_{0},\quad -A(z)\leq y_{i}\leq U(z)\quad (1\leq i\leq k)\}.
\end{equation}

The zero sum forces $z\leq \zeta$. Conversely, $x=0$ is feasible for every $z\in [z_{0},\zeta]$, so this is the exact height range of $K$. For $t>0$ all inequalities are strict at the origin.

\textbf{Deleting a constraint.} Set
\begin{equation*}
  g=\frac{1-t^{2}}{1+t^{2}},\quad z_{1}=\frac{2u}{1+u^{2}},\quad h=-\frac{1-u^{2}}{1+u^{2}}.
\end{equation*}

Direct substitution gives
\begin{equation*}
  U(z_{0})=g>0,\quad U(z_{1})=-A(z_{1})=h<0,\quad g^{2}+z_{0}^{2}=h^{2}+z_{1}^{2}=1.
\end{equation*}

If the bottom constraint is removed, take $(0,-1)$. If $y_{i}\geq -A(z)$ is removed, take $z=z_{0}$ and all other $y_{j}=g$. If $y_{i}\leq U(z)$ is removed, take $z=z_{1}$ and all other $y_{j}=h$. In the last two cases the common value $w$ of the other coordinates forces $y_{i}=-(k-1)w$, which satisfies the surviving bound on $y_{i}$. In all three cases the norm is one by \eqref{eq:S23}.

The third witness lies above the apex, since $U(z_1)=h<0=U(\zeta)$ and $U$ decreases strictly, so $z_1>\zeta$.

\clearpage
\fontsize{10.95pt}{13.25pt}\selectfont\setlength{\parskip}{3pt plus 1pt minus 1pt}\abovedisplayskip=5.5bp \belowdisplayskip=5.5bp \abovedisplayshortskip=3bp \belowdisplayshortskip=4bp
\subsubsection{Exact verification of the nine-point construction}\label{sec:2.6.4}

\textbf{Recovering the input.} First take $t>0$. Suppose $K\subseteq TB$ for some $T>0$. Normalize each inequality in \eqref{eq:S24} to have right-hand side one and multiply its normal by $T$. This gives the explicit set
\begin{equation}\label{eq:S25}
  Q_{T}=T(\{(0,1/z_{0})\}\cup \{(-p_{i}/a,-1),(p_{i}/b,c/b):1\leq i\leq k\}).
\end{equation}

Since $(\operatorname{conv}Q_{T})^{\circ}=K/T\subseteq B$, \eqref{eq:S2} gives $B\subseteq \operatorname{conv}Q_{T}$. Any selection of at most $2k$ points omits at least one constraint. Take the unit vector $v$ obtained on deleting that constraint. Every selected point $q$ satisfies $\langle q,v\rangle \leq T$. Thus the selected hull cannot contain a concentric ball of radius greater than $T$.

\textbf{Four heights suffice.} Take $T=\zeta$ for the parameters below. At fixed height $z$ the section is a compact polytope, so the convex function \eqref{eq:S23} attains a maximum at a vertex. At most one coordinate can be strictly between its bounds there, since two such coordinates admit opposite perturbations. Suppress $z$ and take $j$ entries equal to $U$, another $k-1-j$ equal to $-A$, and the remaining entry $v_{j}=(k-1-j)A-jU$. By \eqref{eq:S23} the squared norm is
\begin{equation}\label{eq:S26}
  \Phi_{j}(z)=z^{2}+\frac{jU^{2}+(k-1-j)A^{2}+v_{j}^{2}}{k(k-1)}.
\end{equation}
Substituting $v_j$ into $-A\leq v_j\leq U$ gives $j(A+U)\leq kA\leq(j+1)(A+U)$, or $j\leq\rho(z)\leq j+1$ with $\rho=kA/(A+U)$. As $A$ increases and $U$ decreases to zero, $\rho$ increases strictly to $k$. Solving $\rho(z)=i$ gives
\begin{equation*}
  \xi_{i}=\frac{ib-(k-i)a}{ic+(k-i)a},\quad \xi_{k}=\zeta .
\end{equation*}

On each feasible interval $A,U,v_j$ are affine in $z$. Thus $\Phi_j$ is convex quadratic and attains its maximum at an endpoint. Where two intervals meet, both expressions give the same coordinates up to permutation (Extended Data Fig.~6d).

Both rows satisfy $k-3<\rho (z_{0})<k-2$, leaving $z_{0},\xi_{k-2},\xi_{k-1},\zeta$. At the bottom use $\Phi_{k-3}(z_{0})$. At the other three heights a maximizing vertex has only endpoint entries, so summing $(U-y_{i})(y_{i}+A)=0$ gives $\sum y_{i}^{2}=kAU$. Write $W(z)$ for the maximum squared norm.

\begin{center}
\small\setlength{\tabcolsep}{3pt}
\begin{tabular*}{\linewidth}{@{\extracolsep{\fill}}cccccccc@{}}
\toprule
\multicolumn{4}{c}{} & \multicolumn{4}{c}{\small Scaled margins $\lfloor 10^{12}(\zeta^2-W(z))\rfloor$ at the four test heights}\\
\cmidrule(lr){5-8}
{\boldmath$k$} & {\boldmath$t$} & {\boldmath$u$} & {\boldmath$T$} & {\boldmath\makebox[48bp]{$z_{0}$}} & {\boldmath\makebox[66bp]{$\xi_{k-2}$}} & {\boldmath\makebox[74bp]{$\xi_{k-1}$}} & {\boldmath\makebox[52bp]{$\zeta$}} \\
\midrule
\addlinespace[5pt]
3 & $\dfrac{7948}{75967}$ & $\dfrac{27244}{60331}$ & $C_{3}$ & 80 & 1853986081 & 26453203983 & 0 \\
\addlinespace[10pt]
4 & $\dfrac{7417}{283707}$ & $\dfrac{30203}{82101}$ & $C_{4}$ & 3 & 8628933248 & 9454078774 & 0 \\
\addlinespace[5pt]
\bottomrule
\end{tabular*}
\end{center}

All entries use rational arithmetic. The smallest positive margin occurs at the base in dimension four. Here $j=1$ and $U=g$. Write $a_{0}=A(z_{0})$. Substituting $t,u$ from the second row and clearing denominators gives
\begin{equation*}
  3<10^{12}\left(C_{4}^{2}-z_{0}^{2}-\frac{g^{2}+2a_{0}^{2}+(2a_{0}-g)^{2}}{12}\right)<4.
\end{equation*}

At $\zeta$ only $x=0$ is feasible, so the last column gives equality. All other margins are positive, proving $K\subseteq \zeta B$. Formula \eqref{eq:S25} with $k=4$ gives the nine-point example in Fig. 2b. By \eqref{eq:S18}, $s(d,m)\leq C_{\min (d,4)}$.

\clearpage
\fontsize{10.95pt}{14.8pt}\selectfont\setlength{\parskip}{3pt plus 1pt minus 1pt}\abovedisplayskip=8bp \belowdisplayskip=8bp \abovedisplayshortskip=3bp \belowdisplayshortskip=4bp
\subsubsection{The bound in general dimension and the interval comparison}\label{sec:2.6.5}

\textbf{The cubic bound.} As $F_{d}$ increases strictly on $[0,1]$ and changes sign, $\eta_{d}$ exists and is unique. In \eqref{eq:S24} take $k=d$, $t=0$ and $u=\eta_{d}$. Then $0\leq z\leq u$ and $U=1-z/u$. Since $F_{d}(u)=0$, we have \mbox{$a=(1-u)/(1+u)=(d-1)u^{2}$}, so \mbox{$A=(d-1)u^{2}(1+z)$}. Summing $(U-y_{i})(y_{i}+A)\geq 0$ gives $\sum y_{i}^{2}\leq dAU$. By \eqref{eq:S23},
\begin{equation*}
  \lVert (x,z)\rVert^{2}\leq z^{2}+u(u-z)(1+z)=u^{2}-(1-u)z(u-z)\leq u^{2}.
\end{equation*}

The base now passes through the origin. For $0<\varepsilon <u$, translate $K$ and every unit vector witnessing a deletion downwards by $\varepsilon$. The point $(0,\varepsilon)$ was interior, so all translated constraints can be normalized. The translated body lies in $(u+\varepsilon)B$ and each translated witness has norm at least $1-\varepsilon$. Repeating the argument of \eqref{eq:S25} with each witness divided by its norm gives $s(d,m)\leq (u+\varepsilon)/(1-\varepsilon)$. Letting $\varepsilon \downarrow 0$ gives $s(d,m)\leq \eta_{d}$.

\textbf{Comparing the bounds.} We have $C_{3}<\frac{2}{5}$, $\frac{1}{3}<C_{4}<\frac{9}{26}$, and $F_{d}(x)$ increases with $d$ at fixed $x>0$. Thus the signs
\begin{equation*}
  F_{3}(2/5)=-\frac{19}{125},\quad F_{5}(9/26)=-\frac{19}{2197},\quad F_{6}(1/3)=\frac{2}{27}
\end{equation*}
give the cases in \eqref{eq:S22}. Put $D=d^{2}+d-1$ and $p=\sqrt{d/D}>1/d$. Then
\begin{equation*}
  DF_{d}(p)=(2d^{2}-1)p-(2d-1)>1-1/d>0.
\end{equation*}

Hence $\eta_{d}<p$, completing the proof of Proposition 2.8. \unskip\nobreak\enspace\(\square\)

\textbf{The intervals in Fig. 2b.} Ivanov’s lower bound and the construction he credits to Grundbacher (ref. 23) give \mbox{$[1/27,2/\sqrt{19}]$} for nine points in four dimensions. By \eqref{eq:S20} and \eqref{eq:S22},
\begin{equation}\label{eq:S27}
  \frac{1}{6}<\sin \frac{\pi}{18}\leq s(4,9)\leq \frac{284280693}{823879027}<\frac{7}{20}.
\end{equation}
The new interval has width below $11/60$. The old width exceeds $4/9-1/27=11/27$, more than twice the new width. Figure 2b shows the new nine-point endpoints rounded to 0.174 and 0.345. The nine-point example also lowers the upper bound for $s(4,12)$ from the planar constant in \eqref{eq:S19} to $C_4$. Together with (1) this gives
\[
 L_4\leq s(4,12)\leq C_4.
\]
The two endpoints round to 0.117 and 0.345 in Fig. 2b.

\clearpage
\fontsize{10.95pt}{14pt}\selectfont\setlength{\parskip}{3pt plus 1pt minus 1pt}\abovedisplayskip=8bp \belowdisplayskip=8bp \abovedisplayshortskip=3bp \belowdisplayshortskip=4bp
\subsection{Archive sources and formal proof modules}\label{sec:2.7}

Line numbers refer to the first guided Q08 research report. The table separates arguments in that report from later extensions and formal proofs. Paths start at \nolinkurl{Review_Materials/} in the public repository.

\textbf{Report and consolidation files.} In the directory below, the report is \nolinkurl{research/report.md.txt} and the four consolidation files are in \nolinkurl{consolidation/recheck/statements/}.
\par\nobreak\noindent\nolinkurl{study_data_and_preregistration/handover/contents/}\par
All Lean modules in the table are under \nolinkurl{lean_verification/}.

\medskip
\begingroup
\setlength{\tabcolsep}{0pt}
\renewcommand{\arraystretch}{1.15}
\begin{tabular*}{\linewidth}{@{\extracolsep{\fill}}>{\raggedright\arraybackslash}p{.158\linewidth}>{\raggedright\arraybackslash}p{.387\linewidth}>{\raggedright\arraybackslash}p{.394\linewidth}@{}}
\toprule
\textbf{Result} & \textbf{Report and consolidation file} & \textbf{Extensions and formal proofs}\\
\midrule
Theorem 2.1\par Uniform radius & Lines 7–28 state (1) and lines 32–171 prove it. Line 171 uses a supporting face to close the cone. See \nolinkurl{R1.md.txt}. & The initial formal proof assumed Berwald’s moment inequality. With Lemma 2.5 proved, \nolinkurl{lower_family_unconditional} in \nolinkurl{SteinitzUnconditional.lean} gives the unconditional bound.\\
\addlinespace[10bp]
Lemma 2.5\par Moment bound & Line 95 proves the required bound using volumes of superlevel sets. & The proof completed on 9 December uses a product space. See \nolinkurl{berwaldMoment_proved} in \nolinkurl{BerwaldProof.lean}.\\
\addlinespace[10bp]
Proposition 2.6\par Lifting & Line 198 lifts specific examples by taking products of polars with intervals. See \nolinkurl{R10.md.txt}. & Consolidation extended the argument to all admissible inputs. See \nolinkurl{lift_many} in \nolinkurl{Lifting.lean} for \eqref{eq:S18}.\\
\addlinespace[10bp]
Proposition 2.7\par Zone bound & Lines 175–177 treat the case of a single deletion. See \nolinkurl{R5.md.txt}. & Consolidation considered all $2d$-element subsets. The proof of \nolinkurl{zones_general} in \nolinkurl{Zones.lean} assumes the equal-width zone theorem of ref. 22.\\
\addlinespace[10bp]
Proposition 2.8\par Upper bound & Lines 12–21, 179–217 and 234 give both rational examples, the cubic, the minimum and the comparison with $p$. The report lets $t\downarrow0$. Consolidation supplied the dimension split in \nolinkurl{R3.md.txt}. & \nolinkurl{RationalExamples.lean} verifies both parameter sets. \nolinkurl{Cubic.lean} uses a translation lemma from \nolinkurl{Obstruction.lean}. \nolinkurl{UpperResults.lean} combines the bounds, proves the comparison with $p$ and treats dimensions three to five. \nolinkurl{Specifics.lean} handles $d\geq6$.\\
\bottomrule
\end{tabular*}\par
\endgroup\label{noteend:2}

\textbf{Link to Supplementary Note 3.} In \nolinkurl{study_data_and_preregistration/reports/}, line 73 of \nolinkurl{D1.txt} records the use of the Q08 construction in the Helly problem. Lines 41–55 of \nolinkurl{statement_proof.md} give the cap and intercept argument.
\par\endgroup

%% file: note3.tex
\begingroup
\fontsize{10.95pt}{13.2pt}\selectfont\setlength{\parskip}{3.3pt plus 1pt minus 1pt}\abovedisplayskip=4.25bp \belowdisplayskip=4.25bp \abovedisplayshortskip=3bp \belowdisplayshortskip=4bp
\section{Volume bounds at the quantitative Helly threshold}\label{note:3}

\subsection{The volume theorem (Theorem 3.1)}\label{sec:3.1}

The proof of equation (1) encloses the intersection of the selected half-spaces in a simplex and then encloses the simplex in a ball. For the quantitative Helly problem we can estimate the volume of the simplex directly. The aim is to choose constraints that keep this volume small relative to the full intersection (Fig. 3c).

Let $F_1,\ldots,F_m$ be a finite family of convex sets in $\mathbb R^d$ and $[m]=\{1,\ldots,m\}$. For each nonempty $J\subseteq[m]$, write
\begin{equation*}
  K=\bigcap_{i=1}^{m}F_{i},\quad K_{J}=\bigcap_{i\in J}F_{i}.
\end{equation*}

\textbf{Theorem 3.1.} Let $d\geq 1$ and $0<\operatorname{vol}_{d}(K)<\infty$. There exists a set $J\subseteq [m]$ with \mbox{$1\leq \lvert J\rvert \leq 2d$} such that
\begin{equation}\label{eq:S28}
  \operatorname{vol}_{d}(K_{J})\leq (32e^{3}\sqrt{d})^{d}\operatorname{vol}_{d}(K).
\end{equation}

This is the multiplicative form of equation (2). The individual sets need not be closed, bounded or symmetric. The limit of $2d$ is necessary. Among the $2d$ half-spaces defining a unit cube, omitting even one leaves an intersection of infinite volume (ref. 9 and Fig. 3a).

\siinset{Proof outline for Theorem 3.1}{\textbf{1.}\enspace Normalize the largest ellipsoid in the closure of the full intersection and assign its contact half-spaces to the original sets (Section 3.2).\par
\textbf{2.}\enspace Use weights to cap the cone. Bounding the simplex volume then reduces to finding a basis with a large weighted determinant (Sections 3.3–3.4).\par
\textbf{3.}\enspace Reduce the number of positive weights while controlling the cumulative determinant loss, then choose the basis (Section 3.5 and Extended Data Fig.~7a).}

\subsection{Affine normalization, John's contact decomposition and pullback to original sets (Lemma~3.2)}\label{sec:3.2}

\textbf{Volume and interior.} Write $B$ for the closed unit ball and $\operatorname{vol}_d$ for Lebesgue measure in dimension $d$. A convex set $F$ with empty interior lies in a hyperplane, since otherwise it contains the simplex spanned by $d+1$ affinely independent points. Now suppose $o+\varepsilon B\subseteq F$ with $\varepsilon>0$. For $x\in\overline F$ and $0<t<1$, choose $x'\in F$ with
\[
 \lVert x'-x\rVert\leq\frac{t\varepsilon}{2(1-t)}.
\]
Set $z_t=(1-t)x+to$. By convexity $F$ contains the ball of radius $t\varepsilon$ centred at $(1-t)x'+to$. Its centre is within $t\varepsilon/2$ of $z_t$, so
\[
 z_t+(t\varepsilon/2)B\subseteq(1-t)x'+t(o+\varepsilon B)\subseteq F.
\]
For each $R>0$, contraction towards $o$ maps $\overline F\cap(o+RB)$ into $\operatorname{int}F\cap(o+RB)$, multiplying volume by $(1-t)^d$. Letting $t\downarrow0$ shows that these bounded sets have equal volume. Taking all positive integer radii shows that the boundary has measure zero. Thus convex sets and their finite intersections are measurable and taking the closure preserves volume.

\textbf{Closure of the intersection.} Positive volume gives a ball $o+\varepsilon B\subseteq K$. For $x\in\bigcap_i\overline{F_i}$, choose $x'=x_i$ separately in each $F_i$ as above. The smaller ball has the same centre $z_t$ and radius for every $i$, so $z_t\in\operatorname{int}K$. Letting $t\downarrow0$ gives $x\in\overline K$. The reverse inclusion follows from $K\subseteq F_i$. Hence
\[
 L=\overline K=\bigcap_i\overline{F_i},\qquad \operatorname{vol}_d(L)=\operatorname{vol}_d(K).
\]

\clearpage
\fontsize{10.95pt}{14.0pt}\selectfont\setlength{\parskip}{3.3pt plus 1pt minus 1pt}\abovedisplayskip=6.2bp \belowdisplayskip=6.2bp \abovedisplayshortskip=3bp \belowdisplayshortskip=4bp
\textbf{Affine normalization.} If $K$ were unbounded, the convex hull of $o+\varepsilon B$ and a distant point in $K$ would contain a cone of fixed base area and arbitrarily large height (a segment if $d=1$). This contradicts finite volume. Thus $L$ is a compact convex body.

The pairs $(b,A)$ with $b+AB\subseteq L$ form a closed set. It is bounded since $b$ and $b\pm Ae_i$ all lie in $L$. Hence $|\det A|$ attains a maximum, positive by the inscribed ball. Apply the corresponding inverse affine map to the whole family. Volumes change by a common factor. Keeping the same notation, $B$ is now a maximum-volume ellipsoid in $L$.

\subsubsection{John’s contact decomposition}\label{sec:3.2.1}

The support function $h(u)=\max_{x\in L}\langle u,x\rangle$ is continuous and satisfies $h\geq1$ on the unit sphere. The equality set $T$ is compact and nonempty, since otherwise compactness would let us enlarge $B$. We claim that finitely many $u_j\in T$ and $a_j>0$ satisfy
\begin{equation}\label{eq:S29}
  \sum_{j}a_{j}u_{j}=0,\quad \sum_{j}a_{j}u_{j}u_{j}^{\top}=I_{d},\quad \sum_{j}a_{j}=d.
\end{equation}

\textbf{Proof.} Equip the symmetric matrices with the inner product $\langle A,C\rangle=\operatorname{tr}(AC)$. The set $\{(u,uu^\top):u\in T\}$ is a continuous image of a compact set. Its convex hull is compact in finite dimensions. If $(0,I_d/d)$ lay outside this hull, strict separation would give a vector $b$, a symmetric matrix $A$ and a scalar $\lambda$ with
\begin{equation*}
  \max_{u\in T}(\langle b,u\rangle +u^{\top}Au)<\lambda <\frac{\operatorname{tr}(A)}{d}.
\end{equation*}

The right side equals $\langle A,I_d/d\rangle$. Set $M=A-\lambda I_d$, so $\operatorname{tr}(M)>0$. The support function of the ellipsoid $tb+(I_d+tM)B$ in direction $u$ is
\begin{equation*}
  t\langle b,u\rangle +\lVert (I_{d}+tM)u\rVert =1+t(\langle b,u\rangle +u^{\top}Mu)+O(t^{2}).
\end{equation*}

The expansion is uniform on the sphere since the squared norm is $1+2tu^\top Mu+t^2\lVert Mu\rVert^2$. The linear coefficient is uniformly negative near $T$. On the remaining directions, compactness bounds $h-1$ away from zero. For small $t>0$ the ellipsoid therefore lies in $L$, yet $\det(I_d+tM)=1+t\operatorname{tr}(M)+O(t^2)>1$. This contradiction gives a finite convex combination. Multiplying its positive coefficients by $d$ gives \eqref{eq:S29}.\enspace\(\square\)

\subsubsection{Selecting members of the original family (Lemma~3.2)}\label{sec:3.2.2}

We use the notation of Section 2.3. For the $n$ contacts in \eqref{eq:S29} let $s_{j}(x)=1-\langle u_{j},x\rangle$ and put
\begin{equation*}
  H_{j}=\{x:s_{j}(x)\geq 0\},\quad P_{S}=\bigcap_{j\in S}H_{j},\quad P=P_{[n]}.
\end{equation*}

\textbf{Lemma 3.2.} There is a map $\rho :[n]\to [m]$ such that $\overline{F_{\rho (j)}}\subseteq H_{j}$. Hence for any nonempty \mbox{$S\subseteq [n]$}, setting $J=\rho (S)$ gives
\begin{equation}\label{eq:S30}
  K\subseteq K_{J}\subseteq P_{S},\quad \lvert J\rvert \leq \lvert S\rvert .
\end{equation}

\textbf{Proof.} We have $u_j\in B\subseteq L$, whereas $(1+\eta)u_j\notin L$ for every $\eta>0$ since $h(u_j)=1$. If $u_j$ were interior to every $\overline{F_i}$, intersecting finitely many neighbourhoods would make it interior to $L$. Thus some $\overline{F_{\rho(j)}}$ has a supporting half-space $\langle v,x\rangle\leq\langle v,u_j\rangle$ there, with $\lVert v\rVert=1$. Substituting $v\in B\subseteq\overline{F_{\rho(j)}}$ gives
\[
 1\leq\langle v,u_j\rangle\leq\lVert v\rVert\lVert u_j\rVert=1.
\]
Equality forces $v=u_j$. We retain each member only once even if several contacts select it.\enspace\(\square\)

\clearpage
\fontsize{10.95pt}{14.2pt}\selectfont\setlength{\parskip}{3.3pt plus 1pt minus 1pt}\abovedisplayskip=4.25bp \belowdisplayskip=4.25bp \abovedisplayshortskip=3bp \belowdisplayshortskip=4bp
\subsection{From enclosing-ball radius to enclosing-simplex volume}\label{sec:3.3}

We first test how far equation (1) improves the enclosing-ball argument of Bárány, Katchalski and Pach (1982, ref. 9). We have $B\subseteq L\subseteq P$. For $x\in P$, \eqref{eq:S29} gives
\begin{equation}\label{eq:S31}
  \sum_{j}a_{j}s_{j}(x)=d,\quad \sum_{j}a_{j}s_{j}(x)u_{j}=-x.
\end{equation}

Thus $-x/d$ is a convex combination of unit contact vectors, so $\lVert x\rVert\leq d$ and $P\subseteq dB$.

By polarity \eqref{eq:S2}, the convex hull of the contacts contains $B/d$. For $d\geq3$, applying equation (1) to $du_j$ and scaling back gives at most $2d$ contacts whose convex hull contains $(L_d/d)B$. Taking polars gives $K_J\subseteq P_S\subseteq(d/L_d)B$. Since $\operatorname{vol}_d(K)\geq\operatorname{vol}_d(B)$, the enclosing-ball estimate of ref. 9 gives the factor $d/L_d$ per dimension. Taking reciprocals in \eqref{eq:S1} and multiplying by $d$ gives
\begin{equation}\label{eq:S32}
  2d^{2}<\frac{d}{L_{d}}<2d^{2}+d.
\end{equation}

The enclosing ball takes the distance to the farthest vertex as its radius in every direction, giving a bound of order $d^2$ per dimension. We use the contact weights to close the cone of Section 2.3. With $W=d$ the simplex volume in \eqref{eq:S36} contains the factor $d^d/d!\leq e^d$. Once the weighted determinant is controlled, comparison with the unit ball costs only a factor of order $\sqrt d$ per dimension.

\subsection{Weighted simplex cap and Cauchy–Binet basis selection (Lemmas~3.3~and~3.4)}\label{sec:3.4}

\subsubsection{Weighted closure of the cone (Lemma 3.3)}\label{sec:3.4.1}
Take $w_{j}\geq 0$ with $\sum_{j}w_{j}=W>0$ and $\sum_{j}w_{j}u_{j}=0$. For each $d$-element set $I\subseteq [n]$, form $U_{I}$ with the corresponding contact vectors as rows in a fixed order. Put
\begin{equation}\label{eq:S33}
V_{I}=\operatorname{diag}(w_{i})_{i\in I}U_{I},\quad G=\sum_{j}w_{j}u_{j}u_{j}^{\top}.
\end{equation}
The barycentre condition makes the weighted sum of slacks independent of $x$. For all $x\in\mathbb R^d$,
\begin{equation}\label{eq:S34}
 \sum_j w_j s_j(x)=\sum_j w_j-\langle\textstyle\sum_j w_j u_j,x\rangle=W.
\end{equation}

\textbf{Lemma 3.3 (weighted closure of the cone).} If $U_{I}$ is invertible and the weights on $I$ are positive, there is a set $J\subseteq [m]$ with \mbox{$1\leq \lvert J\rvert \leq 2d$} such that
\begin{equation}\label{eq:S35}
  \left(\frac{\operatorname{vol}_{d}(K_{J})}{\operatorname{vol}_{d}(K)}\right)^{1/d}\leq \frac{eW}{2d}\frac{\sqrt{d}}{\lvert \det V_{I}\rvert^{1/d}}.
\end{equation}

\textbf{Proof.} The slacks are nonnegative on $P$, so \eqref{eq:S34} gives $\sum_{i\in I}w_i s_i(x)\leq W$. Thus $W$ sets both the cap on this sum and the scale in the volume formula.

Set $\alpha_{i}=w_{i}/W$ in Lemma 2.2. At most $d$ further contact constraints enforce the upper bound $W$ on the partial sum. For the resulting set $S\supseteq I$ of indices, \eqref{eq:S30} gives $J=\rho (S)$ with \mbox{$1\leq \lvert J\rvert \leq \lvert S\rvert \leq 2d$} and $K_{J}\subseteq \Delta$. Since $\lvert \det V_{I}\rvert =\lvert \det U_{I}\rvert \prod_{i\in I}w_{i}$, substituting $\alpha_{i}=w_{i}/W$ in \eqref{eq:S4} gives
\begin{equation}\label{eq:S36}
  \operatorname{vol}_{d}(K_{J})\leq \operatorname{vol}_{d}(\Delta)=\frac{W^{d}}{d!\lvert \det V_{I}\rvert}.
\end{equation}

We have $d!\geq (d/e)^{d}$ by $\log (d!)\geq \int_{1}^{d}\log x\,\mathrm{d}x$. Also $L$ contains the cube $[-1/\sqrt{d},1/\sqrt{d}]^{d}$, so $\operatorname{vol}_{d}(K)^{1/d}\geq 2/\sqrt{d}$. This proves \eqref{eq:S35}. \unskip\nobreak\enspace\(\square\)

\clearpage
\fontsize{10.95pt}{12.9pt}\selectfont\setlength{\parskip}{3.3pt plus 1pt minus 1pt}\abovedisplayskip=4.25bp \belowdisplayskip=4.25bp \abovedisplayshortskip=3bp \belowdisplayshortskip=4bp
\subsubsection{Cauchy–Binet basis selection (Lemma 3.4)}\label{sec:3.4.2}
\textbf{Lemma 3.4 (basis selection).} If there are $r\leq bd$ positive weights and \mbox{$\det G\geq \gamma^{d}$} with \mbox{$b\geq 1$} and \mbox{$\gamma >0$}, one can choose the basis so that
\begin{equation}\label{eq:S37}
  \lvert \det V_{I}\rvert \geq \left(\frac{\gamma}{eb}\right)^{d}.
\end{equation}

\textbf{Proof.} Apply Cauchy–Binet to the matrix with rows $\sqrt{w_{j}}u_{j}^{\top}$ to obtain
\begin{equation*}
  \det G=\sum_{\lvert I\rvert =d}\left(\prod_{i\in I}w_{i}\right)(\det U_{I})^{2}.
\end{equation*}

All terms are nonnegative and at most \mbox{$\binom{r}{d}\leq (er/d)^{d}\leq (eb)^{d}$} are nonzero. Thus for some $I$,
\begin{equation*}
  \left(\prod_{i\in I}w_{i}\right)(\det U_{I})^{2}\geq \frac{\det G}{(eb)^{d}}\geq \left(\frac{\gamma}{eb}\right)^{d}>0.
\end{equation*}
The weights already occur to the first power, whereas the determinant is squared. The rows of $U_I$ have unit length, so Hadamard's inequality gives $|\det U_I|\leq1$. Replacing $(\det U_I)^2$ by $|\det U_I|$ can only increase the left side. This gives the bound on $(\prod_{i\in I}w_i)|\det U_I|=|\det V_I|$ directly, without taking square roots of the weights.\enspace\(\square\)

For $W=d$, substituting \eqref{eq:S37} into \eqref{eq:S35} gives
\begin{equation}\label{eq:S38}
 \left(\frac{\operatorname{vol}_d(K_J)}{\operatorname{vol}_d(K)}\right)^{1/d}
 \leq\frac{e^2 b}{2\gamma}\sqrt d .
\end{equation}
It therefore suffices to reduce the number of positive weights to a constant times $d$ while keeping $(\det G)^{1/d}$ bounded away from zero.

\subsection{Mass- and barycentre-preserving determinant sparsification and proof of Theorem~3.1~(Lemma~3.5)}\label{sec:3.5}

\textbf{Lemma 3.5.} The contacts in \eqref{eq:S29} admit nonnegative weights $w_{j}$ such that
\begin{equation}\label{eq:S39}
  \lvert \{j:w_{j}>0\}\rvert \leq 64d,\quad \sum_{j}w_{j}=d,\quad \sum_{j}w_{j}u_{j}=0,\quad \det G\geq e^{-d}.
\end{equation}

\textbf{Proof.} Start with $w_{j}=a_{j}$ and $G=I_{d}$. Suppose the current $G$ is positive definite and \mbox{$r>64d$} indices remain after zero weights are discarded. We shall eliminate at least one positive weight while preserving the total weight and barycentre, keeping the new matrix $G'$ positive definite and ensuring
\begin{equation}\label{eq:S40}
  \log \det G'\geq \log \det G-\frac{64d^{2}}{r^{2}}.
\end{equation}

Relabel the positive weights as $1,\ldots ,r$ for this step. Set $t_{i}=G^{-1/2}u_{i}$ and $\ell_{i}=w_{i}\lVert t_{i}\rVert^{2}$. Then
\begin{equation*}
  \sum_{i}w_{i}t_{i}t_{i}^{\top}=I_{d},\quad \sum_{i}\ell_{i}=d.
\end{equation*}
To choose a direction of change, let $w_i(h)=(1+h\delta_i)w_i$ and write $G(h)$ for the corresponding matrix, so $G'=G(1)$. By \eqref{eq:S33},
\[
 G^{-1/2}G(h)G^{-1/2}=I_d+hZ,\qquad Z=\sum_i\delta_iw_it_it_i^\top .
\]
Writing $\lambda_k$ for the eigenvalues of $Z$ and differentiating $\sum_k\log(1+h\lambda_k)$ at zero gives
\[
 (\log\det G)'(0)
 =\operatorname{tr}Z=\sum_i\delta_i\ell_i .
\]
Setting this derivative to zero leaves only a second-order loss (Extended Data Fig.~7a).

\clearpage
\fontsize{10.95pt}{15.4pt}\selectfont\setlength{\parskip}{3.3pt plus 1pt minus 1pt}\abovedisplayskip=9bp \belowdisplayskip=9bp \abovedisplayshortskip=3bp \belowdisplayshortskip=4bp
\subsubsection{Choosing a perturbation that preserves mass and barycentre}\label{sec:3.5.1}

We vary only weights with small leverage scores. Put $\Lambda=\{i:\ell_i\leq4d/r\}$. Since $\sum_i\ell_i=d$, at most $r/4$ indices lie outside $\Lambda$. Let $E\subseteq\mathbb R^r$ be the solution space of
\begin{equation}\label{eq:S41}
  \sum_{i}\delta_{i}w_{i}=0,\quad \sum_{i}\delta_{i}w_{i}u_{i}=0,\quad \sum_{i}\delta_{i}\ell_{i}=0,\quad \delta_{i}=0\quad (i\notin \Lambda).
\end{equation}

The first two equations preserve mass and barycentre for the new weights \mbox{$w'_{i}=(1+\delta_{i})w_{i}$}. The third cancels the first variation of the log determinant. Since $r>64d$ and $d\geq 1$,
\begin{equation*}
  \dim E\geq r-\frac{r}{4}-(d+2)\geq \frac{r}{2}.
\end{equation*}

Define $\mathcal{A}\boldsymbol{\delta}=\sum_{i\in \Lambda}\delta_{i}w_{i}t_{i}t_{i}^{\top}$. Write $\lVert \cdot\rVert_{F}$ for the Frobenius norm and $e_{j}$ for the standard coordinate vectors in $\mathbb{R}^{r}$. Since $\lVert t_{i}t_{i}^{\top}\rVert_{F}=\lVert t_{i}\rVert^{2}$,
\begin{equation}\label{eq:S42}
  M=\sum_{j=1}^{r}\lVert \mathcal{A}e_{j}\rVert_{F}^{2}=\sum_{i\in \Lambda}\ell_{i}^{2}\leq \frac{4d}{r}\sum_{i\in \Lambda}\ell_{i}\leq \frac{4d^{2}}{r}.
\end{equation}
\textbf{Eliminating at least one weight.} Let $\Pi$ be the orthogonal projection onto $E$ and put $p_j=\langle e_j,\Pi e_j\rangle=\lVert\Pi e_j\rVert^2$. The trace identity $\sum_jp_j=\dim E$ and Cauchy–Schwarz give the first of the two inequalities
\begin{equation*}
  \sum_{j}p_{j}^{2}\geq \frac{(\dim E)^{2}}{r}\geq \frac{r}{4},\quad \sum_{j}\lVert \mathcal{A}\Pi e_{j}\rVert_{F}^{2}\leq M.
\end{equation*}

For the second inequality, the sum of squares is invariant under orthogonal changes of basis. In an orthonormal basis adapted to $E$, projection simply drops the terms from its orthogonal complement. If $p_{j}=0$ then $\Pi e_{j}=0$. Hence some $j$ with $p_{j}>0$ satisfies
\begin{equation*}
  \lVert \mathcal{A}\Pi e_{j}\rVert_{F}^{2}\leq \frac{4M}{r}p_{j}^{2}.
\end{equation*}
Otherwise summing the strict reverse inequalities over $j$ with $p_j>0$ would give a sum greater than $M$.

Choose the sign of $\boldsymbol{\delta}=\pm \Pi e_{j}/\lVert \Pi e_{j}\rVert_{\infty}$ so that some coordinate equals $-1$. The denominator is at least the $j$th coordinate $p_{j}$. Thus $\boldsymbol{\delta}\in E$ and
\begin{equation}\label{eq:S43}
  \lVert \boldsymbol{\delta}\rVert_{\infty}=1,\quad \lVert \mathcal{A}\boldsymbol{\delta}\rVert_{F}^{2}\leq \frac{4M}{r}\leq \frac{16d^{2}}{r^{2}}<\frac{32d^{2}}{r^{2}}.
\end{equation}

All updated weights $w'_i=(1+\delta_i)w_i$ are nonnegative, and at least one vanishes. Its index belongs to $\Lambda$ because the other coordinates are fixed.

\clearpage
\fontsize{10.95pt}{15.0pt}\selectfont\setlength{\parskip}{3.3pt plus 1pt minus 1pt}\abovedisplayskip=9bp \belowdisplayskip=9bp \abovedisplayshortskip=3bp \belowdisplayshortskip=4bp
\subsubsection{The determinant loss over all steps}\label{sec:3.5.2}

Take $h=1$. By \eqref{eq:S41}, $Z=\mathcal A\boldsymbol\delta$ has trace zero. For $r>64d$, every eigenvalue satisfies $|\lambda_k|\leq\lVert Z\rVert_F\leq\sqrt{32}\,d/r<1/2$. Hence $I_d+Z$ and thus $G'$ are positive definite.

For $|t|\leq1/2$, put $\phi(t)=\log(1+t)-t+2t^2$. The derivative $\phi'(t)=t(3+4t)/(1+t)$ is nonpositive on $[-1/2,0]$ and nonnegative on $[0,1/2]$. Hence $\phi(t)\geq\phi(0)=0$. Applying the resulting bound to each eigenvalue gives
\begin{equation*}
  \log \frac{\det G'}{\det G}=\sum_{k=1}^{d}\log (1+\lambda_{k})\geq \operatorname{tr}(Z)-2\lVert Z\rVert_{F}^{2}\geq -\frac{64d^{2}}{r^{2}}.
\end{equation*}
This proves \eqref{eq:S40}. Each step strictly decreases the support size, so each integer $r\geq64d+1$ occurs at most once. Using $r^{-2}\leq\int_{r-1}^{r}t^{-2}\,\mathrm dt$ on successive intervals bounds the total loss by
\begin{equation*}
  64d^{2}\sum_{r>64d}\frac{1}{r^{2}}\leq 64d^{2}\int_{64d}^{\infty}\frac{\,\mathrm{d}t}{t^{2}}=d.
\end{equation*}

The initial matrix is $I_{d}$. At termination $\log \det G\geq -d$, with total weight and barycentre unchanged. If the initial support already has size at most $64d$, the original weights suffice. This proves Lemma 3.5. \unskip\nobreak\enspace\(\square\)

\subsubsection{Proof of Theorem 3.1}\label{sec:3.5.3}

With $b=64$ and $\gamma =e^{-1}$ from Lemma 3.5, Lemma 3.4 selects $d$ contacts for which
\begin{equation*}
  \lvert \det V_{I}\rvert \geq (64e^{2})^{-d}.
\end{equation*}

The support bound $64d$ limits the pool of contacts for basis selection. The same weights determine the closing plane in Lemma 3.3. At most $d$ additional contact constraints suffice. The resulting index set $S$ contains $I$, so Lemma 3.2 gives $J=\rho (S)$ with \mbox{$1\leq \lvert J\rvert \leq \lvert S\rvert \leq 2d$}. With $W=d$, \eqref{eq:S36} yields
\begin{equation*}
  \operatorname{vol}_{d}(K_{J})\leq \frac{d^{d}}{d!}(64e^{2})^{d}\leq (64e^{3})^{d}.
\end{equation*}
Using $\operatorname{vol}_d(K)=\operatorname{vol}_d(L)\geq(2/\sqrt d)^d$, we obtain
\begin{equation*}
  \frac{\operatorname{vol}_{d}(K_{J})}{\operatorname{vol}_{d}(K)}\leq \frac{(64e^{3})^{d}}{(2/\sqrt{d})^{d}}=(32e^{3}\sqrt{d})^{d}.
\end{equation*}

Undoing the affine map preserves the ratio, proving \eqref{eq:S28} for every $d\geq 1$. \unskip\nobreak\enspace\(\square\)

\textbf{Remark.} Retaining the estimate $16d^2/r^2$ in \eqref{eq:S43} bounds the loss per step by $32d^2/r^2$. Stopping at $r\leq32d$ still gives a total loss of at most $d$. With $b=32$ and $\gamma=e^{-1}$ in \eqref{eq:S38}, this sharpens the bound on paper to $16e^3\sqrt d$ per dimension.

\clearpage
\fontsize{10.95pt}{13.9pt}\selectfont\setlength{\parskip}{3.3pt plus 1pt minus 1pt}\abovedisplayskip=6.2bp \belowdisplayskip=6.2bp \abovedisplayshortskip=3bp \belowdisplayshortskip=4bp
\subsection{Sharpness and comparison with earlier bounds}\label{sec:3.6}

For each finite family $\mathcal{F}$ as in Section 3.1 with \mbox{$0<\operatorname{vol}_{d}(K)<\infty$}, minimize the volume ratio over choices of at most $2d$ members. Taking the supremum over families gives the worst-case factor per dimension,
\begin{equation*}
  \mathcal{H}_{d}=\sup_{\mathcal{F}}\min_{1\leq \lvert J\rvert \leq 2d}\left(\frac{\operatorname{vol}_{d}(K_{J})}{\operatorname{vol}_{d}(K)}\right)^{1/d}.
\end{equation*}

Naszódi (ref. 24) obtained an upper bound of order $d^2$ for $\mathcal{H}_d$ in 2016. Theorem 3.1 and the lower bound recorded in the introduction to ref. 11 give, for an absolute constant $c_{*}>0$,
\begin{equation}\label{eq:S44}
  c_{*}\sqrt{d}\leq \mathcal{H}_{d}\leq 32e^{3}\sqrt{d}.
\end{equation}

For an explicit example, Proposition 4.8 of ref. 25 (version 2) with $A=2$ gives a family of compact convex sets for which every admissible choice has volume ratio at least $(c_{*}\sqrt{d})^{d}$. Corollary 4.7 of ref. 25 gives an upper bound of the same order per dimension, allowing up to $A_{0}d$ sets with a stated choice of $A_{0}>2$. Equation \eqref{eq:S44} determines the order at the threshold of $2d$ sets, leaving the optimal constant open.

\subsubsection{Comparison of two explicit bounds}\label{sec:3.6.1}

Put $\kappa_{d}=\pi^{d/2}/\Gamma (1+d/2)$ and $U(d)=(32e^{3}\sqrt{d})^{d}$. With the same limit of $2d$ sets, the explicit bounds on the volume ratio in Almendra-Hernández et al. (ref. 11, \href{https://arxiv.org/pdf/2108.05745v3\#page=5}{arXiv:2108.05745v3, equation (16)}) and Brazitikos (ref. 10, \href{https://arxiv.org/pdf/1509.05783v1\#page=7}{arXiv:1509.05783v1, equation (3.10)}) are, respectively,
\begin{equation}\label{eq:S45}
  U_{11}(d)=\frac{\kappa_{d}d^{5d/2}}{\sqrt{d!}},\quad U_{10}(d)=\kappa_{d}2^{d}(d+1)^{d}d^{d/2}\sqrt{d!}.
\end{equation}
Stirling’s formula gives $\kappa_d^{1/d}\sim\sqrt{2\pi e/d}$ and $(d!)^{1/d}\sim d/e$. Substitution into \eqref{eq:S45} gives $U_{11}(d)^{1/d}\sim e\sqrt{2\pi}\,d^{3/2}$ and $U_{10}(d)^{1/d}\sim 2\sqrt{2\pi}\,d^{3/2}$.

\textbf{From half-spaces to the original sets.} To compare both bounds on the domain of Theorem 3.1, we allow non-closed convex sets. For ref. 11 ($d\geq2$) we take closures as in Section 3.2. For ref. 10 we approximate by finitely many closed half-spaces.

In normalized coordinates, let $\tau=(1+\varepsilon)^{1/d}$ with $\varepsilon>0$. As $0$ is interior to $L$, each point of $\partial(\tau L)$ lies outside $L$ and hence outside some $\overline{F_i}$. Strictly separate the point from that closure by a closed half-space containing the closure. The open complements cover the compact boundary $\partial(\tau L)$. Take a finite subcover and intersect the corresponding half-spaces to obtain $P_\varepsilon$. It contains $L$ and misses the boundary. By convexity, no segment in $P_\varepsilon$ from the origin can cross that boundary, so
\[
 L\subseteq P_\varepsilon\subseteq\tau L,\qquad
 \operatorname{vol}_d(P_\varepsilon)\leq(1+\varepsilon)\operatorname{vol}_d(K).
\]
Apply ref. 10 to these finitely many half-spaces. Replacing each selected half-space by its original $F_i$ cannot enlarge the intersection. Thus the minimum volume ratio over choices of at most $2d$ original sets is at most $(1+\varepsilon)U_{10}(d)$. Let $\varepsilon\downarrow0$.

\clearpage
\fontsize{10.95pt}{14.8pt}\selectfont\setlength{\parskip}{3.3pt plus 1pt minus 1pt}\abovedisplayskip=9bp \belowdisplayskip=9bp \abovedisplayshortskip=3bp \belowdisplayshortskip=4bp
\subsubsection{Crossover dimensions against earlier explicit upper bounds}\label{sec:3.6.2}

Write $R_{i}(d)=U_{i}(d)/U(d)$ and $M_{d}=\kappa_{d}\sqrt{d!}$. Cancelling common factors gives
\begin{equation*}
  R_{11}(d)=\frac{M_{d}d^{2d}}{d!(32e^{3})^{d}},\quad R_{10}(d)=M_{d}\left(\frac{d+1}{16e^{3}}\right)^{d}.
\end{equation*}

The $d$th roots of both ratios increase strictly with $d$. To see this, first note that
\begin{equation*}
  M_{d}^{2}=(2\pi)^{d}\frac{1}{\pi}\int_{0}^{\pi}\sin^{d}t\,\mathrm{d}t.
\end{equation*}

Both sides agree at $d=0,1$. Put $I(d)=\int_0^\pi\sin^dt\,\mathrm dt$. Integration by parts gives $I(d+2)=(d+1)(I(d)-I(d+2))$. Together with the recurrence for the unit ball volumes, this gives
\[
 \kappa_0=1,\quad\kappa_1=2,\quad
 \frac{\kappa_{d+2}}{\kappa_d}=\frac{2\pi}{d+2},\qquad
 \frac{I(d+2)}{I(d)}=\frac{d+1}{d+2}.
\]
Both sides thus acquire the same factor $(2\pi)^2(d+1)/(d+2)$ when $d$ increases by two. Under the probability measure $\mathrm dt/\pi$, the $L^d$ norm of $\sin t$ is nondecreasing in $d$ by Hölder's inequality. Hence $M_d^{1/d}$ is nondecreasing and $R_{10}(d)^{1/d}$ increases strictly.

For the other ratio put $\nu_0=1$ and $\nu_d=d^{2d}/d!$ for $d\geq1$. The successive ratios increase strictly, starting at $\nu_1/\nu_0=1$. Indeed, for $d\geq1$,
\[
 \frac{\nu_{d+1}}{\nu_d}=(d+1)(1+1/d)^{2d},\qquad
 \frac{\mathrm d}{\mathrm dx}\big[x\log(1+1/x)\big]=\log(1+1/x)-\frac1{x+1}>0\quad(x>0).
\]
For the last inequality compare the integral of $1/(1+t)$ over $[0,1/x]$ with the rectangle of height equal to the integrand at the right endpoint. The geometric mean $\nu_d^{1/d}$ of the first $d$ ratios therefore increases strictly, as does $R_{11}(d)^{1/d}$.

\textbf{Checks at adjacent integers.} Squaring the positive ratios leaves $M_d^2=\kappa_d^2d!$. A lower bound follows by using the lower endpoint for $\pi$ and the upper endpoint for $e$. Reversing the choices gives an upper bound.
Using $3.14159<\pi<3.14160$ and $2.71828<e<2.71829$ gives rational bounds on
\[
 R_{11}(d)^2=\frac{\kappa_d^2 d^{4d}}{d!\,(32e^3)^{2d}},\qquad
 R_{10}(d)^2=\kappa_d^2 d!\left(\frac{d+1}{16e^3}\right)^{2d}.
\]
Comparing with the squares of the indicated fractions and taking positive square roots gives
\begin{equation*}
  R_{11}(98)<1/2<1<4/3<R_{11}(99),\quad R_{10}(128)<3/5<1<3/2<R_{10}(129).
\end{equation*}

By monotonicity, $U(d)$ first falls strictly below $U_{11}(d)$ at integer dimension $99$ and below $U_{10}(d)$ at $129$. Each inequality persists in all higher dimensions (Extended Data Fig.~7b).

\clearpage
\fontsize{10.95pt}{13.8pt}\selectfont\setlength{\parskip}{3.3pt plus 1pt minus 1pt}\abovedisplayskip=4.25bp \belowdisplayskip=4.25bp \abovedisplayshortskip=3bp \belowdisplayshortskip=4bp
\subsection{Resolution of Problem 3.2 of Bárány and Kalai (Corollary 3.6)}\label{sec:3.7}

Bárány and Kalai ask how much volume the full intersection must retain if every $2d$ sets intersect in volume at least one (ref. 12, Problem 3.2). Theorem 3.1 assumes $0<\operatorname{vol}_d(K)<\infty$. The local hypothesis does not immediately give positivity, so we first apply ordinary Helly to the interiors. Infinite volume satisfies the conclusion directly.

\textbf{Corollary 3.6.} Let $d\geq 1$ and let $\mathcal{F}=(F_{i})_{i=1}^{m}$ be a finite family of convex sets in $\mathbb{R}^{d}$ with \mbox{$m\geq 2d$}. Suppose that $\operatorname{vol}_{d}(K_{T})\geq 1$ for every $T\subseteq [m]$ with $\lvert T\rvert =2d$. Then
\begin{equation}\label{eq:S46}
  \operatorname{vol}_{d}(K)\geq (cd)^{-d/2},\quad c=(32e^{3})^{2}.
\end{equation}

\textbf{Proof.} Take any $J\subseteq [m]$ with $1\leq \lvert J\rvert \leq 2d$. Since $m\geq 2d$, extend $J$ to a set $T$ of exactly $2d$ distinct indices. The inclusion $K_{T}\subseteq K_{J}$ gives
\begin{equation}\label{eq:S47}
  \operatorname{vol}_{d}(K_{J})\geq \operatorname{vol}_{d}(K_{T})\geq 1.
\end{equation}

In particular, any subfamily of one to $d+1$ members can be extended to $2d$ members because $d+1\leq2d$. Its intersection therefore has volume at least $1$. This convex intersection contains an open ball, since otherwise it lies in a proper affine subspace and has volume zero. The ball lies in the interior of every member of the subfamily. Applying the ordinary Helly theorem to the open convex sets $\operatorname{int}(F_i)$ gives
\begin{equation*}
  \varnothing \neq \bigcap_{i=1}^{m}\operatorname{int}(F_{i})\subseteq K.
\end{equation*}
A nonempty finite intersection of open sets is open. It contains a ball, so $\operatorname{vol}_d(K)>0$. A common point of the original sets would be insufficient. For example, two externally tangent closed discs meet in a single boundary point and their intersection has zero area (Extended Data Fig.~7c).

If $\operatorname{vol}_{d}(K)=\infty$, \eqref{eq:S46} is immediate. Otherwise apply Theorem 3.1. Even if the selected set $J$ has fewer than $2d$ indices, \eqref{eq:S47} and \eqref{eq:S28} give
\begin{equation*}
  1\leq \operatorname{vol}_{d}(K_{J})\leq (32e^{3}\sqrt{d})^{d}\operatorname{vol}_{d}(K).
\end{equation*}

Dividing by $(32e^{3}\sqrt{d})^{d}$ gives \eqref{eq:S46}. The same constant $c$ works for all dimensions, family sizes and choices of convex sets. \unskip\nobreak\enspace\(\square\)

\subsubsection{Sharpness under the local hypothesis}\label{sec:3.7.1}

For $c_*\sqrt d>1$, the family of compact sets in Section 3.6 has $m>2d$, since retaining the whole family would otherwise give ratio one. Every nonempty subfamily of at most $2d$ sets extends to exactly $2d$ sets without increasing the intersection. Hence $v=\min_{|T|=2d}\operatorname{vol}_d(K_T)=\min_{1\leq|J|\leq2d}\operatorname{vol}_d(K_J)$. For $|T|=2d$ and $i_0\in T$, compactness gives
\[
 0<\operatorname{vol}_d(K)\leq v\leq\operatorname{vol}_d(K_T)
 \leq\operatorname{vol}_d(F_{i_0})<\infty.
\]
In this example $v/\operatorname{vol}_d(K)\geq(c_*\sqrt d)^d$. Scaling by $v^{-1/d}$ sets the local minimum to one and gives the rescaled full intersection volume
\begin{equation*}
  \frac{\operatorname{vol}_{d}(K)}{v}\leq (c_{*}\sqrt{d})^{-d}.
\end{equation*}

Together with \eqref{eq:S46}, this shows that the best guaranteed volume, raised to the power $1/d$, has order $1/\sqrt{d}$.

\clearpage
\fontsize{10.95pt}{14.15pt}\selectfont\setlength{\parskip}{3.3pt plus 1pt minus 1pt}\abovedisplayskip=4.25bp \belowdisplayskip=4.25bp \abovedisplayshortskip=3bp \belowdisplayshortskip=4bp
\subsection{Complementary derivations\texorpdfstring{\enspace}{\space}Contact-point radius bound and external operator sparsification (Proposition 3.7)}\label{sec:3.8}

The follow-up exploration also gave the two arguments below. The proofs of Theorem 3.1 and Corollary 3.6 are independent of this section.

For $x,y\in P$, \eqref{eq:S29} and \eqref{eq:S31} give $\langle x,y\rangle=\sum_j a_js_j(x)s_j(y)-d\geq-d$. Since $\lVert x\rVert,\lVert y\rVert\leq d$, we obtain
\begin{equation*}
  \lVert x-y\rVert^{2}\leq 2d^{2}+2d,\quad \operatorname{diam}(P)\leq D,\quad D=\sqrt{2d(d+1)}.
\end{equation*}

\textbf{Proposition 3.7.} Let $d\geq 3$ and take $C=dD$. One can select at most $2d$ contacts whose convex hull contains $R^{-1}B$, where
\[
R=\frac{C+\sqrt{C^{2}+4dC}}{2},\quad \frac{1}{R}>\frac{1}{2d^{2}}.
\]

\textbf{Proof.} By \eqref{eq:S29} the contacts span the space. As in Section 2.4, choose $d$ contact rows maximizing $|\det U|/J$, where $J=\int_P\prod_{i=1}^ds_i(y)\,\mathrm dy$. Let $v_i=U^{-1}e_i$ and $p=\sum_i v_i$. All integrals are finite and positive since $B\subseteq P\subseteq dB$. Use $z_i=m_i v_i$ and $\theta_i=s_i/m_i$ from \eqref{eq:S6}. Replacing row $i$ by any contact $u_j$ as in \eqref{eq:S7} gives
\begin{equation*}
  \lvert \langle u_{j},z_{i}\rangle\rvert \leq s_{j}(c_{i}),\quad c_{i}\pm z_{i}\in P,\quad \lVert z_{i}\rVert \leq \frac{D}{2}.
\end{equation*}
The first inequality also holds for a singular replacement. Applying it to all $j$ gives the two endpoints in $P$. They are $2\lVert z_i\rVert$ apart, so the diameter estimate above gives the last bound. The argument for \eqref{eq:S8} with $f\equiv1$ uses only convexity and nonnegative slacks, so $\sum_i\theta_i(x)\leq2d$ still holds on $P$. Hence
\[
\sum_{i}s_{i}(x)\lVert v_{i}\rVert =\sum_{i}\theta_{i}(x)\lVert z_{i}\rVert \leq dD=C.
\]
Taking $x=0$ yields $\lVert p\rVert\leq\sum_i\lVert v_i\rVert\leq C<R$. For $k_i$ as in Lemma 2.3, Cauchy–Schwarz gives $k_i\leq R\lVert v_i\rVert$. Using $\lVert x\rVert\leq d$ gives
\begin{equation*}
  \sum_{i}s_{i}(x)k_{i}+\langle p,x\rangle \leq RC+dC=R^{2}.
\end{equation*}
Thus \eqref{eq:S5} holds, and Lemma 2.3 gives the asserted radius. Finally $R-C=dC/R<d$ and $2d(d+1)<(2d-1)^2$ for $d\geq3$, so $R<C+d<2d^2$.\enspace\(\square\)

\textbf{Volume via operator sparsification.} Apply the constrained sparsification theorem of Lau, Wang and Zhou (ref. 31, theorem 1.2) to $A_j=a_j u_j u_j^\top$ with error $1/2$ and subspace
\begin{equation*}
  H=\{z\in \mathbb{R}^{n}:\sum_{j}z_{j}a_{j}u_{j}=0\}.
\end{equation*}

These matrices are positive semidefinite and sum to $I_{d}$, and $H$ has codimension at most $d$. The theorem gives nonnegative multipliers $q_{j}$ with at most $C_{0}d$ nonzero entries for an absolute \mbox{$C_{0}\geq 1$}. We have $(q_{j}-1)_{j=1}^{n}\in H$, and $\sum_{j}q_{j}A_{j}$ differs from $I_{d}$ by at most $1/2$ in operator norm. Setting $w_{j}=q_{j}a_{j}$ and using \eqref{eq:S29} gives
\begin{equation*}
  \sum_{j}w_{j}u_{j}=0,\quad \frac{1}{2}I_{d}\preccurlyeq G\preccurlyeq \frac{3}{2}I_{d}.
\end{equation*}

Thus \mbox{$W=\operatorname{tr}(G)\leq 3d/2$} and $\det G\geq 2^{-d}$. Taking $b=C_{0}$ and $\gamma =1/2$ in Lemma 3.4 and applying Lemma 3.3 gives
\[
\left(\frac{\operatorname{vol}_{d}(K_{J})}{\operatorname{vol}_{d}(K)}\right)^{1/d}\leq \frac{3e^{2}C_{0}}{2}\sqrt{d}.
\]
Here $C_0$ comes from the external theorem. Section 3.5 controls the determinant directly to give the explicit constant in equation (2).

\clearpage
\fontsize{10.95pt}{14.3pt}\selectfont\setlength{\parskip}{3.3pt plus 1pt minus 1pt}\abovedisplayskip=9bp \belowdisplayskip=9bp \abovedisplayshortskip=3bp \belowdisplayshortskip=4bp
\subsection{Archive sources and formal proof modules}\label{sec:3.9}

Paths start at \nolinkurl{Review_Materials/} in the public repository. The follow-up report and its proof attachment document the exploratory arguments. The consolidation record gives the explicit constant.

\textbf{Research and consolidation}\quad \nolinkurl{study_data_and_preregistration/reports/}

\begingroup
\small
\setlength{\tabcolsep}{0pt}
\renewcommand{\arraystretch}{1.14}
\begin{tabular*}{\linewidth}{@{\extracolsep{\fill}}>{\raggedright\arraybackslash}p{.35\linewidth}>{\raggedright\arraybackslash}p{.14\linewidth}>{\raggedright\arraybackslash}p{.465\linewidth}@{}}
\toprule
\textbf{File} & \textbf{Lines} & \textbf{Argument}\\
\midrule
\nolinkurl{D1.txt} & 53–60, 73 & Volume estimate and adaptation of the Q08 construction.\\
\addlinespace[6bp]
\nolinkurl{statement_proof.md} & 27 & Volume ratio at most $(C\sqrt d)^d$ for closed convex sets with an unspecified absolute constant $C$.\\
\addlinespace[6bp]
\nolinkurl{statement_proof.md} & 41–67 & Basis selection by integrating slacks and the contact radius (\hyperref[sec:3.8]{Section 3.8, Proposition 3.7}).\\
\addlinespace[6bp]
\nolinkurl{statement_proof.md} & 166–183 & Weighted determinant and operator sparsification via ref. 31 (\hyperref[sec:3.8]{Section 3.8}).\\
\addlinespace[6bp]
\nolinkurl{V1.txt} & 5–17 & Explicit bound and formalization for positive finite intersection volume, including nonclosed sets.\\
\bottomrule
\end{tabular*}
\endgroup

\medskip
\textbf{Formal proofs}\quad \nolinkurl{lean_verification/John/}

The rows follow the proof, with searchable declaration names. The last file is in the parent directory \nolinkurl{lean_verification/}.

\begingroup
\small
\setlength{\tabcolsep}{0pt}
\renewcommand{\arraystretch}{1.13}
\begin{tabular*}{\linewidth}{@{\extracolsep{\fill}}>{\raggedright\arraybackslash}p{.315\linewidth}>{\raggedright\arraybackslash}p{.653\linewidth}@{}}
\toprule
\textbf{Module} & \textbf{Declaration and proof step}\\
\midrule
\nolinkurl{JohnPosition.lean}\par\nolinkurl{Helly.lean} & \nolinkurl{john_position_proved} gives the normalization and contact decomposition. \nolinkurl{contact_assignment} assigns contact half-spaces to original sets (\hyperref[sec:3.2.2]{Lemma 3.2}).\\
\addlinespace[7bp]
\nolinkurl{ProjectionRound.lean}\par\nolinkurl{DetRound.lean} & \nolinkurl{projection_round} bounds the perturbation by $8M/r$. \nolinkurl{iso_det_round} gives the squared norm bound $32d^2/r^2$ (\hyperref[sec:3.5]{Lemma 3.5}).\\
\addlinespace[7bp]
\nolinkurl{DetLoss.lean}\par\nolinkurl{DetThin.lean} & \nolinkurl{det_change} controls one step. \nolinkurl{determinant_thinning} sums the losses to obtain \eqref{eq:S39}.\\
\addlinespace[7bp]
\nolinkurl{DetVolume.lean} & \nolinkurl{minor_of_determinant} selects a basis (\hyperref[sec:3.4.2]{Lemma 3.4}). \nolinkurl{determinant_volume_contacts} bounds the intersection volume of the selected half-spaces (\hyperref[sec:3.4.1]{Lemma 3.3}).\\
\addlinespace[7bp]
\nolinkurl{HellyVolume.lean} & \nolinkurl{John.helly_volume_explicit} gives \eqref{eq:S28} for the original convex sets.\\
\addlinespace[7bp]
\nolinkurl{Problem32.lean} & \nolinkurl{NR53.volume_lower} applies Theorem 3.1. \nolinkurl{NR53.problem_3_2_explicit} gives \eqref{eq:S46}. \nolinkurl{NR53.problem_3_2} fixes the constant before quantifying over dimensions and families (\hyperref[sec:3.7]{Corollary 3.6}).\\
\bottomrule
\end{tabular*}
\endgroup\label{noteend:3}

\par\endgroup

%% file: note4.tex
\begingroup
\fontsize{10.95pt}{12.55pt}\selectfont\setlength{\parskip}{3.3pt plus 1pt minus 1pt}\abovedisplayskip=4.25bp \belowdisplayskip=4.25bp \abovedisplayshortskip=3bp \belowdisplayshortskip=4bp
\SIshortsection{Public records used in the Methods}\label{note:4}

These records document the classification of a graph theory campaign (Fig. 1a) and the prior disclosure of the Q10 threshold (Table 1).

\subsection{Reclassification record for Graph-Theory-LLM-Proofs (for~Fig.~1a)}\label{sec:4.1}

An attempt in Graph-Theory-LLM-Proofs concerned decomposing even-order tournaments into directed paths. In December 2026 the project released an assessment by a separate AI model (ref. 29). It reported that the stated conjecture remained open but that Theorem 3 of the attempt settled the case of orders $pq$ in the question posed in \href{https://arxiv.org/pdf/2610.07102v1\#page=16}{section 5 of Liao et al. (ref. 32)}.

Specifically, Theorem 3 of the unsuccessful attempt states that for distinct odd primes $p<q$, the carousel tournament of order $pq$ has a translation-invariant Hamilton decomposition exactly when $pq\notin\{15,21\}$. Earlier work covered $p\geq7$, leaving $p=3,5$ open. We recoded W50 from ‘no’ to ‘yes’ for reporting a result beyond the question (Source Data Fig. 1). The assessment documented a literature comparison but left proof-assistant verification unspecified. W50 also released complete records, making it the sole work meeting both criteria at the bottom of Fig. 1a.

\begin{recordnote}
\href{https://github.com/graph-theory-AI/Graph-Theory-LLM-Proofs/blob/346c3b2a7166fac13e12bda4bea4f7588f4ec9f7/attacks_landmark/EVALUATION.md?plain=1\#L184}{GitHub} \enspace\textperiodcentered\enspace \href{https://archive.softwareheritage.org/swh:1:cnt:e19bcd37197f38379054509b2fd28444bd94f90e;origin=https://github.com/graph-theory-AI/Graph-Theory-LLM-Proofs;anchor=swh:1:rev:346c3b2a7166fac13e12bda4bea4f7588f4ec9f7;path=/attacks_landmark/EVALUATION.md;lines=184}{Software Heritage} \enspace\textperiodcentered\enspace line 184 \enspace\textperiodcentered\enspace \href{https://archive.softwareheritage.org/swh:1:cnt:da7b98f5d2212462be1c1276bd07a9c33d364f08;origin=https://github.com/graph-theory-AI/Graph-Theory-LLM-Proofs;anchor=swh:1:rev:346c3b2a7166fac13e12bda4bea4f7588f4ec9f7;path=/attacks_landmark/decomposing_an_even_tournament_in_directed_paths/output.md;lines=128}{Statement of Theorem 3} \\
{\small\nolinkurl{attacks_landmark/EVALUATION.md}} \\
{\small\nolinkurl{346c3b2a7166fac13e12bda4bea4f7588f4ec9f7}} \\
\href{https://archive.softwareheritage.org/swh:1:cnt:e19bcd37197f38379054509b2fd28444bd94f90e;origin=https://github.com/graph-theory-AI/Graph-Theory-LLM-Proofs;anchor=swh:1:rev:346c3b2a7166fac13e12bda4bea4f7588f4ec9f7;path=/attacks_landmark/EVALUATION.md;lines=184}{{\small\nolinkurl{swh:1:cnt:e19bcd37197f38379054509b2fd28444bd94f90e}}}
\end{recordnote}

\subsection{Prior public disclosure and threshold equivalence for Q10 (for~Table~1)}\label{sec:4.2}

For five unit vectors $\psi_i$, write $\mu=\max_{i<j}|\langle\psi_i,\psi_j\rangle|$. The PROMETHEUS draft (ref. 30) restricts the states to $\mathbb C^5$ and takes the infimum $t_5=\sqrt{3/8}$ of $\mu$ over tuples that cannot be antidistinguished. Q10 allows any finite dimension and asks for the supremum $\theta_5$ of caps $g$ for which $\mu\leq g$ guarantees antidistinguishability. On a space $\mathcal H$, a single copy suffices exactly when five positive semidefinite effects, possibly zero, satisfy
\[
 \sum_{m=1}^5E_m=I_{\mathcal H},\qquad\langle\psi_m,E_m\psi_m\rangle=0\quad(1\leq m\leq5).
\]
Outcome $m$ rules out state $m$. Let $W=\operatorname{span}\{\psi_1,\ldots,\psi_5\}$, $\Pi_W$ the orthogonal projection onto $W$ and $V$ its orthogonal complement. The compressions $A_m=(\Pi_W E_m\Pi_W)|_W$ remain positive semidefinite and sum to $I_W$. Extend a measurement on $W$ in blocks on $W,V$ by
\[
 E'_1=\operatorname{diag}(A_1,I_V),\qquad E'_m=\operatorname{diag}(A_m,0)\quad(2\leq m\leq5).
\]
These effects sum to $I_{\mathcal H}$. Both maps preserve probabilities on $W$. Since $\dim W\leq5$, embedding $W$ isometrically in $\mathbb C^5$ preserves the threshold.

Every $g<t_5$ guarantees exclusion, whereas every $g>t_5$ admits a counterexample by the definition of infimum. Thus $\theta_5=t_5$ regardless of whether the endpoint is admissible.

GitHub push \nolinkurl{27304110177} on 13 November 2026 shows that the draft was public before both attempts on 27 November. Under the preregistered rule, neither recovery counted as a new solution.

\begin{recordnote}
\href{https://github.com/ArtificialZeng/PROMETHEUS/blob/1781f3f4c0474d2ac9a2853561153fa6c1841d24/projects/phys-00007-p06/manuscript/main.tex\#L71-L77}{GitHub} \enspace\textperiodcentered\enspace \href{https://archive.softwareheritage.org/swh:1:cnt:3946106b0d978c540bd68c37663fb01ba0ad0d49;origin=https://github.com/ArtificialZeng/PROMETHEUS;anchor=swh:1:rev:1781f3f4c0474d2ac9a2853561153fa6c1841d24;path=/projects/phys-00007-p06/manuscript/main.tex;lines=71-77}{Software Heritage} \enspace\textperiodcentered\enspace lines 71–77 \\
{\small\nolinkurl{projects/phys-00007-p06/manuscript/main.tex}} \\
{\small\nolinkurl{1781f3f4c0474d2ac9a2853561153fa6c1841d24}} \\
\href{https://archive.softwareheritage.org/swh:1:cnt:3946106b0d978c540bd68c37663fb01ba0ad0d49;origin=https://github.com/ArtificialZeng/PROMETHEUS;anchor=swh:1:rev:1781f3f4c0474d2ac9a2853561153fa6c1841d24;path=/projects/phys-00007-p06/manuscript/main.tex;lines=71-77}{{\small\nolinkurl{swh:1:cnt:3946106b0d978c540bd68c37663fb01ba0ad0d49}}}
\end{recordnote}

\begin{description}[leftmargin=2em,labelwidth=1.5em,labelsep=.5em]
\small\item[32.]\phantomsection\label{sir:32} Liao, H., Peng, Y., Li, G. \& Ma, Y. Cyclic Hamilton cycle decompositions of carousel tournaments of order $pq$. Preprint at \url{https://arxiv.org/abs/2610.07102v1} (2026).
\end{description}\label{noteend:4}
\par\endgroup